\PassOptionsToPackage{table}{xcolor}
\documentclass[10pt,letterpaper]{arxivpreprint}

\usepackage{newtxtt}
\usepackage{amsmath}
\usepackage{amssymb}
\usepackage{xspace}
\usepackage{environ}
\usepackage{wrapstuff}
\usepackage{adjustbox}  %
\usepackage[shortlabels,inline]{enumitem}
\setlist[itemize]{noitemsep,leftmargin=*,topsep=0em}
\setlist[enumerate]{noitemsep,leftmargin=*,topsep=0em}
\crefname{section}{Sec.}{Secs.}
\Crefname{section}{Section}{Sections}
\crefname{figure}{Fig.}{Figs.}
\Crefname{figure}{Figure}{Figures}
\crefname{table}{Tab.}{Tabs.}
\Crefname{table}{Table}{Tables}
\crefname{equation}{Eq.}{Eqs.}
\Crefname{equation}{Equation}{Equations}

\usepackage{multirow}
\usepackage{pifont}
\usepackage{colortbl}
\usepackage{tcolorbox}
\definecolor{cmpOurs}{RGB}{238,238,238}
\providecommand{\cmark}{}\renewcommand{\cmark}{\ding{51}}
\providecommand{\xmark}{}\renewcommand{\xmark}{\ding{55}}

\definecolor{phblue}{HTML}{1F5FD6}

\definecolor{condDemo}{HTML}{8A9099}
\definecolor{condPause}{HTML}{2F6DB5}
\definecolor{condSpeed}{HTML}{7B5EA7}

\newcommand{\cDemo}{\textsc{Original}}
\newcommand{\cPause}{\textsc{Pause}}
\newcommand{\cSpeed}{\textsc{Speed}}

\xspaceaddexceptions{\%}
\definecolor{lowgray}{gray}{0.55}

\usepackage{multicol}
\usepackage{wrapfig} %
\usepackage{placeins} %

\definecolor{collateal}{HTML}{197A8A}
\definecolor{collatint}{HTML}{EEF6F7}
\colorlet{accent}{collateal}
\colorlet{cvprblue}{collateal}
\hypersetup{linkcolor=collateal, citecolor=collateal, urlcolor=collateal}
\titleformat*{\section}{\Large\sffamily\bfseries\color{collateal}}
\newcommand{\paragrapht}[1]{\noindent\textbf{#1}}

\newcommand{\methodname}{\mbox{CollaParte}}   %

\newcommand{\method}{\methodname\xspace}

\title{Benchmarking and Improving Robot Policies under Timing Shifts of Uncontrolled Partners}


\author[2,*,\dagger]{Hyeongmin Lee}
\author[1,3,*]{Seonghu Jeon}
\author[4]{Sunghwan Hong}
\author[1]{Jaeyoon Jung}
\author[5]{Suhwan Choi}
\author[1,3]{Jin Hyeon Kim}
\author[3,\dagger]{Seungryong Kim}
\author[1,\dagger]{Yunsung Lee}

\affiliation[1]{\mbox{Maum.ai}}
\affiliation[2]{\mbox{Seoul National University of Science and Technology}}
\affiliation[3]{\mbox{KAIST}}
\affiliation[4]{\mbox{ETH Zurich}}
\affiliation[5]{\mbox{Seoul National University}}

\contribution[*]{Equal contribution}
\contribution[\dagger]{Co-corresponding authors}

\metadata[Project Page]{\url{https://worv-ai.github.io/collaparte/}\qquad\mbox{{\sffamily\bfseries Code:} \url{https://github.com/worv-ai/collaparte}}}

\newcommand{\afflogo}[2]{\includegraphics[width=#2cm]{asset/logos/#1.pdf}}
\newsavebox{\afflogobox}
\newcommand{\numlogo}[3]{\sbox{\afflogobox}{\afflogo{#2}{#3}}\raisebox{0.12cm}{\small #1}\hspace{0.06cm}\raisebox{-0.5\ht\afflogobox}{\usebox{\afflogobox}}}
\newcommand{\logosnumberedonerow}{%
  {\centering\numlogo{1}{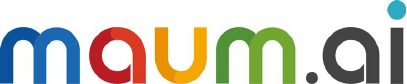}{2.00}\hspace{0.5cm}\numlogo{2}{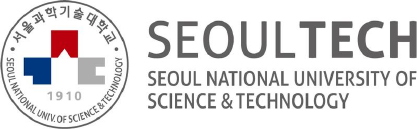}{2.05}\hspace{0.5cm}%
  \numlogo{3}{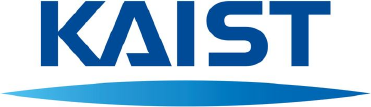}{1.82}\hspace{0.5cm}\numlogo{4}{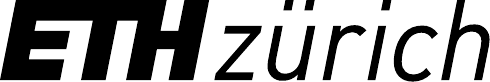}{2.40}\hspace{0.5cm}\numlogo{5}{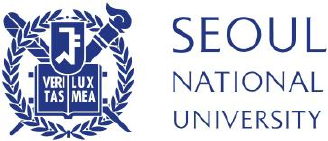}{1.61}\par}}
\makeatletter
\renewcommand{\mymaketitle}{%
  \begingroup
    \setlength{\parindent}{0cm}\setlength{\parskip}{0cm}%
    {\centering\nohyphens
      {\setstretch{1.3}\titlelist\par}\vskip 0.35cm
      \authorlist\par\vskip 0.3cm}%
    \logosnumberedonerow
    \vskip 0.15cm{\centering\contributionlist\par}%
    \vskip 0.9cm{\begin{center}
  \centering
  \captionsetup{type=figure}
  \includegraphics[width=\textwidth]{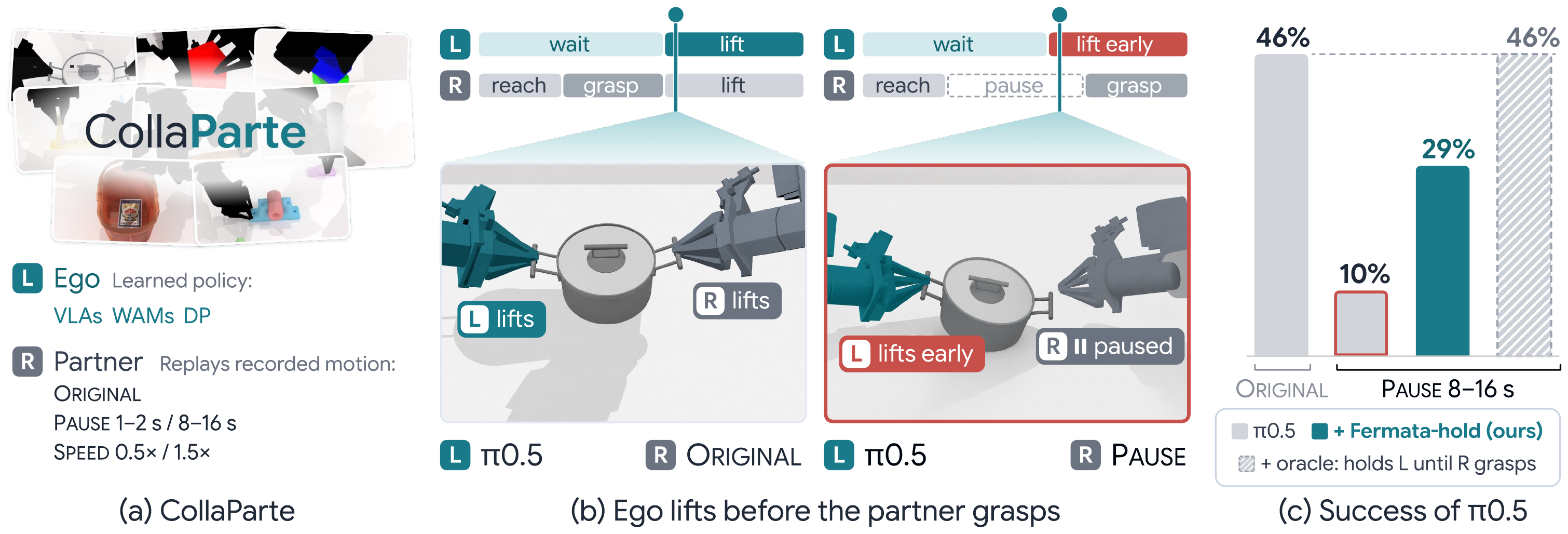}
  \vspace{-0.2em}
   \caption{\textbf{Timing shifts of an uncontrolled partner in \method{}.}
  (a)~The ego (L) is the learned policy under test, and the partner (R) replays its recorded motion with the \cDemo{} timing, a pause, or a changed speed.
  (b)~In Lift Pot, when the partner pauses, $\pi_{0.5}$ lifts the pot before the partner grasps it.
  (c)~Success of $\pi_{0.5}$ over ten tasks under \cDemo{} and 8--16\,s pauses, with Fermata-hold (ours) and an oracle gate that holds the ego until the partner grasps.}
  \label{fig:teaser}
\end{center}
}\vskip 0.9cm
    \begin{tcolorbox}[enhanced, colback=collatint, frame hidden, arc=3mm, boxrule=0pt,
        left=7mm, right=7mm, top=3mm, bottom=3.5mm, before skip=0pt, after skip=0pt]
      {\centering\large\sffamily\bfseries\color{collateal} Abstract\par}\vskip 0.2cm
      {\small\abstractlist\par}
      \vskip 0.25cm{\small\raggedright\metadatalist\par}
    \end{tcolorbox}%
  \endgroup
  \vskip 0.6cm}
\makeatother

\let\setarxivabstract\abstract
\RenewEnviron{abstract}{\expandafter\setarxivabstract\expandafter{\BODY}\global\let\abstractlist\abstractlist}
\begin{abstract}
A robot arm that works with an uncontrolled partner, such as another robot or a person, must keep pace with that partner.
We ask whether a policy learned from demonstrations can keep pace with a partner whose timing differs from that of its demonstrations.
To find out, we introduce \textbf{\method}, a benchmark built from bimanual demonstrations in which the two arms no longer share one policy.
The learned policy controls only the left arm, and the right arm moves on its own as the partner.
The partner keeps its role and trajectory but changes its timing by pausing or by moving slower or faster.
We find that the success rates of current policies drop sharply under these changes.
When the partner takes a long pause at a point where the left arm must wait for it, as in a handover, the success rate of $\pi_{0.5}$ falls from 46\% to 10\%.
Yet the same policy recovers its full 46\% success if held still until the partner is ready.
The policies know what to do, but not when.
They follow the timing of their demonstrations rather than their partner's.
We trace this to \emph{action leakage} in action chunking.
While a policy waits, the chunk of actions it learns to predict already contains the departure that follows the wait, so it learns to guess when to move on instead of waiting for its partner.
We propose \textbf{Fermata}, three simple remedies that prevent early departures: they replace the leaked departure with the held waiting pose, mask it from the loss, or hold the left arm with a learned wait detector.
Each remedy more than doubles the success rate of $\pi_{0.5}$ under long pauses, from 10\% to between 27\% and 34\%.
On a physical bimanual robot, replacing this departure with the held waiting pose raises success under an 8\,s pause from 22\% to 50\%.
\end{abstract}

\begin{document}

\maketitle

\section{Introduction}
\label{sec:intro}

Lifting a pot with a partner is a matter of timing.
The robot arm and its partner, whether another robot or a person, must each grasp a handle and lift at the same moment, as if they were one body.
A single bimanual policy does this easily, because it commands both arms jointly.
Once the arms are controlled independently, however, the robot arm cannot know in advance when the partner will grasp its handle.
Keeping pace with the partner is thus essential, even when it knows exactly what to do.
We ask: \emph{can a learned policy keep pace with a partner whose timing differs from that of its training demonstrations?}

Collaboration with an uncontrolled partner can involve much more than timing: the partner may take a different role, follow a different trajectory, or pursue a different goal, and the arm must then infer its intent.
Prior studies have observed timing failures, such as delayed teammates stalling independently trained robot policies~\cite{chen2026sai} or action-chunking policies helping a person too early by handing over a tool before the person is ready~\cite{xu2026learningtoassist}, in settings where these factors vary together.
To isolate timing from roles and intent, we introduce \textbf{\method}, a controlled benchmark that partitions each bimanual setup into an \emph{ego}, the left arm controlled by the policy under evaluation, and a \emph{partner}, the right arm replaying its demonstrated trajectory (\cref{fig:teaser,tab:rel_works}).
Across ten tasks covering joint lifting, handover, division of labor, and support, both arms keep their demonstrated roles and trajectories while we change only the partner's timing, pausing it at the point where the ego must wait for 1--2\,s or 8--16\,s, or moving it at $0.5\times$ or $1.5\times$ speed.
Under our standard protocol, each policy is trained once on the original demonstrations and evaluated unchanged under all conditions, covering monolithic policies, dual systems that pair a subtask planner with an action policy, and an oracle reference.

Changing only the partner's timing severely degrades current policies (\cref{tab:main_results}).
$\pi_{0.5}$~\cite{intelligence2025pi05}, fine-tuned on the original demonstrations, succeeds in 46.4\% of episodes when the partner keeps its demonstrated timing.
When the partner pauses for 8--16\,s at a point where the ego must wait for it, its success rate falls to 9.8\%.
Diffusion Policy (DP)~\cite{chi2023diffusionpolicy}, world-action models (WAMs)~\cite{yuan2026fastwam,guo2026vpp2}, and dual-system policies fail in the same way.
Two intuitive approaches fail to resolve this problem.
Conditioning $\pi_{0.5}$ on the partner's joint state barely changes its success under timing shifts (App.~\ref{sec:other_baselines}).
Training it on \emph{timing-perturbed demonstrations}, in which the partner pauses or changes speed and the ego keeps pace with it, raises its success under these pauses only from 9.8\% to 15.8\% (\cref{sec:timing_perturbed}).
To isolate the cause, we use an oracle gate that controls only when $\pi_{0.5}$ departs from each wait.
The oracle reads the partner's progress from privileged simulator state and holds $\pi_{0.5}$ until the partner's \emph{cue}, the partner action that the ego waits for, such as grasping the other handle.
With this oracle, the success of $\pi_{0.5}$ rises from 9.8\% back to 46.4\%, the same as without pauses.
The policies know what to do, but not when.
When the partner pauses a second longer, the departure of $\pi_{0.5}$ shifts by only 0.11\,s on average, and in eight of the ten tasks it does not shift at all (\cref{sec:departure_timing}).

We trace these early departures to \emph{action leakage}~\cite{xu2026learningtoassist} in action chunking (\cref{sec:leakage_analysis}).
While the ego waits, the target chunk it is trained to predict already includes the departure that follows the wait, so the policy learns to guess when the cue will come; because a chunk runs open-loop, it executes the guessed departure whether or not the cue has come.
This is also why timing-perturbed demonstrations barely help: target chunks overlapping the end of a wait still contain the departure, and repeated queries during a long pause eventually trigger one (App.~\ref{sec:long_pauses}).
Using wait intervals marked on the demonstrations by task rules, we therefore propose \textbf{Fermata}, three simple remedies that prevent early departures during a wait (\cref{sec:baseline}).

Fermata-hold replaces the leaked departure in the training targets with the pose the ego holds, which trains the policy to stay still for as long as the wait lasts, and Fermata-mask removes it from the training loss.
At test time, as long as the first few predicted actions hold the current pose, both execute only these and re-plan, allowing the ego to depart soon after the cue appears.
Fermata-gate instead leaves the policy unchanged and holds the ego with a binary gate that detects waits from the camera and joint observations.
None of the three reads privileged state at test time like the oracle gate, and each more than doubles the success of $\pi_{0.5}$ under 8--16\,s pauses (\cref{tab:main_results}).
Fermata-hold and Fermata-mask add no module at test time, and Fermata-gate raises this success the most.
In seven of the ten tasks, Fermata-hold now waits out nearly all of the added pause before departing (\cref{sec:departure_follow}).
Across WAMs, all three remedies likewise more than double success under long pauses and slowdowns; while Fermata-hold lowers success under the demonstrated timing and at $1.5\times$ speed, Fermata-mask and Fermata-gate avoid this trade-off (\cref{tab:main_results}).
On a physical bimanual robot, Fermata-hold, which requires no extra detector at deployment, raises success under an 8\,s pause from 22\% to 50\% (\cref{sec:real}).

Our contributions are:
\begin{itemize}[leftmargin=*,itemsep=1pt,topsep=2pt]
  \item A controlled formulation of collaboration with an uncontrolled partner, in which only the partner's timing changes while both arms keep their demonstrated roles and trajectories.
  \item \textbf{\method}, a ten-task benchmark that pauses the partner at task-critical points or changes its speed, and an evaluation of monolithic and dual-system policies under these shifts, with a departure-timing analysis measuring how closely their departures track the partner's pause.
  \item \textbf{Fermata}, three simple remedies for action leakage that share the wait labels marked by task rules: Fermata-hold and Fermata-mask train the policy to hold its pose or mask the departure from the loss during a wait, re-planning while the leading predicted actions hold, and Fermata-gate holds the ego with a learned wait detector. None uses privileged state at test time, and Fermata-hold also raises success on a physical robot.
\end{itemize}

\section{Related Work}
\label{sec:related}

\begin{wrapstuff}[r,width=0.5\linewidth,top=0]
\centering
\captionof{table}{\textbf{Comparison with related studies.} Only \method{} shifts both the pause and the speed of the partner. \textit{Exist}: separate partner; \textit{Unseen}: held-out partners; \textit{Man.}: low-level manipulation actions; \textit{Pause}, \textit{Speed}: beyond the training range.}
\label{tab:rel_works}
\vspace{2pt}
\scriptsize
\renewcommand{\xmark}{\textcolor{black!35}{\ding{55}}}
\setlength{\tabcolsep}{1.7pt}
\renewcommand{\arraystretch}{1.08}
\def\grp#1{\textcolor{black!65}{\tiny\textit{#1}}}
\begin{tabular}{@{}c@{\hspace{3pt}}lcccccc@{}}
\toprule
& & \multicolumn{2}{c}{\textbf{Partner}} & \multicolumn{3}{c}{\textbf{Capability}} & \textbf{Eval.} \\
\cmidrule(lr){3-4}\cmidrule(lr){5-7}\cmidrule(l){8-8}
& \textbf{Study} & Exist & Unseen & Man. & Pause & Speed & \shortstack{Sim./\\Real} \\
\midrule
\multirow{6}{*}{\rotatebox[origin=c]{90}{\grp{Manip. partners}}}
& HandoverSim~\cite{chao2022handoversim} & \cmark & \cmark & \cmark & \xmark & \xmark & \cmark/\cmark \\
& GenH2R~\cite{wang2024genh2r} & \cmark & \cmark & \cmark & \xmark & \xmark & \cmark/\cmark \\
& RoboFactory~\cite{qin2025robofactory} & \cmark & \xmark & \cmark & \xmark & \xmark & \cmark/\xmark \\
& HABIT~\cite{song2026habit} & \cmark & \cmark & \cmark & \xmark & \xmark & \xmark/\cmark \\
& HRIBench~\cite{liu2026hribench} & \cmark & \cmark & \cmark & \xmark & \xmark & \cmark/\cmark \\
& DynaMAC~\cite{dynamac2026} & \cmark & \cmark & \cmark & \xmark & \xmark & \cmark/\cmark \\
\midrule
\multirow{4}{*}{\rotatebox[origin=c]{90}{\grp{Multi-agent}}}
& Overcooked-AI~\cite{carroll2019overcooked} & \cmark & \cmark & \xmark & \xmark & \xmark & \cmark/\xmark \\
& Habitat 3.0~\cite{puig2024habitat3} & \cmark & \cmark & \xmark & \xmark & \xmark & \cmark/\xmark \\
& ZSC-Eval~\cite{wang2024zsceval} & \cmark & \cmark & \xmark & \xmark & \xmark & \cmark/\xmark \\
& PARTNR~\cite{chang2024partnr} & \cmark & \cmark & \xmark & \xmark & \xmark & \cmark/\xmark \\
\midrule
\multirow{3}{*}{\rotatebox[origin=c]{90}{\grp{Timing}}}
& SAI~\cite{chen2026sai} & \cmark & \xmark & \cmark & \xmark & \xmark & \xmark/\cmark \\
& CTR~\cite{hu2026ctr} & \xmark & \cmark & \cmark & \cmark & \xmark & \cmark/\cmark \\
& Learning to Assist~\cite{xu2026learningtoassist} & \cmark & \cmark & \cmark & \cmark & \xmark & \xmark/\cmark \\
\midrule
\rowcolor{cmpOurs}
& \textbf{\method{} (ours)} & \cmark & \cmark & \cmark & \cmark & \cmark & \cmark/\cmark \\
\bottomrule
\end{tabular}
\end{wrapstuff}

\paragrapht{Robot manipulation benchmarks and partner conditions.}
Generalization benchmarks vary objects, scenes, cameras, or instructions~\cite{pumacay2024colosseum,fei2025liberoplus}.
Bimanual benchmarks provide tasks and demonstrations for policies that control both arms~\cite{grotz2024peract2,chernyadev2024bigym,mu2025robotwin,chen2025robotwin2,chen2026robodojo}, and dynamic-manipulation benchmarks evaluate moving objects in simulation and on physical robots~\cite{domino2026}.
Partner benchmarks use trained robot teammates, replayed or synthesized human motions, or human participants, varying partner identity, trajectory, or handover location~\cite{qin2025robofactory,chao2022handoversim,wang2024genh2r,song2026habit,liu2026hribench,dynamac2026}.
\method instead holds roles and trajectories fixed and varies only partner timing to evaluate its effect on collaboration (\cref{tab:rel_works}).

\paragrapht{Timing in teamwork.}
Ad hoc teamwork and zero-shot coordination study cooperation without prior agreement~\cite{stone2010aht,barrett2017plastic,hu2020otherplay,strouse2021fcp,carroll2019overcooked,wang2024zsceval,puig2024habitat3}.
Partner-aware planners schedule activities around a human's progress~\cite{shah2011chaski,levine2014pike} or infer teammate intent~\cite{zhang2024proagent}, while household benchmarks evaluate coordination through high-level skill primitives~\cite{chang2024partnr}.
These studies coordinate discrete actions, activities, or high-level skills, whereas \method evaluates continuous low-level robot motions relative to a partner.

\paragrapht{Monolithic and dual-system policies.}
Generalist vision-language-action models (VLAs) generate robot actions from visual observations and task instructions~\cite{black2024pi0,intelligence2025pi05,dexmal2026dm05,bjorck2025gr00t}.
WAMs use priors from pretrained video diffusion models for robot control~\cite{yuan2026fastwam,guo2026vpp2}.
Bimanual policies can generate per-arm actions with cross-arm information exchange~\cite{twinvla2026,decoupled2025}, which is unavailable with an uncontrolled partner.
Dual-system policies separate high-level reasoning (S2) from low-level action generation (S1)~\cite{cui2025openhelix,shi2025hirobot,fastinslow2025,choi2026ponderpounce,dai2026robomme}.
We compare monolithic and dual-system policies under partner timing shifts.

\paragrapht{Action chunking and premature departures.}
Action Chunking with Transformers (ACT) and DP predict sequences of future actions~\cite{zhao2023act,chi2023diffusionpolicy}.
Prior work trains coupled robot pairs to wait for a delayed partner~\cite{chen2026sai} or reduces spurious cross-arm schedule coupling within a centralized bimanual policy under single-arm pauses~\cite{hu2026ctr}.
In human-robot interaction, Learning to Assist~\cite{xu2026learningtoassist} identifies \emph{action leakage}, where predicted chunks cross human intent boundaries and trigger premature handovers.
It mitigates leakage at inference time by steering policies toward waiting poses and leaves training-time remedies to future work.
We find that the same leakage drives early departures across the collaborative tasks of \method and keeps the departure of $\pi_{0.5}$ nearly independent of the length of the partner's pause (\cref{sec:departure_timing}).
\method studies both early departures and late arrivals under such timing shifts (\cref{sec:leakage_analysis}), and Fermata provides three simple remedies for early departures: replacing or masking the departure in target chunks that overlap a wait at training time, or holding the ego with a learned wait detector at execution (\cref{sec:baseline}).

\section{The \method Benchmark}
\label{sec:benchmark}

\subsection{Problem setup}
\label{sec:setup}
In \method, we assume a bimanual robot whose left arm is controlled by the ego policy under evaluation and whose right arm is controlled by a partner that replays recorded commands.
We formulate each episode as a partially observable Markov decision process for the ego, in which the partner is part of the transition dynamics and its internal state, such as its progress along its trajectory, is hidden from the ego.
A test partner changes these dynamics but not the ego's observation and action spaces.

\begin{wrapfigure}[16]{r}{0.5\linewidth}
  \vspace{-12pt}
  \centering
  \includegraphics[width=\linewidth]{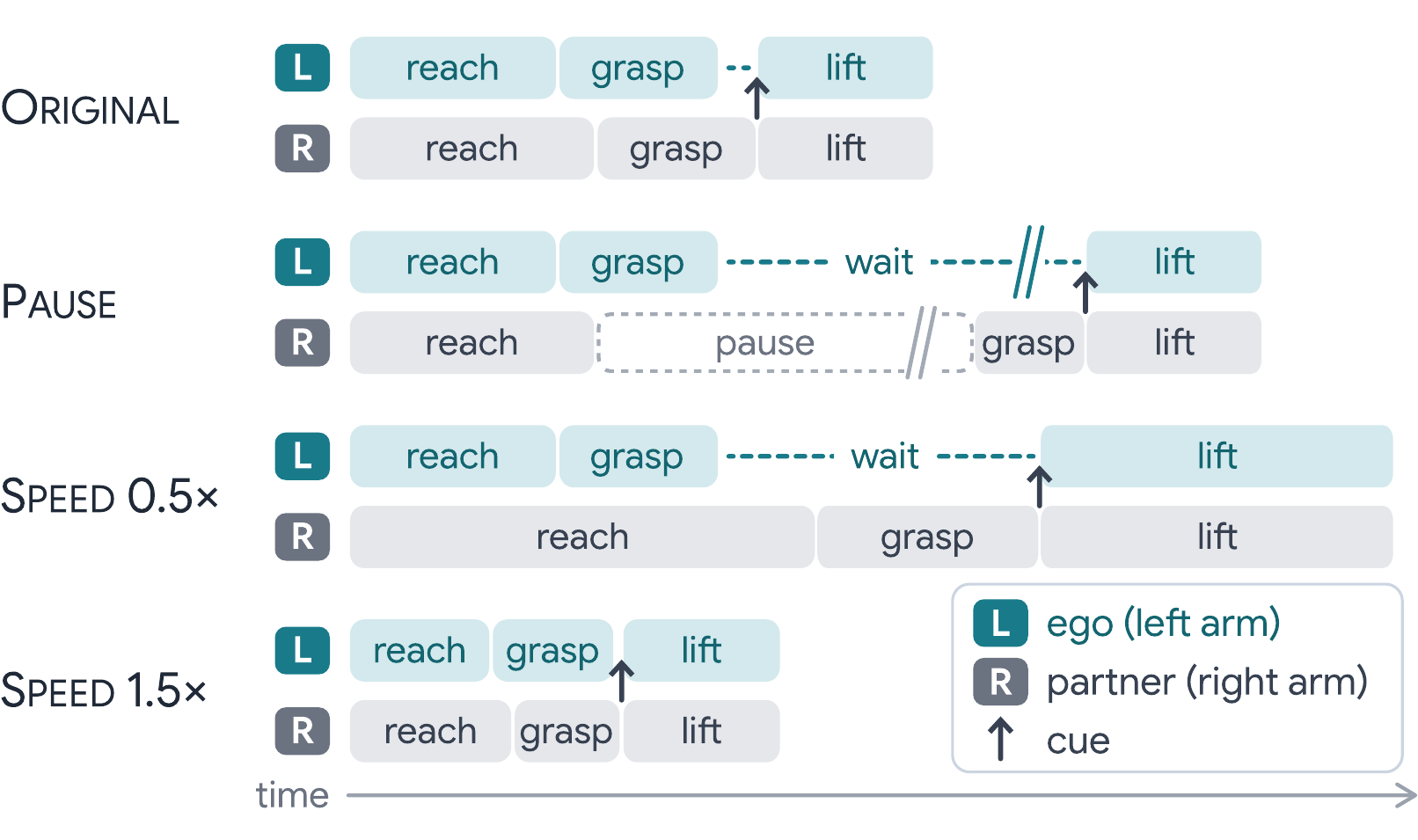}
  \caption{\textbf{Test partner conditions.}
  The right arm (R, partner) follows the demonstrated timing (\cDemo{}), pauses before its cue for 1 or 2\,s or for 8 or 16\,s (\cPause{}), or moves at $0.5\times$ or $1.5\times$ speed (\cSpeed{}).}
  \label{fig:partner_conditions}
  \vspace{-10pt}
\end{wrapfigure}

At every control step, the ego policy receives the task instruction, the images of the head and left-wrist cameras, and the left-arm joint state.
It outputs joint targets and a gripper command for the left arm.
Under the standard observation setting, the ego observes the partner only through the head camera and its own wrist camera, without access to the partner's wrist camera, joint state, or plan.
The state-input ablation in App.~\ref{sec:other_baselines} additionally provides the partner's state.
An episode terminates upon success or when the time budget is exhausted.

In collaboration, the ego often cannot continue until its partner has reached a certain point.
In Lift Pot, for example, the left arm cannot lift the pot until the right arm grasps the opposite handle.
We call the point in the ego's progress at which it must wait for the partner a \emph{critical point}, and the partner action that ends this wait its \emph{cue}.
Because the partner's state is hidden, the ego must infer the cue from its observations.
To place partner pauses and evaluate timing, we define the cue of each task with rules over the simulator state (App.~\ref{sec:benchmark_details}).

\subsection{Test partners}
\label{sec:partners}
\begin{figure*}[t]
  \centering
  \includegraphics[width=\textwidth]{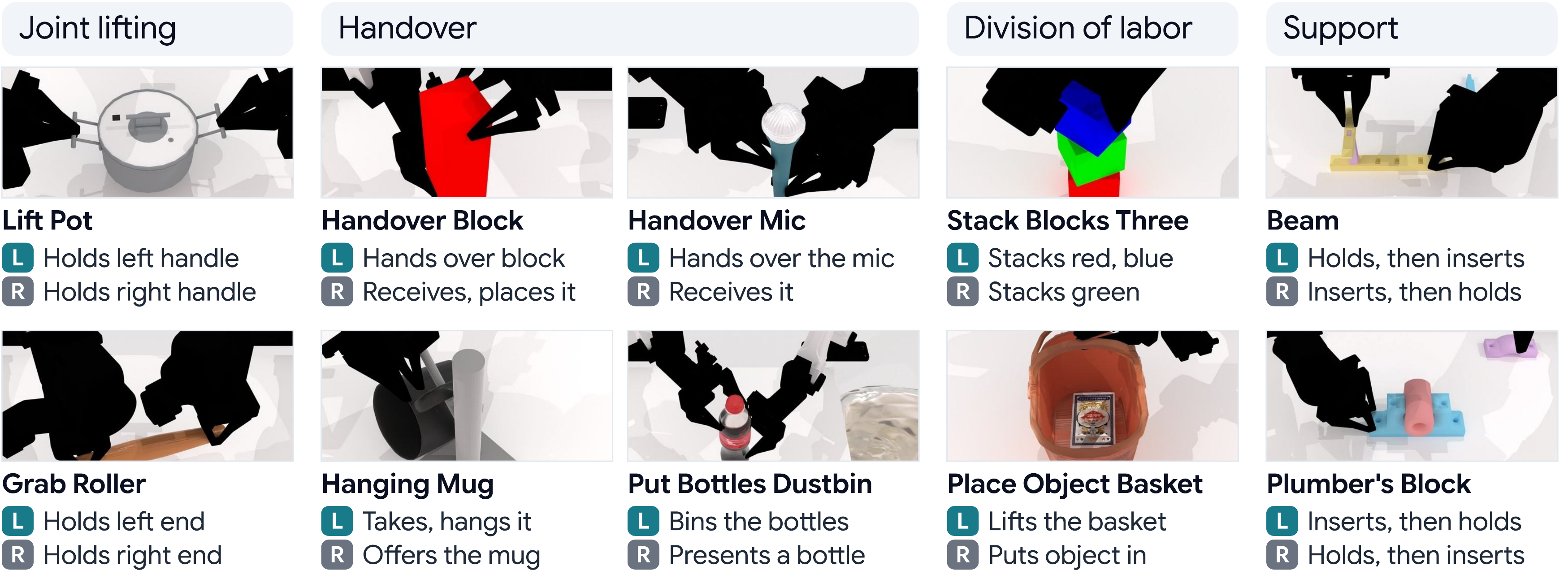}
  \caption{\textbf{Tasks in \method{}.} The tasks are grouped by how the two arms depend on each other: joint lifting, handover, division of labor, and support.
  Each card shows a simulated task and the demonstrated roles of the left arm (L, ego) and right arm (R, partner).}
  \label{fig:tasks}
\end{figure*}

We train the ego on the original demonstrations and evaluate it with test partners under the three conditions in \cref{fig:partner_conditions}.
\cDemo{} replays the partner at its demonstrated timing.
\cPause{} holds the partner before its cue for 1 or 2\,s or for 8 or 16\,s, reported as two ranges, 1--2\,s and 8--16\,s, and \cSpeed{} moves it at $0.5\times$ or $1.5\times$ speed.
The training demonstrations contain only \cDemo{}, so both \cPause{} and \cSpeed{} are timing shifts that the ego has not seen in training.
The partner applies these shifts independently of the ego's progress.
An ego that moves too late can therefore fail as well, for example when the partner lifts the pot before the ego has grasped its handle; App.~\ref{sec:additional_results} analyzes these failures and evaluates reactive partners.

Each task has 50 test scenes reused across conditions: all 50 run under \cDemo{}, the first 25 under 1\,s and 8\,s pauses and $0.5\times$ speed, and the last 25 under 2\,s and 16\,s pauses and $1.5\times$ speed (App.~\ref{sec:benchmark_details}).

\subsection{Tasks}
\label{sec:tasks}
\method comprises ten tasks: eight tasks from RoboTwin~2.0~\cite{chen2025robotwin2} and two assembly tasks from Fabrica~\cite{tian2025fabrica}, each extended with one or more critical points and the partner conditions (\cref{fig:tasks}).
All tasks are simulated in SAPIEN~\cite{xiang2020sapien} on a bimanual YAM robot whose arms each have six joints and a parallel gripper, with a head camera and a camera on each wrist.
We categorize the tasks by the dependency between the two arms: in \emph{joint lifting}, both arms jointly manipulate a single object; in \emph{handover}, an object is transferred from one arm to the other; in \emph{division of labor}, each arm manipulates its own objects in a prescribed order; and in \emph{support}, one arm holds an object while the other works on it. App.~\ref{sec:benchmark_details} specifies each task.

\subsection{Demonstrations}
\label{sec:data}
For each task, an expert records 52 original demonstrations without pauses or speed changes (\cDemo{} in \cref{fig:partner_conditions}); \cref{sec:timing_perturbed} adds timing-perturbed demonstrations for diagnostic ablations.
Each demonstration records the three cameras, the joint states and actions of both arms, and subtask labels of both arms in a vocabulary shared across tasks.
Training, validation, and evaluation use disjoint scene seeds.

\subsection{Evaluation}
\label{sec:protocol}
\paragrapht{Simulation.}
Policies run at about 16.7\,Hz, so a chunk of 32 actions spans 1.92\,s.
For all policies, the simulation is suspended during action inference.
Each episode's time budget extends the task's base budget by the duration of the partner's pause or by the extra time the slowed partner takes, so a timing shift never shortens the time available to the ego.
An episode is deemed successful when the task goal is met and contact-based checks verify that the collaboration took place.
Each policy is evaluated on 2,000 episodes: 500 under \cDemo{}, 500 under each pause range, and 250 at each speed.
We report the success rate under each condition, its unweighted mean over the four timing shifts (perturbed mean), and the share of the scenes solved under \cDemo{} that are also solved under a timing shift, pooled over the four shifts (paired success).
App.~\ref{sec:benchmark_details} specifies the control rates, time budgets, contact checks, and scene seeds.

\paragrapht{Real world.}
We reproduce Lift Pot, Handover Mic, and Stack Blocks Three on a physical bimanual YAM robot, with a teleoperated partner under \cDemo{} and with an 8\,s pause (\cref{sec:real}).

\section{Evaluating Policies with Unseen Partners}
\label{sec:eval}

\subsection{Evaluation setup}
\label{sec:eval_setup}
We compare policies trained from scratch, pretrained VLAs, WAMs, and dual-system policies under the same partner conditions.
All action policies in the main comparison are trained on the original left-arm demonstrations.
We train each action policy as a single multi-task model on the demonstrations of all tasks for 20k steps with AdamW~\cite{loshchilov2019adamw} and a warmup-stable-decay learning-rate schedule~\cite{hu2024minicpm}, and evaluate the final checkpoint (App.~\ref{sec:implementation}).
At evaluation time, they control only the left arm and receive the head and left-wrist images and the left-arm joint state, across 2,000 episodes.

\begin{table}[t]
\centering
\small
\setlength{\tabcolsep}{5pt}
\definecolor{oracleGray}{gray}{0.42}
\newcommand*{\og}[1]{{\color{oracleGray}#1}}
\caption{\textbf{Success rate (\%) under each partner condition.}
Shaded rows add Fermata-hold, Fermata-mask, or Fermata-gate (\cref{sec:baseline}), and gray rows use privileged state at test time (\cref{sec:oracle}).
Perturbed mean and paired success follow \cref{sec:protocol}.
Bold and underline mark the best and second-best non-gray values.}
\label{tab:main_results}
\begin{tabular}{@{}lccccccc@{}}
\toprule
& & \multicolumn{2}{c}{\cPause} & \multicolumn{2}{c}{\cSpeed} & & \\
\cmidrule(lr){3-4}\cmidrule(lr){5-6}
Policy & \cDemo & 1--2\,s & 8--16\,s & $0.5\times$ & $1.5\times$ & \shortstack{Pert.\\mean} & \shortstack{Paired\\succ.} \\
\midrule
\textit{Monolithic} & & & & & & & \\
\ DP~\cite{chi2023diffusionpolicy} & 30.8 & 17.0 & 7.6 & 13.2 & 28.0 & 16.5 & 33.1 \\
\rowcolor{cmpOurs}
\multicolumn{1}{@{}>{\columncolor{cmpOurs}[0pt][\tabcolsep]}l}{\quad + Fermata-hold} & 21.2 & 17.4 & 9.6 & 16.0 & 15.6 & 14.7 & \multicolumn{1}{>{\columncolor{cmpOurs}[\tabcolsep][0pt]}c@{}}{29.9} \\
\rowcolor{cmpOurs}
\multicolumn{1}{@{}>{\columncolor{cmpOurs}[0pt][\tabcolsep]}l}{\quad + Fermata-mask} & 25.8 & 17.8 & 10.4 & 17.2 & 22.4 & 17.0 & \multicolumn{1}{>{\columncolor{cmpOurs}[\tabcolsep][0pt]}c@{}}{32.6} \\
\rowcolor{cmpOurs}
\multicolumn{1}{@{}>{\columncolor{cmpOurs}[0pt][\tabcolsep]}l}{\quad + Fermata-gate} & 29.4 & 23.8 & 23.2 & 21.2 & 22.0 & 22.6 & \multicolumn{1}{>{\columncolor{cmpOurs}[\tabcolsep][0pt]}c@{}}{53.7} \\
\og{\quad + oracle gate} & \og{29.8} & \og{27.8} & \og{27.4} & \og{21.6} & \og{24.8} & \og{25.4} & \og{64.2} \\
\addlinespace[2pt]
\ $\pi_{0.5}$~\cite{intelligence2025pi05} & 46.4 & 26.2 & 9.8 & 12.4 & \underline{39.2} & 21.9 & 38.1 \\
\rowcolor{cmpOurs}
\multicolumn{1}{@{}>{\columncolor{cmpOurs}[0pt][\tabcolsep]}l}{\quad + Fermata-hold} & 44.8 & 37.0 & 28.6 & 32.8 & 32.0 & 32.6 & \multicolumn{1}{>{\columncolor{cmpOurs}[\tabcolsep][0pt]}c@{}}{63.5} \\
\rowcolor{cmpOurs}
\multicolumn{1}{@{}>{\columncolor{cmpOurs}[0pt][\tabcolsep]}l}{\quad + Fermata-mask} & \underline{48.0} & \underline{40.6} & 26.6 & \underline{34.4} & \textbf{39.6} & 35.3 & \multicolumn{1}{>{\columncolor{cmpOurs}[\tabcolsep][0pt]}c@{}}{63.6} \\
\rowcolor{cmpOurs}
\multicolumn{1}{@{}>{\columncolor{cmpOurs}[0pt][\tabcolsep]}l}{\quad + Fermata-gate} & \textbf{48.8} & \textbf{43.0} & \textbf{34.2} & 29.6 & 38.8 & \textbf{36.4} & \multicolumn{1}{>{\columncolor{cmpOurs}[\tabcolsep][0pt]}c@{}}{\underline{67.2}} \\
\og{\quad + oracle gate} & \og{51.6} & \og{47.8} & \og{46.4} & \og{34.8} & \og{36.4} & \og{41.4} & \og{79.3} \\
\addlinespace[2pt]
\ FastWAM~\cite{yuan2026fastwam} & 37.2 & 20.2 & 4.2 & 8.8 & 26.4 & 14.9 & 30.3 \\
\rowcolor{cmpOurs}
\multicolumn{1}{@{}>{\columncolor{cmpOurs}[0pt][\tabcolsep]}l}{\quad + Fermata-hold} & 35.6 & 30.4 & 21.6 & 28.0 & 20.0 & 25.0 & \multicolumn{1}{>{\columncolor{cmpOurs}[\tabcolsep][0pt]}c@{}}{56.0} \\
\rowcolor{cmpOurs}
\multicolumn{1}{@{}>{\columncolor{cmpOurs}[0pt][\tabcolsep]}l}{\quad + Fermata-mask} & 40.2 & 33.2 & 21.0 & 26.8 & 24.4 & 26.4 & \multicolumn{1}{>{\columncolor{cmpOurs}[\tabcolsep][0pt]}c@{}}{57.2} \\
\rowcolor{cmpOurs}
\multicolumn{1}{@{}>{\columncolor{cmpOurs}[0pt][\tabcolsep]}l}{\quad + Fermata-gate} & 36.0 & 33.2 & 25.4 & 25.6 & 24.4 & 27.1 & \multicolumn{1}{>{\columncolor{cmpOurs}[\tabcolsep][0pt]}c@{}}{66.1} \\
\og{\quad + oracle gate} & \og{37.2} & \og{36.2} & \og{34.8} & \og{25.2} & \og{24.4} & \og{30.2} & \og{75.6} \\
\addlinespace[2pt]
\ VPP2~\cite{guo2026vpp2} & 43.6 & 23.0 & 8.0 & 12.0 & 36.8 & 20.0 & 34.7 \\
\rowcolor{cmpOurs}
\multicolumn{1}{@{}>{\columncolor{cmpOurs}[0pt][\tabcolsep]}l}{\quad + Fermata-hold} & 35.0 & 31.8 & 21.6 & 24.8 & 23.2 & 25.4 & \multicolumn{1}{>{\columncolor{cmpOurs}[\tabcolsep][0pt]}c@{}}{53.1} \\
\rowcolor{cmpOurs}
\multicolumn{1}{@{}>{\columncolor{cmpOurs}[0pt][\tabcolsep]}l}{\quad + Fermata-mask} & 45.2 & 35.6 & 19.2 & 29.2 & 33.2 & 29.3 & \multicolumn{1}{>{\columncolor{cmpOurs}[\tabcolsep][0pt]}c@{}}{55.0} \\
\rowcolor{cmpOurs}
\multicolumn{1}{@{}>{\columncolor{cmpOurs}[0pt][\tabcolsep]}l}{\quad + Fermata-gate} & 42.6 & \underline{40.6} & \underline{32.8} & \textbf{35.6} & 32.8 & \underline{35.5} & \multicolumn{1}{>{\columncolor{cmpOurs}[\tabcolsep][0pt]}c@{}}{\textbf{72.3}} \\
\og{\quad + oracle gate} & \og{46.4} & \og{43.8} & \og{42.8} & \og{35.6} & \og{36.8} & \og{39.8} & \og{79.2} \\
\midrule
\textit{Dual-system} & & & & & & & \\
\ Qwen~\cite{qwen35} + $\pi_{0.5}$ & 43.6 & 21.0 & 6.0 & 14.8 & 38.0 & 20.0 & 34.3 \\
\rowcolor{cmpOurs}
\multicolumn{1}{@{}>{\columncolor{cmpOurs}[0pt][\tabcolsep]}l}{\quad + Fermata-hold} & 38.0 & 27.6 & 10.6 & 16.8 & 30.0 & 21.3 & \multicolumn{1}{>{\columncolor{cmpOurs}[\tabcolsep][0pt]}c@{}}{42.6} \\
\addlinespace[2pt]
\og{\ Oracle S2 + $\pi_{0.5}$} & \og{42.2} & \og{32.6} & \og{13.2} & \og{17.2} & \og{37.2} & \og{25.1} & \og{44.2} \\
\rowcolor{cmpOurs}
\multicolumn{1}{@{}>{\columncolor{cmpOurs}[0pt][\tabcolsep]}l}{\og{\quad + Fermata-hold}} & \og{51.0} & \og{45.6} & \og{34.8} & \og{38.0} & \og{39.2} & \og{39.4} & \multicolumn{1}{>{\columncolor{cmpOurs}[\tabcolsep][0pt]}c@{}}{\og{72.9}} \\
\bottomrule
\end{tabular}
\end{table}

\paragrapht{Monolithic policies.}
DP~\cite{chi2023diffusionpolicy} uses its public implementation with a ResNet-18~\cite{he2016deep} image encoder and is trained from scratch.
$\pi_{0.5}$~\cite{intelligence2025pi05} is fine-tuned from pretrained weights.
The WAMs FastWAM~\cite{yuan2026fastwam} and VPP2~\cite{guo2026vpp2} include future-observation prediction in their training objectives.
The VLA and WAMs receive the full task instruction.

\paragrapht{Dual-system policies.}
We adapt RoboMME's SimpleSG+QwenVL design~\cite{dai2026robomme}, pairing a Qwen3.5-9B subtask planner (S2)~\cite{qwen35} with a $\pi_{0.5}$ action policy (S1).
We fine-tune S2 on subtask labels using the current image, task instruction, and subtask history.
We train S1 on left-arm demonstrations labeled by subtask, conditioning it on the current images, left-arm state, task instruction, and current subtask.
As in RoboMME, the target chunks of S1 continue across subtask boundaries.

\subsection{Performance under partner conditions}
\label{sec:rq1}
\Cref{tab:main_results} reports success under each partner condition.
Every policy drops in success when the partner pauses or slows down, and the drop grows with the pause length.
Under 8--16\,s pauses, the success of the four monolithic policies falls from 30.8--46.4\% under \cDemo{} to 4.2--9.8\% (and the dual-system policy from 43.6\% to 6.0\%), with perturbed means of 14.9--21.9\%.
At $1.5\times$ speed, the drop is smaller and differs across policies.
Of the scenes that these policies solve under \cDemo{}, they still solve only 30.3--38.1\% under the timing shifts (paired success).
App.~\ref{sec:additional_results} reports success per task and the scenes that switch between success and failure under the shifts.

\subsection{When do the policies fail?}
\label{sec:departure_timing}
\begin{figure}[t]
  \centering
  \begin{minipage}[t]{0.48\linewidth}
  \centering
  \includegraphics[width=\linewidth]{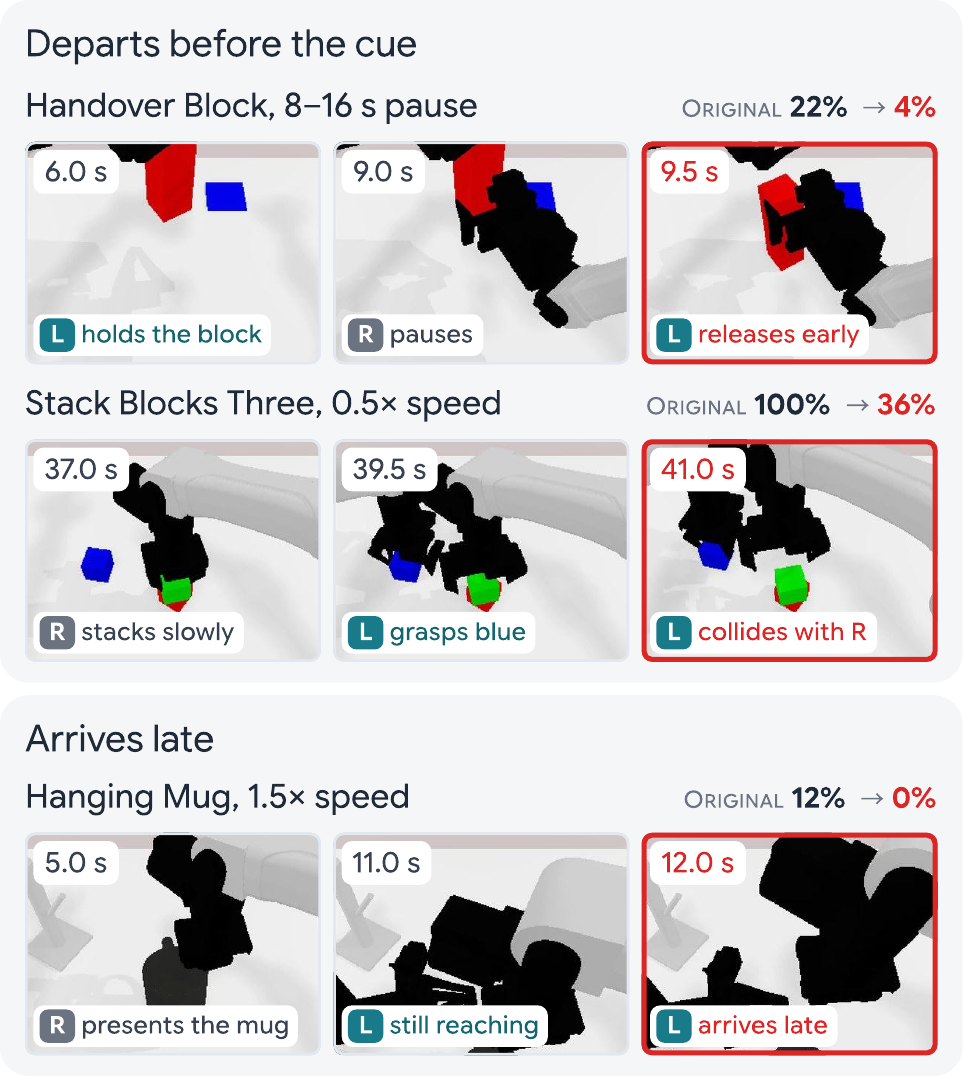}
  \caption{\textbf{Failure types of $\pi_{0.5}$.} Each row shows one rollout in three head-camera frames.
  A red outline marks the failure. The numbers give the task's success rate under \cDemo{} and under the shown condition.}
  \label{fig:failure_cases}
  \end{minipage}\hfill
  \begin{minipage}[t]{0.48\linewidth}
  \centering
  \includegraphics[width=\linewidth]{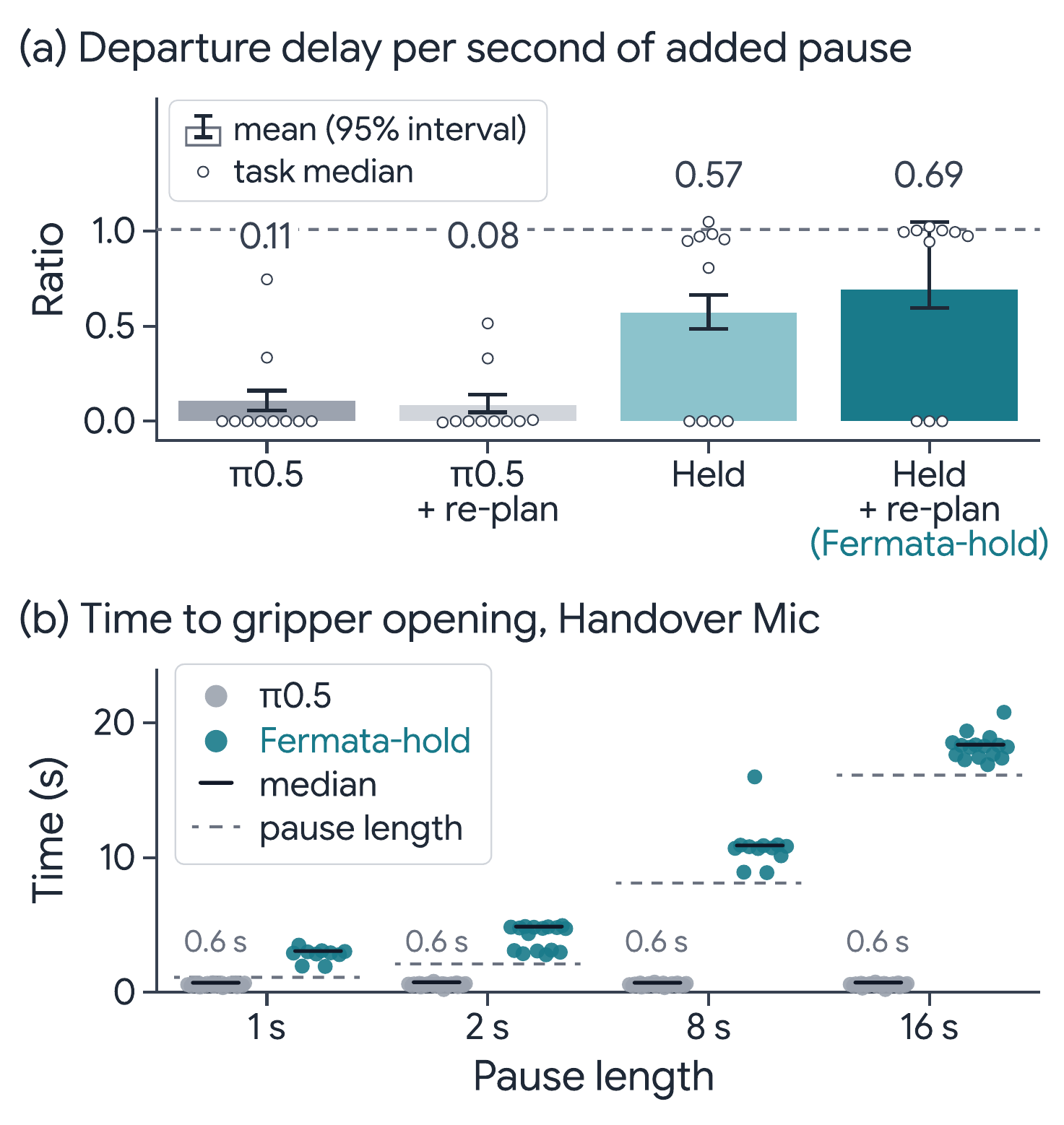}
  \caption{\textbf{Departure timing of the ego under longer pauses.}
  (a)~Pause-follow ratio, the delay of the departure divided by the added pause.
  (b)~Time from the start of the pause to the opening command of the gripper in Handover Mic, for each pause length.}
  \label{fig:departure}
  \end{minipage}
\end{figure}

We investigate when the policies fail by examining their failure cases (\cref{fig:failure_cases}).
The ego has to continue after the partner's cue, but not so late that the partner has finished without it.
The failures accordingly fall into two types.
\emph{Departs before the cue.} The ego moves on although the cue has not come.
Under pauses, it releases the block before the partner has taken it, or lifts the pot before the partner has grasped its handle.
At $0.5\times$ speed, the ego reaches for its next object while the slowed partner is still placing its own and collides with it.
The pause length at which this type appears depends on the task: in Handover Mic, success falls from 98\% under \cDemo{} to 0\% even under 1--2\,s pauses, whereas Stack Blocks Three rarely fails under 1--2\,s pauses but fails under 8--16\,s pauses.
\emph{Arrives late.} The ego reaches the object only after the partner has finished: at $1.5\times$ speed, it reaches the mug or the pot only after the partner has released the mug or lifted the pot.

Waiting for the cue is essential to act in step with the partner, and the failures of the first type suggest that the ego does not wait for it.
We measure this by asking whether the ego departs later when the partner pauses longer.
For each scene, we compare the two episodes that differ only in the length of the pause (1\,s and 8\,s, or 2\,s and 16\,s).
The \emph{pause-follow ratio} is the shift in the ego's departure time (measured from pause onset) per additional second of partner pause (App.~\ref{sec:additional_results}): it is 1 when the ego waits out the added pause, and 0 when it departs at the same time however long the partner pauses.
The ratio of $\pi_{0.5}$ is 0 in eight of the ten tasks and 0.11 on average, and re-planning more often while holding (\cref{sec:replan}) does not raise it (\cref{fig:departure}a).
In Handover Mic, $\pi_{0.5}$ opens its gripper at the same time after the pause starts, whatever the pause length (\cref{fig:departure}b).
In most tasks, the policy thus departs without waiting for its partner.

\subsection{Why do the policies depart early?}
\label{sec:leakage_analysis}
\paragrapht{Unobservable departure times.}
During a wait, the current observation carries no signal of when the partner's cue will come.
In the demonstrations, however, the partner never pauses: once it approaches its cue, the cue and then the ego's departure always follow soon after.
An action-chunking policy such as $\pi_{0.5}$ is trained to reproduce the next $H$ demonstrated actions from each frame, so from these pre-cue frames it predicts a chunk that already contains the departure, although the cue has not come yet.
\emph{Learning to Assist}~\cite{xu2026learningtoassist} terms this \emph{action leakage} in the context of human intent transitions.
We find that action leakage also arises in general collaborative settings, as in the tasks of \method.
The policy thus departs from these frames whether or not the cue has come.

\paragrapht{Open-loop execution.}
At test time, $\pi_{0.5}$ executes the first $K$ of its $H$ predicted actions before it re-plans, and the non-Fermata policies in \cref{tab:main_results} use $K=H=32$.
These $K$ actions run open-loop, so a predicted departure among them is executed whether or not the cue has come.
In Handover Mic, $\pi_{0.5}$ opens its gripper about 0.6\,s after the pause starts, whatever the pause length (\cref{fig:departure}b), well within the 1.92\,s that one chunk of 32 actions spans.
A shorter execution horizon executes less of each prediction and helps where the partner is only slow, but not under long pauses (App.~\ref{sec:additional_ablations}): with $K=4$, success at $0.5\times$ speed rises from 12.4\% to 24.4\%, but success under pauses barely changes.
Executing fewer actions discards a departure late in a chunk, but over a long pause the policy predicts from the unchanged scene many times, and any of these predictions can again contain a departure.
The execution horizon sets how much of a predicted departure runs, not whether the policy predicts one.

\subsection{Diagnostic interventions}
\label{sec:oracle}
\paragrapht{Oracle gate.}
If the policy fails because it departs on a guess, holding it until the cue actually comes should restore success.
We test this with an oracle gate that reads the partner's progress from privileged simulator state, without changing the policy.
When the ego reaches the position where the expert waits in the same scene, the gate holds the ego still until the simulator state shows the cue, for example until the partner has grasped the handed block.
While holding, the ego keeps its last command and drops the rest of its predicted chunk.
After the cue, $\pi_{0.5}$ re-plans from the current observation.
With the oracle gate, $\pi_{0.5}$ succeeds in 46.4\% of episodes under 8--16\,s pauses, against 9.8\% without the gate, close to its success under \cDemo{} with the gate (51.6\%; \cref{tab:main_results}).
Under 8--16\,s pauses, the gate likewise raises the success of DP from 7.6\% to 27.4\%, FastWAM from 4.2\% to 34.8\%, and VPP2 from 8.0\% to 42.8\%.
At $0.5\times$ speed, the gate raises the success of $\pi_{0.5}$ from 12.4\% to 34.8\%.
At $1.5\times$ speed, the partner finishes before the ego arrives, and the gate does not raise the success of $\pi_{0.5}$ (36.4\% against 39.2\%).
The policies thus still know how to finish the task after a pause, and they fail because they depart before the cue.

\paragrapht{Oracle S2.}
A dual system could instead time the departure through its subtask planner.
We test this with an oracle S2 that switches the subtasks of the same S1 according to the source demonstration's schedule, synchronized to the partner's progress.
S1 drops the rest of its chunk and re-plans whenever the subtask changes.
Although the oracle S2 holds S1 in its waiting subtask until the cue, the dual system succeeds in only 13.2\% of episodes under 8--16\,s pauses, against 42.2\% under \cDemo{}, because the target chunks that S1 learns during the waiting subtask still end with the departure.
Switching the subtask at the right time is therefore not enough: the action policy itself must not predict the departure during the wait.

\paragrapht{Timing-perturbed demonstrations.}
\label{sec:timing_perturbed}
The original demonstrations never show the partner pausing or changing speed, so we add 52 \emph{timing-perturbed demonstrations} per task to the training data, in which the partner pauses or changes speed and task rules generate the ego's response (App.~\ref{sec:implementation}).
Training $\pi_{0.5}$ on the original and timing-perturbed demonstrations together raises success only slightly (\cref{tab:baseline_results} in App.~\ref{sec:parts_fermata_hold}).
Success rises from 26.2\% to 33.8\% under 1--2\,s pauses, which lie within the training range, but only from 9.8\% to 15.8\% under 8--16\,s pauses, and at $1.5\times$ speed it falls from 39.2\% to 38.0\%.
The perturbed mean rises from 21.9\% to 26.0\%.
Extending the training pauses to 4--24\,s still fails to stop early departures (App.~\ref{sec:long_pauses}), because target chunks overlapping the end of a wait still contain the departure.
Replacing only this departure with the pose the ego holds during the wait (\cref{sec:hold_through_waits}), on the same data, raises success under 8--16\,s pauses from 15.8\% to 26.8\%.

\section{Fermata: Remedies for Action Leakage}
\label{sec:baseline}
\begin{figure}[t]
  \centering
  \includegraphics[width=\linewidth]{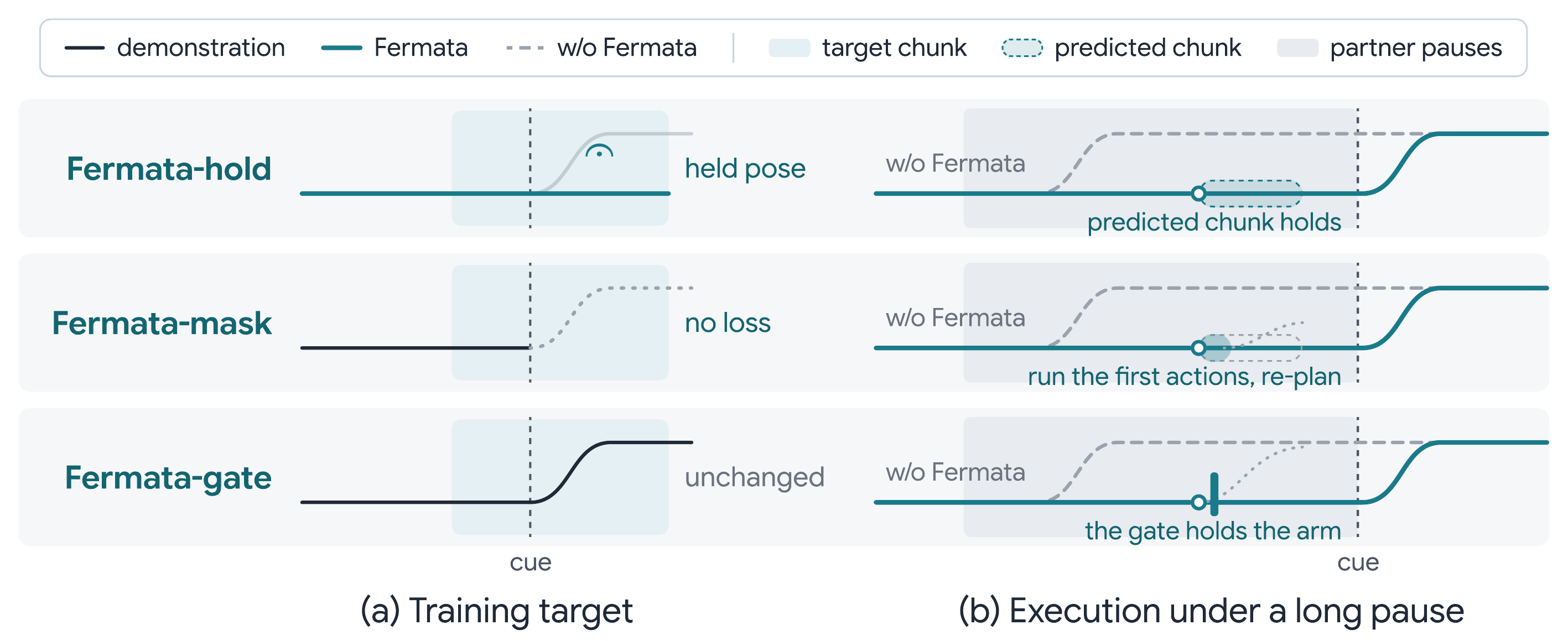}
  \caption{\textbf{Overview of Fermata.}
  (a)~Target chunk from a frame in a wait. The demonstrated chunk contains the lift after the cue (leakage). Fermata-hold replaces these actions with the held pose, Fermata-mask masks them from the loss, and Fermata-gate keeps the demonstrated targets.
  (b)~Execution when the partner pauses. Without Fermata, the policy lifts at its demonstrated time, before the cue. Fermata-hold and Fermata-mask execute only the first 4 of 32 actions while a predicted chunk holds and then re-plan, and Fermata-gate holds the ego while a binary gate predicts a wait.}
  \label{fig:baseline_overview}
\end{figure}

Action leakage arises because the target chunks of a policy during a wait already contain the departure that follows the cue (\cref{sec:leakage_analysis}).
We propose Fermata, three simple remedies that prevent early departures during a wait and use the same wait labels.
Fermata-hold replaces the departure in the training targets with the pose the ego holds (\cref{fig:baseline_overview}a).
Fermata-mask removes the departure from the training loss.
Both re-plan while the predicted actions hold (\cref{fig:baseline_overview}b), so that the policy's own prediction takes the place of the oracle gate.
Fermata-gate leaves the policy unchanged and adds a binary gate that detects waits from the camera and joint observations and holds the ego.
None of the three uses privileged state at test time.
Like a fermata, which holds a note until the conductor releases it, Fermata lets the partner end each wait.

\subsection{Fermata-hold: training without the motion after a wait}
\label{sec:hold_through_waits}
An action-chunking policy predicts a chunk of future actions at every step.
A wait is the interval in which the ego is at a critical point and the partner's cue has not yet come.
We label the waits in the demonstrations with the same simulator-state rules that define the cues (App.~\ref{sec:benchmark_details}).
For every target chunk that reaches the departure of the current or next wait, Fermata-hold replaces the actions from the departure on with the joint and gripper targets that the ego holds right before it, which gives a \emph{held-pose} target chunk (App.~\ref{sec:implementation} gives the exact rule).
Chunks that start after the cue keep the demonstrated chunk as their target, so the policy still learns to depart.
A chunk predicted during a wait then only holds, and the policy predicts the departure only from frames that follow the cue.
We apply these targets to $\pi_{0.5}$ with chunks of 32 actions and train it on the original demonstrations.

\paragrapht{Re-planning while waiting.}
\label{sec:replan}
Under full-chunk execution, the policy executes 32 actions of each chunk before it re-plans.
This long execution horizon keeps the motion smooth, but it runs open-loop: during a wait, the ego keeps holding until the chunk runs out even after the cue, which delays the departure.
With held-pose targets, a chunk predicted during a wait is trained to hold rather than depart, so re-planning while holding shortens this delay.
The \emph{hold check} passes when, in each of the first 4 actions of the predicted chunk, every arm joint stays within 0.01\,rad of the current joint target and the gripper command within 0.01 of the current one on its 0--1 scale.
The policy then executes only these 4 actions and re-plans, and App.~\ref{sec:additional_ablations} compares other hold checks.
Any departure still predicted later in such a chunk is also dropped, and the policy departs only once a new chunk starts with it.
Once a predicted chunk commands motion, the policy executes it in full.

\subsection{Fermata-mask: training without a target for the departure}
\label{sec:fermata_mask}
Fermata-mask selects the same actions of the target chunks as Fermata-hold but sets their loss to zero, so the policy learns the wait without any target for the departure (App.~\ref{sec:chunk_removal}).
Nothing in the targets then holds the ego after the cue, so the departure is not delayed by the targets.
Fermata-mask trains $\pi_{0.5}$ under the same settings and re-plans with the same hold check as Fermata-hold.

\subsection{Fermata-gate: holding the ego with a learned gate}
\label{sec:binary_gate}
Fermata-gate replaces the simulator state of the oracle gate with a binary gate trained on the wait labels.
The gate takes frozen DINOv2~\cite{oquab2024dinov2} features of the head-camera image, the task, and the joint state of the ego over the last 4 frames, and it classifies whether the current frame lies inside a wait.
It predicts once every 4 actions, holds the ego when it predicts a wait in 2 consecutive decisions, and releases the ego when it predicts no wait in 2 consecutive decisions.
While the gate holds, the ego keeps its last command, and at a release the policy predicts a new chunk from the latest observation.
The wait labels start once the ego comes within 3\,cm of its waiting position, before it has stopped there, so a gate that holds as soon as it predicts a wait stops the arm short of its waiting position.
The gate therefore holds only after a stillness check (also used by the oracle gate; App.~\ref{sec:implementation}) confirms that the arm joints of the ego vary by at most 0.01\,rad and the gripper by at most 0.01 over the last 3 observations.
On held-out test scenes, the gate separates the frames inside a wait from the others with a frame-level balanced accuracy of 98.2\% (App.~\ref{sec:fermata_variants}).

\subsection{Results}
\label{sec:baseline_results}
\begin{table*}[!htbp]
\centering
\definecolor{oracleGray}{gray}{0.42}
\newcommand*{\og}[1]{{\color{oracleGray}#1}}
\small
\setlength{\tabcolsep}{4pt}
\caption{\textbf{Remedies for action leakage.}
Success (\%) of $\pi_{0.5}$.
The three Fermata variants are shaded.
Fermata-mask and Fermata-gate use the same wait labels.
Without the stillness check, the gate holds the ego as soon as it predicts a wait; the gray row uses simulator state at test time.}
\label{tab:fermata_variants}
\begin{tabular}{@{}llcccccc@{}}
\toprule
& & & \multicolumn{2}{c}{\cPause} & \multicolumn{2}{c}{\cSpeed} & \\
\cmidrule(lr){4-5}\cmidrule(lr){6-7}
Remedy & Extra at test time & \cDemo & 1--2\,s & 8--16\,s & $0.5\times$ & $1.5\times$ & \shortstack{Perturbed\\mean} \\
\midrule
$\pi_{0.5}$ & -- & 46.4 & 26.2 & 9.8 & 12.4 & 39.2 & 21.9 \\
\rowcolor{cmpOurs}
\multicolumn{1}{@{}>{\columncolor{cmpOurs}[0pt][\tabcolsep]}l}{Fermata-hold} & -- & 44.8 & 37.0 & 28.6 & 32.8 & 32.0 & \multicolumn{1}{>{\columncolor{cmpOurs}[\tabcolsep][0pt]}c@{}}{32.6} \\
\rowcolor{cmpOurs}
\multicolumn{1}{@{}>{\columncolor{cmpOurs}[0pt][\tabcolsep]}l}{Fermata-mask} & -- & 48.0 & 40.6 & 26.6 & 34.4 & 39.6 & \multicolumn{1}{>{\columncolor{cmpOurs}[\tabcolsep][0pt]}c@{}}{35.3} \\
\rowcolor{cmpOurs}
\multicolumn{1}{@{}>{\columncolor{cmpOurs}[0pt][\tabcolsep]}l}{Fermata-gate} & Binary gate, stillness check & 48.8 & 43.0 & 34.2 & 29.6 & 38.8 & \multicolumn{1}{>{\columncolor{cmpOurs}[\tabcolsep][0pt]}c@{}}{36.4} \\
\quad without stillness check & Binary gate & 21.2 & 19.4 & 19.6 & 16.8 & 18.0 & 18.5 \\
\og{Oracle gate} & \og{Simulator state} & \og{51.6} & \og{47.8} & \og{46.4} & \og{34.8} & \og{36.4} & \og{41.4} \\
\bottomrule
\end{tabular}
\end{table*}

\paragrapht{Three remedies.}
Each remedy more than doubles the success of $\pi_{0.5}$ under 8--16\,s pauses, and Fermata-gate raises it the most (\cref{tab:fermata_variants}).
Fermata-hold, Fermata-mask, and Fermata-gate all suppress the early departures, by replacing the departure in the targets, by masking it, and by holding the ego at execution.
This result agrees with action leakage as the cause of these departures.
Fermata-gate, however, adds the binary gate and the stillness check, whereas Fermata-hold and Fermata-mask change only the training of the policy.
Without the stillness check, the gate succeeds under \cDemo{} less than half as often as $\pi_{0.5}$ without a gate.
All three stay below the oracle gate under 8--16\,s pauses and on average.

\paragrapht{Held-pose and masked targets.}
The choice between the two targets is a trade-off between waiting through a pause and departing promptly after the cue.
Fermata-mask succeeds more often under \cDemo{} and at $1.5\times$ speed and reaches a higher perturbed mean.
Under 8--16\,s pauses, the two succeed about equally often, but Fermata-hold follows the pause more closely (App.~\ref{sec:chunk_removal}).
Because held-pose targets train the policy to keep its pose until the cue, they also delay the departure after the cue, which costs success under \cDemo{} and at $1.5\times$ speed.

\paragrapht{Parts of Fermata-hold.}
We add the two parts of Fermata-hold one at a time to $\pi_{0.5}$ trained on the original demonstrations, and repeat them with the timing-perturbed demonstrations (\cref{tab:baseline_results} in App.~\ref{sec:parts_fermata_hold}).
Held-pose targets raise success under 8--16\,s pauses but lower it under \cDemo{}.
Re-planning then raises success under every condition.
With both parts, the perturbed mean of Fermata-hold lies more than half of the way from $\pi_{0.5}$ with demonstrated targets to the oracle gate.
Per task, it raises success under 8--16\,s pauses in every task except Beam and Plumber's Block, where both policies fail under \cDemo{}, and its largest drop under \cDemo{} and at $1.5\times$ speed is in Handover Mic (App.~\ref{sec:additional_results}).

\paragrapht{Fermata on other policies.}
On DP, Fermata-hold raises success under pauses and at $0.5\times$ speed and lowers it under \cDemo{} and at $1.5\times$ speed, so its perturbed mean falls slightly (\cref{tab:main_results}).
Fermata-mask retains more of DP's success under \cDemo{}, but its perturbed mean stays close to that of DP without a remedy.
Fermata-gate triples DP's success under 8--16\,s pauses and raises its perturbed mean while leaving \cDemo{} success nearly unchanged.
On the world-action models, as on $\pi_{0.5}$, Fermata-mask preserves more \cDemo{} success than Fermata-hold and reaches a higher perturbed mean.
Fermata-gate delivers the largest gain in perturbed mean, again with little drop under \cDemo{}.
Most of the remaining gap to the oracle gate lies under 8--16\,s pauses.
Fermata-hold also lets the dual system follow its oracle S2: with held-pose targets for S1, success under 8--16\,s pauses rises from 13.2\% to 34.8\%.
Here S1 re-plans whenever the oracle S2 switches the subtask, which takes the place of the hold check.
With the learned S2 (Qwen + $\pi_{0.5}$), the gain under 8--16\,s pauses is small, and success under \cDemo{} falls.

\paragrapht{With timing-perturbed demonstrations.}
With the timing-perturbed demonstrations added, Fermata-hold reaches a higher perturbed mean, mainly through higher success at the two speeds (\cref{tab:baseline_results}).
Without held-pose targets, re-planning barely raises success under 8--16\,s pauses, and steering the sampled actions toward the waiting pose at inference time~\cite{xu2026learningtoassist} (App.~\ref{sec:implementation}) lowers it.

\paragrapht{Departure timing and input dependence.}
\label{sec:departure_follow}
Held-pose targets make the departure follow the pause, and with re-planning they raise the pause-follow ratio from 0.11 for $\pi_{0.5}$ to 0.69 (\cref{fig:departure}a).
In seven of the ten tasks, among them Handover Mic, Place Object Basket, and Put Bottles Dustbin, the ratio of Fermata-hold is close to 1.
Measuring departure from the gripper command alone in Handover Mic gives a ratio close to 1 as well, so the delay lies in the command that the policy issues.
The two parts of Fermata-hold act at different points of the wait: held-pose targets keep the ego still during the pause, whereas re-planning restarts motion after the cue.
On the same held-pose checkpoint in Handover Mic, re-planning therefore succeeds in far more paused episodes than full-chunk execution.
Freezing the camera images at the start of a pause eliminates almost all of Fermata-hold's success in Handover Mic and Place Object Basket, whereas freezing the joint state lowers it much less (App.~\ref{sec:additional_results}).

\subsection{Real-world evaluation}
\label{sec:real}
\label{sec:real_results}
\begin{figure*}[!htbp]
  \centering
  \begin{minipage}[t]{0.339\linewidth}
    \centering
    \includegraphics[width=\linewidth]{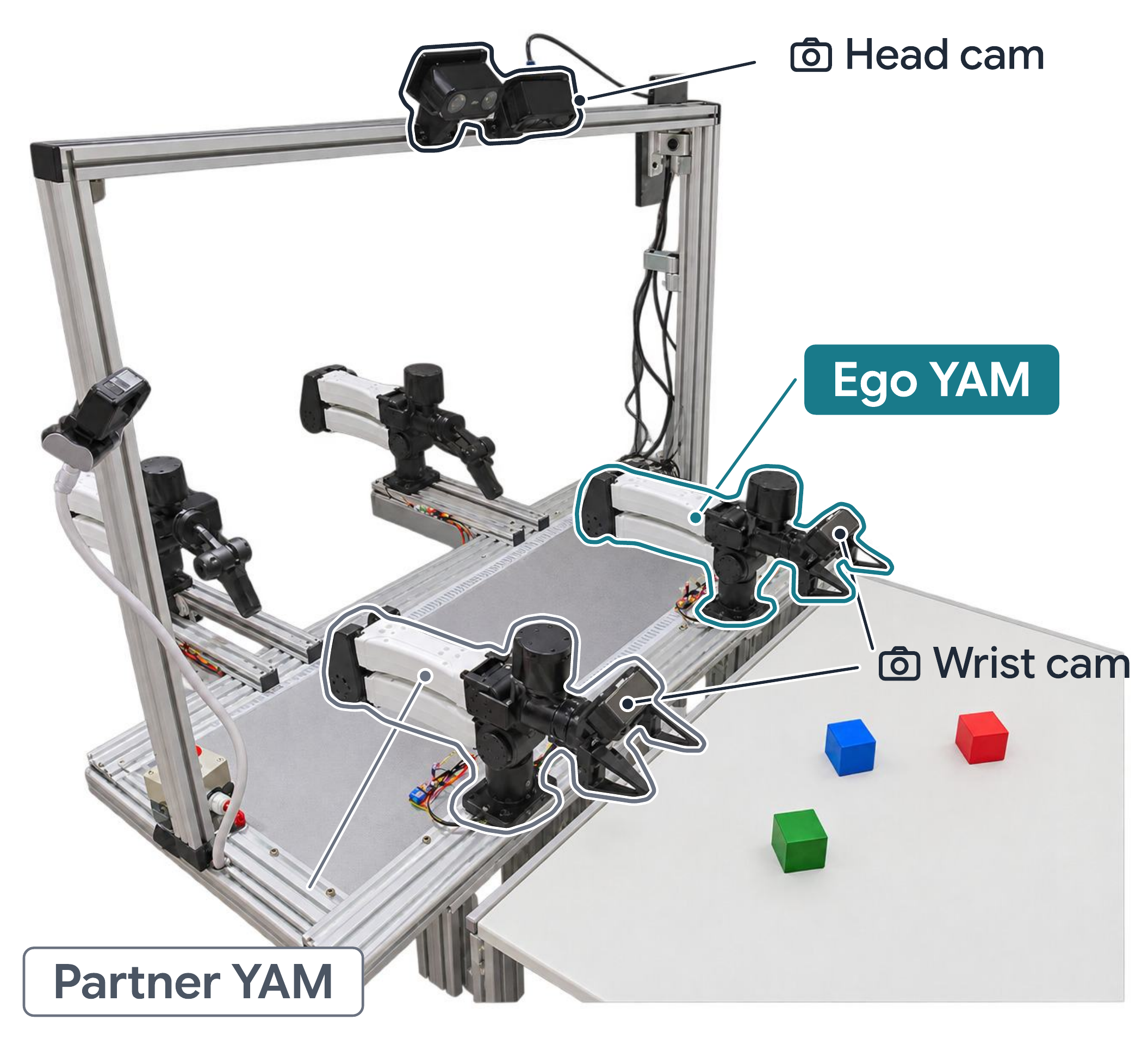}
    \caption{\textbf{Real-world setup.}
    Bimanual YAM robot with the ego (left) and partner (right) arms and head and wrist cameras.}
    \label{fig:real_setup}
  \end{minipage}\hfill
  \begin{minipage}[t]{0.621\linewidth}
    \centering
    \includegraphics[width=\linewidth]{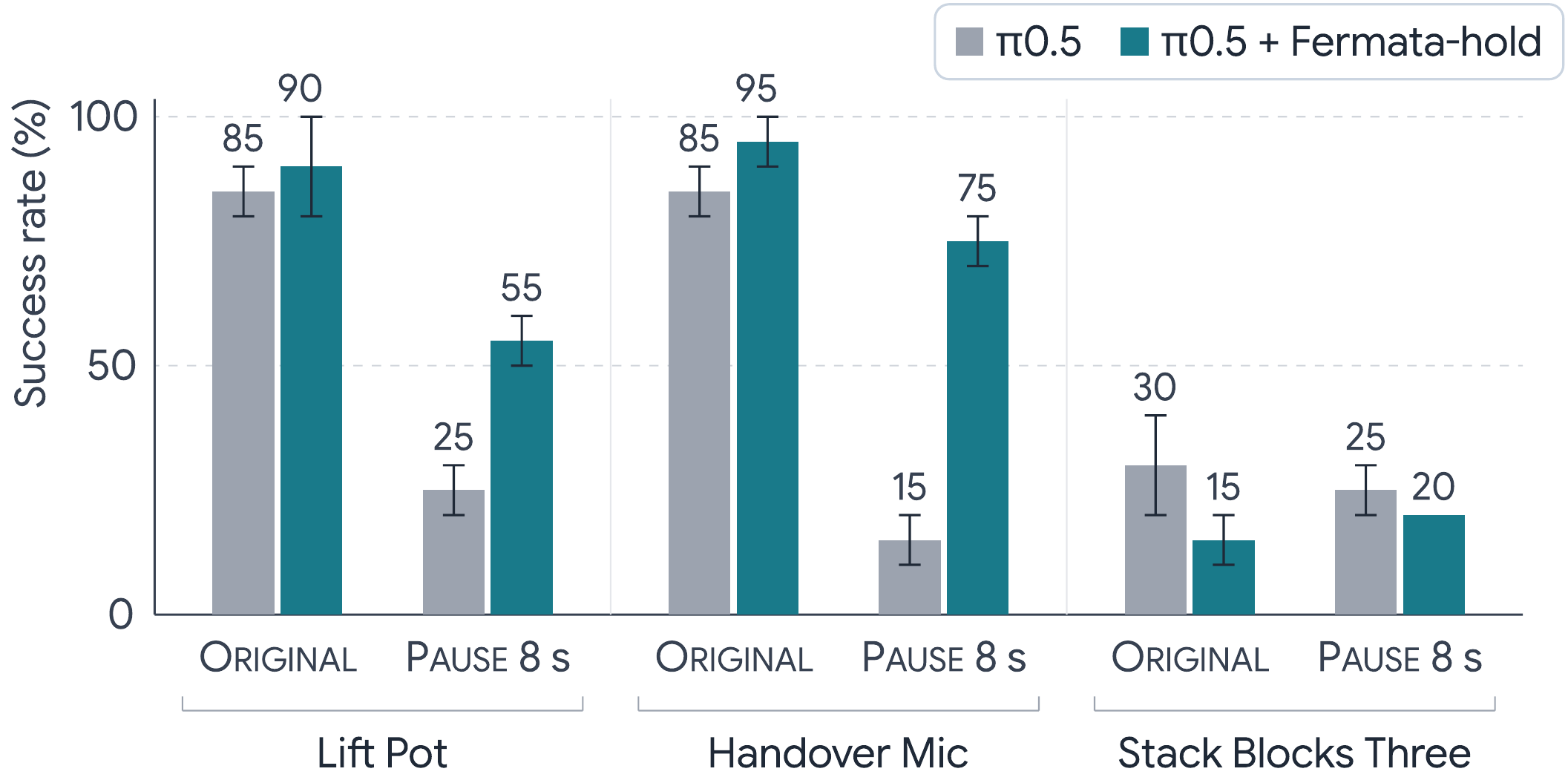}
    \caption{\textbf{Real-world success rates.}
    Bars show the mean of two rounds of 10 trials, and whiskers the lower and higher round.}
    \label{fig:real_results}
  \end{minipage}
\end{figure*}

\paragrapht{Setup.}
We reproduce Lift Pot, Handover Mic, and Stack Blocks Three on a physical bimanual YAM robot with the same camera layout as in simulation (\cref{fig:real_setup}).
The three tasks cover the joint lifting, handover, and division of labor groups.
For each task, we collect 50 teleoperated demonstrations and train the left-arm policies on them.
On the real robot, object positions differ from the recording, so a replayed trajectory would miss them.
At test time, a person therefore teleoperates the partner along the demonstrated motion at its demonstrated timing and, under \cPause{}, stops it at the pause point for 8\,s, timed with a clock.
Like the retarget partner of App.~\ref{sec:reactive_partners}, the person shifts only the grasp to the object.
The operator does not adapt the partner's motion to the ego, so the partner neither waits for the ego nor speeds up.
The real robot runs at 30\,Hz, so the policies predict chunks of 64 actions, which span about 2\,s like the chunks of 32 actions in simulation, and Fermata-hold checks and executes 8 actions instead of 4.
The robot holds its pose during inference.
We compare $\pi_{0.5}$ with and without Fermata-hold, both trained on the same left-arm demonstrations.
The real demonstrations have no simulator state, so a person labels the waits by hand for the held-pose targets.
We run two rounds of 10 trials per condition, judge success from the corresponding task criteria, and record every trial on video.

\begin{table}[!htbp]
\centering
\small
\setlength{\tabcolsep}{4pt}
\newcommand*{\rng}[2]{{\footnotesize(#1--#2)}}
\caption{\textbf{Real-world evaluation.}
Success rate (\%), mean of two rounds of 10 trials with the per-round range in parentheses.
\cPause{} adds an 8\,s pause.}
\label{tab:real_results}
\begin{adjustbox}{max width=\linewidth}\begin{tabular}{@{}lcccccccc@{}}
\toprule
& \multicolumn{2}{c}{Lift Pot} & \multicolumn{2}{c}{Handover Mic} & \multicolumn{2}{c}{Stack Blocks Three} & \multicolumn{2}{c}{Mean} \\
\cmidrule(lr){2-3}\cmidrule(lr){4-5}\cmidrule(lr){6-7}\cmidrule(l){8-9}
Policy & \cDemo & \cPause & \cDemo & \cPause & \cDemo & \cPause & \cDemo & \cPause \\
\midrule
$\pi_{0.5}$ & 85 \rng{80}{90} & 25 \rng{20}{30} & 85 \rng{80}{90} & 15 \rng{10}{20} & 30 \rng{20}{40} & 25 \rng{20}{30} & 67 \rng{60}{73} & 22 \rng{20}{23} \\
$\pi_{0.5}$ + Fermata-hold & 90 \rng{80}{100} & 55 \rng{50}{60} & 95 \rng{90}{100} & 75 \rng{70}{80} & 15 \rng{10}{20} & 20 \rng{20}{20} & 67 \rng{67}{67} & 50 \rng{47}{53} \\
\bottomrule
\end{tabular}\end{adjustbox}
\end{table}

\begin{figure*}[p]
  \centering
  \includegraphics[width=\linewidth]{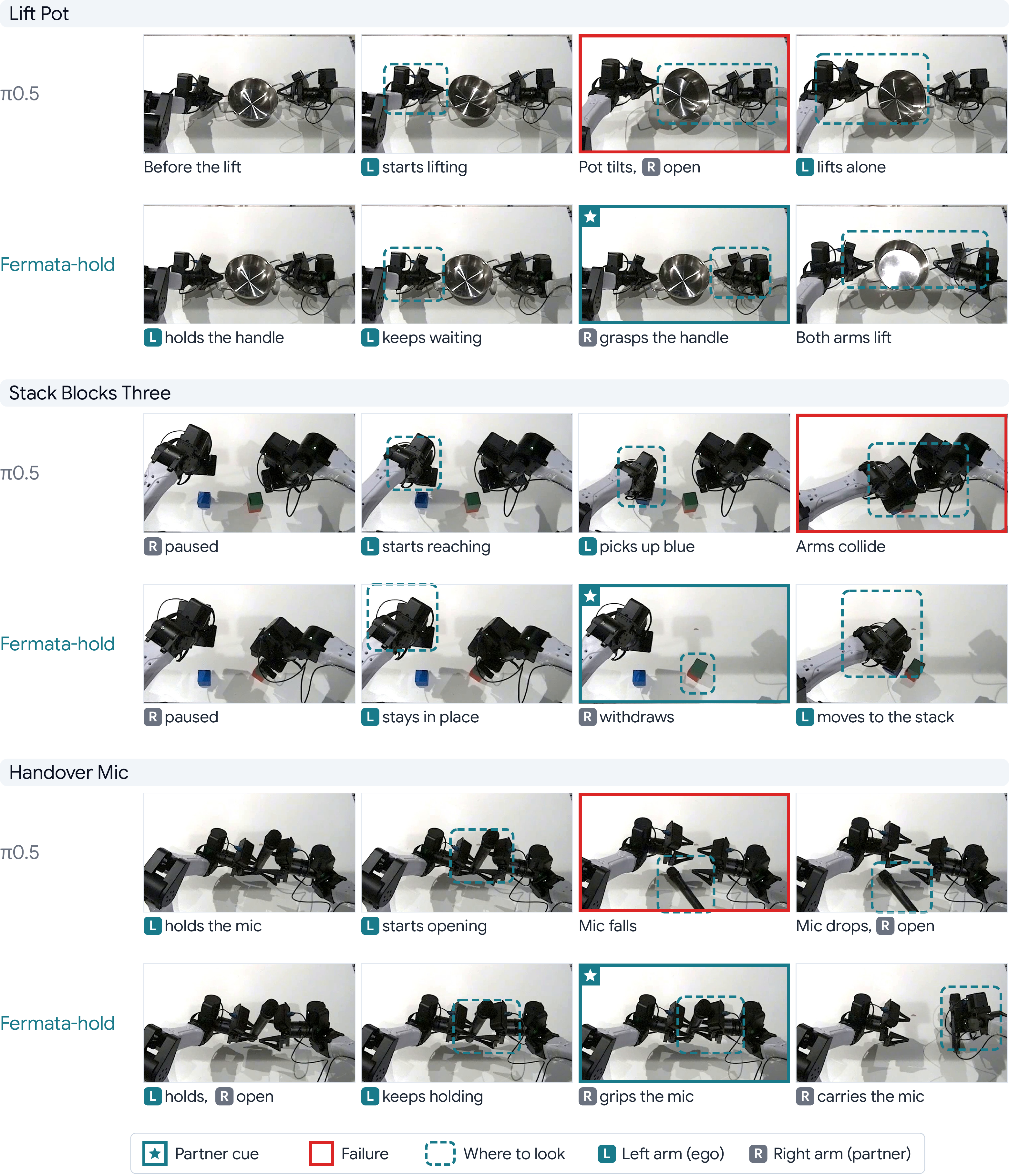}
  \caption{\textbf{Real-world rollouts under the 8\,s pause.}
  The upper rows show $\pi_{0.5}$ and the lower rows $\pi_{0.5}$ + Fermata-hold, with time running from left to right.}
  \label{fig:real_rollouts}
\end{figure*}

\paragrapht{Results.}
\Cref{tab:real_results} lists the success rates, \cref{fig:real_results} plots them, and \cref{fig:real_rollouts} shows rollouts of both policies under the pause.
Under \cDemo{}, both policies reach the same average success rate over the three tasks (67\%).
With the 8\,s pause, $\pi_{0.5}$ reaches 22\% and $\pi_{0.5}$ + Fermata-hold reaches 50\%.
Most of this gain comes from Handover Mic and Lift Pot, where Fermata-hold clearly outperforms $\pi_{0.5}$ under the pause.
In Stack Blocks Three, both policies succeed in fewer than half of the trials in every round.
Fermata-hold trails $\pi_{0.5}$ under \cDemo{} and comes close to it under the pause (20\% against 25\%).
Under the pause in this task, $\pi_{0.5}$ departs early in 2 of its 20 trials while the partner is still placing its block, placing the blue block at the same time and colliding with the partner's gripper; this collision never happens with Fermata-hold.

\section{Conclusion}
\label{sec:conclusion}
We introduced \method, a benchmark that evaluates manipulation policies learned from demonstrations with partners that deviate from the demonstrated timing.
By partitioning each bimanual setup into an ego arm and a partner arm, \method controls the partner at test time and evaluates policies against the demonstrated partner and partners that pause or change speed.
Current policies trained on the original demonstrations drop sharply in success when the partner pauses or slows down, and their departure times barely shift when the partner pauses longer.
Training them on timing-perturbed demonstrations raises their success only slightly because of action leakage: the chunks they learn to predict while waiting still contain the departure.
We proposed Fermata, three simple remedies for action leakage: Fermata-hold, which trains the policy to hold its pose through each wait and re-plans while it holds, raises the success of $\pi_{0.5}$ under 8--16\,s pauses on the original demonstrations more than half of the way to an oracle that times the departures, and makes its departures follow the pause.
Fermata-mask, which masks the departure in the training loss, and Fermata-gate, which holds the ego with a learned wait detector, likewise more than double this success, while on a physical robot Fermata-hold raises success under an 8\,s pause from 22\% to 50\%.
Held-pose targets lower success with the demonstrated partner and at $1.5\times$ speed, and re-planning recovers only part of this drop, whereas Fermata-mask and Fermata-gate avoid it (\cref{tab:main_results}, and \cref{tab:baseline_results} in App.~\ref{sec:parts_fermata_hold}; further limitations in App.~\ref{sec:limitations}).
Evaluating a broader range of partner responses and communication, and running inference in real time, are directions for future work.

\section*{Acknowledgments}
This work was supported by Institute of Information \& communications Technology Planning \& Evaluation (IITP) grant funded by the Korea government (MSIT) (No. RS-2026-25522885, Development of a World Foundation Model for Training and Deployment of Physical AI Systems).

\clearpage

{
    \small
    \bibliographystyle{ieeenat_fullname}
    \bibliography{main}

\begin{thebibliography}{53}
\providecommand{\natexlab}[1]{#1}
\providecommand{\url}[1]{\texttt{#1}}
\expandafter\ifx\csname urlstyle\endcsname\relax
  \providecommand{\doi}[1]{doi: #1}\else
  \providecommand{\doi}{doi: \begingroup \urlstyle{rm}\Url}\fi

\bibitem[Barrett et~al.(2017)Barrett, Rosenfeld, Kraus, and Stone]{barrett2017plastic}
Samuel Barrett, Avi Rosenfeld, Sarit Kraus, and Peter Stone.
\newblock Making friends on the fly: Cooperating with new teammates.
\newblock \emph{Artificial Intelligence}, 242:\penalty0 132--171, 2017.

\bibitem[Black et~al.(2025{\natexlab{a}})Black, Brown, Darpinian, Dhabalia, Driess, Esmail, Equi, Finn, Fusai, Galliker, Ghosh, Groom, Hausman, ichter, Jakubczak, Jones, Ke, LeBlanc, Levine, Li-Bell, Mothukuri, Nair, Pertsch, Ren, Shi, Smith, Springenberg, Stachowicz, Tanner, Vuong, Walke, Walling, Wang, Yu, and Zhilinsky]{intelligence2025pi05}
Kevin Black, Noah Brown, James Darpinian, Karan Dhabalia, Danny Driess, Adnan Esmail, Michael~Robert Equi, Chelsea Finn, Niccolo Fusai, Manuel~Y. Galliker, Dibya Ghosh, Lachy Groom, Karol Hausman, brian ichter, Szymon Jakubczak, Tim Jones, Liyiming Ke, Devin LeBlanc, Sergey Levine, Adrian Li-Bell, Mohith Mothukuri, Suraj Nair, Karl Pertsch, Allen~Z. Ren, Lucy~Xiaoyang Shi, Laura Smith, Jost~Tobias Springenberg, Kyle Stachowicz, James Tanner, Quan Vuong, Homer Walke, Anna Walling, Haohuan Wang, Lili Yu, and Ury Zhilinsky.
\newblock {$\pi_{0.5}$: a Vision-Language-Action Model with Open-World Generalization}.
\newblock In \emph{Proceedings of The 9th Conference on Robot Learning}, pages 17--40, 2025{\natexlab{a}}.

\bibitem[Black et~al.(2025{\natexlab{b}})Black, Brown, Driess, Esmail, Equi, Finn, Fusai, Groom, Hausman, Ichter, Jakubczak, Jones, Ke, Levine, Li-Bell, Mothukuri, Nair, Pertsch, Shi, Smith, Tanner, Vuong, Walling, Wang, and Zhilinsky]{black2024pi0}
Kevin Black, Noah Brown, Danny Driess, Adnan Esmail, Michael~Robert Equi, Chelsea Finn, Niccolo Fusai, Lachy Groom, Karol Hausman, Brian Ichter, Szymon Jakubczak, Tim Jones, Liyiming Ke, Sergey Levine, Adrian Li-Bell, Mohith Mothukuri, Suraj Nair, Karl Pertsch, Lucy~Xiaoyang Shi, Laura Smith, James Tanner, Quan Vuong, Anna Walling, Haohuan Wang, and Ury Zhilinsky.
\newblock {$\pi_0$}: A vision-language-action flow model for general robot control.
\newblock In \emph{Proceedings of Robotics: Science and Systems}, 2025{\natexlab{b}}.

\bibitem[Black et~al.(2025{\natexlab{c}})Black, Galliker, and Levine]{black2025rtc}
Kevin Black, Manuel Galliker, and Sergey Levine.
\newblock Real-time execution of action chunking flow policies.
\newblock In \emph{Advances in Neural Information Processing Systems}, pages 33383--33407. Curran Associates, Inc., 2025{\natexlab{c}}.

\bibitem[Carroll et~al.(2019)Carroll, Shah, Ho, Griffiths, Seshia, Abbeel, and Dragan]{carroll2019overcooked}
Micah Carroll, Rohin Shah, Mark Ho, Tom Griffiths, Sanjit Seshia, Pieter Abbeel, and Anca Dragan.
\newblock On the utility of learning about humans for human-ai coordination.
\newblock In \emph{Advances in Neural Information Processing Systems}, 2019.

\bibitem[Chang et~al.(2025)Chang, Chhablani, Clegg, Dallaire~Cote, Desai, Hlavac, Karashchuk, Krantz, Mottaghi, Parashar, Patki, Prasad, Puig, Rai, Ramrakhya, Tran, Truong, Turner, Undersander, and Yang]{chang2024partnr}
Matthew Chang, Gunjan Chhablani, Alexander Clegg, Mikael Dallaire~Cote, Ruta Desai, Michal Hlavac, Vladimir Karashchuk, Jacob Krantz, Roozbeh Mottaghi, Priyam Parashar, Siddharth Patki, Ishita Prasad, Xavier Puig, Akshara Rai, Ram Ramrakhya, Daniel Tran, Joanne Truong, John Turner, Eric Undersander, and Tsung-Yen Yang.
\newblock {PARTNR: A Benchmark for Planning and Reasoning in Embodied Multi-agent Tasks}.
\newblock In \emph{International Conference on Learning Representations}, pages 65205--65268, 2025.

\bibitem[Chao et~al.(2022)Chao, Paxton, Xiang, Yang, Sundaralingam, Chen, Murali, Cakmak, and Fox]{chao2022handoversim}
Yu-Wei Chao, Chris Paxton, Yu Xiang, Wei Yang, Balakumar Sundaralingam, Tao Chen, Adithyavairavan Murali, Maya Cakmak, and Dieter Fox.
\newblock {HandoverSim}: A simulation framework and benchmark for human-to-robot object handovers.
\newblock In \emph{IEEE International Conference on Robotics and Automation (ICRA)}, pages 6941--6947, 2022.

\bibitem[Chen et~al.(2025)Chen, Liu, Gu, Liu, Zhang, Li, He, Guo, Fu, Zhang, and Heng]{fastinslow2025}
Hao Chen, Jiaming Liu, Chenyang Gu, Zhuoyang Liu, Renrui Zhang, Xiaoqi Li, Xiao He, Yandong Guo, Chi-Wing Fu, Shanghang Zhang, and Pheng-Ann Heng.
\newblock {Fast-in-Slow}: A dual-system {VLA} model unifying fast manipulation within slow reasoning.
\newblock In \emph{Advances in Neural Information Processing Systems}, 2025.

\bibitem[Chen et~al.(2026{\natexlab{a}})Chen, Chen, Li, Tang, Su, Lu, Wan, Chen, Liu, Yan, Su, Dou, Wang, Zhang, Liu, Qin, Liang, Wu, Lin, Lin, Wang, He, Wu, Wu, Zhou, Lei, Yu, Ji, Jin, Lin, Li, Xiong, Xu, Li, Chai, Xie, Wang, Mu, Dong, Matusik, Ding, Ding, Luo, and Tomizuka]{chen2026robodojo}
Tianxing Chen, Yue Chen, Zixuan Li, Junyuan Tang, Kailun Su, Haoran Lu, Weijie Wan, Baijun Chen, Songling Liu, Haowen Yan, Honghao Su, Zhiyang Dou, Kaixuan Wang, Dandan Zhang, Yunze Liu, Yan Qin, Qiwei Liang, Qiwei Wu, Zijian Lin, Wenwei Lin, Yuran Wang, Minghua He, Tianshu Wu, Ruihai Wu, Jingquan Zhou, Kai-Chong Lei, Haibao Yu, Yuanfeng Ji, Weiyang Jin, Guanyu Lin, Xiaofan Li, Qi Xiong, Renjing Xu, Zhongyu Li, Wenhao Chai, Enze Xie, Ziwei Wang, Yao Mu, Hao Dong, Wojciech Matusik, Mingyu Ding, Wenbo Ding, Ping Luo, and Masayoshi Tomizuka.
\newblock {RoboDojo: A Unified Sim-and-Real Benchmark for Comprehensive Evaluation of Generalist Robot Manipulation Policies}.
\newblock \emph{arXiv preprint arXiv:2607.04434}, 2026{\natexlab{a}}.

\bibitem[Chen et~al.(2026{\natexlab{b}})Chen, Chen, Chen, Cai, Liu, Li, Liang, Lin, Ge, Gu, Deng, Guo, Nian, Xie, Chen, Su, Xu, Liu, Hu, Gao, Wang, Liang, Qin, Yang, Luo, and Mu]{chen2025robotwin2}
Tianxing Chen, Zanxin Chen, Baijun Chen, Zijian Cai, Yibin Liu, Zixuan Li, Qiwei Liang, Xianliang Lin, Yiheng Ge, Zhenyu Gu, Weiliang Deng, Yubin Guo, Tian Nian, Xuanbing Xie, Qiangyu Chen, Kailun Su, Tianling Xu, Guodong Liu, Mengkang Hu, Huan-Ang Gao, Kaixuan Wang, Zhixuan Liang, Yusen Qin, Xiaokang Yang, Ping Luo, and Yao Mu.
\newblock {RoboTwin 2.0: A Scalable Data Generator and Benchmark with Strong Domain Randomization for Robust Bimanual Robotic Manipulation}.
\newblock In \emph{Proceedings of the 43rd International Conference on Machine Learning}, pages 13673--13699, 2026{\natexlab{b}}.

\bibitem[Chernyadev et~al.(2025)Chernyadev, Backshall, Ma, Lu, Seo, and James]{chernyadev2024bigym}
Nikita Chernyadev, Nicholas Backshall, Xiao Ma, Yunfan Lu, Younggyo Seo, and Stephen James.
\newblock {BiGym: A Demo-Driven Mobile Bi-Manual Manipulation Benchmark}.
\newblock In \emph{Proceedings of The 8th Conference on Robot Learning}, pages 4201--4217, 2025.

\bibitem[Chi et~al.(2025)Chi, Xu, Feng, Cousineau, Du, Burchfiel, Tedrake, and Song]{chi2023diffusionpolicy}
Cheng Chi, Zhenjia Xu, Siyuan Feng, Eric Cousineau, Yilun Du, Benjamin Burchfiel, Russ Tedrake, and Shuran Song.
\newblock {Diffusion Policy}: Visuomotor policy learning via action diffusion.
\newblock \emph{The International Journal of Robotics Research}, 44\penalty0 (10--11):\penalty0 1684--1704, 2025.

\bibitem[Choi et~al.(2026)Choi, Jung, Kim, Lee, and Yu]{choi2026ponderpounce}
Suhwan Choi, Jaeyoon Jung, Sungkyung Kim, Yunsung Lee, and Youngjae Yu.
\newblock {PonderPounce}: A pretrained {MLLM} as an episode context engine for robot control.
\newblock \emph{arXiv preprint arXiv:2608.24115}, 2026.

\bibitem[Cui et~al.(2025)Cui, Ding, Song, Bai, Tong, Ge, Suo, Zhou, Liu, Jia, Zhao, Huang, and Wang]{cui2025openhelix}
Can Cui, Pengxiang Ding, Wenxuan Song, Shuanghao Bai, Xinyang Tong, Zirui Ge, Runze Suo, Wanqi Zhou, Yang Liu, Bofang Jia, Han Zhao, Siteng Huang, and Donglin Wang.
\newblock {OpenHelix}: A short survey, empirical analysis, and open-source dual-system {VLA} model for robotic manipulation.
\newblock \emph{arXiv preprint arXiv:2505.03912}, 2025.

\bibitem[Dai et~al.(2026)Dai, Fu, Lee, Liu, Zhang, Yang, Finn, Fazeli, and Chai]{dai2026robomme}
Yinpei Dai, Hongze Fu, Jayjun Lee, Yuejiang Liu, Haoran Zhang, Jianing Yang, Chelsea Finn, Nima Fazeli, and Joyce Chai.
\newblock {RoboMME}: Benchmarking and understanding memory for robotic generalist policies.
\newblock In \emph{Proceedings of the 43rd International Conference on Machine Learning}, pages 22396--22450, 2026.

\bibitem[{Dexmal Team}(2026)]{dexmal2026dm05}
{Dexmal Team}.
\newblock {DM0.5}: An open-world foundation model for general-purpose embodied intelligence, 2026.

\bibitem[Fang et~al.(2026)Fang, Li, Wang, Xi, Liang, and Bai]{domino2026}
Heng Fang, Shangru Li, Shuhan Wang, Xuanyang Xi, Dingkang Liang, and Xiang Bai.
\newblock Towards generalizable robotic manipulation in dynamic environments.
\newblock In \emph{Computer Vision -- ECCV 2026}, pages 314--333, 2026.

\bibitem[Fei et~al.(2025)Fei, Wang, Shi, Dai, Cai, Qian, Ji, He, Zhang, Fei, Fu, Gong, and Qiu]{fei2025liberoplus}
Senyu Fei, Siyin Wang, Junhao Shi, Zihao Dai, Jikun Cai, Pengfang Qian, Li Ji, Xinzhe He, Shiduo Zhang, Zhaoye Fei, Jinlan Fu, Jingjing Gong, and Xipeng Qiu.
\newblock {LIBERO-Plus}: In-depth robustness analysis of vision-language-action models.
\newblock \emph{arXiv preprint arXiv:2510.13626}, 2025.

\bibitem[Grotz et~al.(2024)Grotz, Shridhar, Asfour, and Fox]{grotz2024peract2}
Markus Grotz, Mohit Shridhar, Tamim Asfour, and Dieter Fox.
\newblock {PerAct2: Benchmarking and Learning for Robotic Bimanual Manipulation Tasks}.
\newblock \emph{arXiv preprint arXiv:2407.00278}, 2024.

\bibitem[Guo et~al.(2026)Guo, Yan, Zhong, Zhang, Yang, Lu, Chen, Wang, Deng, Yang, Yuan, Liu, Ban, Zhu, Liu, Feng, Li, and Chen]{guo2026vpp2}
Yanjiang Guo, Haodong Yan, Zhide Zhong, Zhongru Zhang, Qingyuan Yang, Qingzhou Lu, Xiaoyu Chen, Yen-Jen Wang, Shuying Deng, Chenghan Yang, Puzhen Yuan, Chenxin Liu, Tun Ban, Xiang Zhu, Yichen Liu, Kun Feng, Haoang Li, and Jianyu Chen.
\newblock Video prediction policy 2: Predict better, act better.
\newblock \emph{arXiv preprint arXiv:2610.10270}, 2026.

\bibitem[He et~al.(2016)He, Zhang, Ren, and Sun]{he2016deep}
Kaiming He, Xiangyu Zhang, Shaoqing Ren, and Jian Sun.
\newblock Deep residual learning for image recognition.
\newblock In \emph{CVPR}, 2016.

\bibitem[Hu et~al.(2022)Hu, Shen, Wallis, Allen-Zhu, Li, Wang, Wang, and Chen]{hu2022lora}
Edward~J. Hu, Yelong Shen, Phillip Wallis, Zeyuan Allen-Zhu, Yuanzhi Li, Shean Wang, Lu Wang, and Weizhu Chen.
\newblock {LoRA}: Low-rank adaptation of large language models.
\newblock In \emph{ICLR}, 2022.

\bibitem[Hu et~al.(2020)Hu, Lerer, Peysakhovich, and Foerster]{hu2020otherplay}
Hengyuan Hu, Adam Lerer, Alex Peysakhovich, and Jakob Foerster.
\newblock ``{Other-Play}'' for zero-shot coordination.
\newblock In \emph{Proceedings of the 37th International Conference on Machine Learning}, pages 4399--4410, 2020.

\bibitem[Hu et~al.(2024)Hu, Tu, Han, Cui, He, Zhao, Long, Zheng, Fang, Huang, Zhang, Thai, Wang, Yao, Zhao, Zhou, Cai, Zhai, Ding, Jia, Zeng, dahai li, Liu, and Sun]{hu2024minicpm}
Shengding Hu, Yuge Tu, Xu Han, Ganqu Cui, Chaoqun He, Weilin Zhao, Xiang Long, Zhi Zheng, Yewei Fang, Yuxiang Huang, Xinrong Zhang, Zhen~Leng Thai, Chongyi Wang, Yuan Yao, Chenyang Zhao, Jie Zhou, Jie Cai, Zhongwu Zhai, Ning Ding, Chao Jia, Guoyang Zeng, dahai li, Zhiyuan Liu, and Maosong Sun.
\newblock Mini{CPM}: Unveiling the potential of small language models with scalable training strategies.
\newblock In \emph{First Conference on Language Modeling}, 2024.

\bibitem[Hu et~al.(2026)Hu, Wu, Jin, Luo, Ju, Ye, and Zhao]{hu2026ctr}
Shuyuan Hu, Deng-Ke Wu, Yifan Jin, Qianhang Luo, Mingchen Ju, Kai Ye, and Bo Zhao.
\newblock {Learn the Task, Not the Schedule: Reducing Spurious Cross-Arm Coupling in Bimanual Imitation Learning}.
\newblock \emph{arXiv preprint arXiv:2610.26507}, 2026.

\bibitem[Im et~al.(2026)Im, Jeong, Kolobov, Fu, and Lee]{twinvla2026}
Hokyun Im, Euijin Jeong, Andrey Kolobov, Jianlong Fu, and Youngwoon Lee.
\newblock {TwinVLA}: Data-efficient bimanual manipulation with twin single-arm vision-language-action models.
\newblock In \emph{International Conference on Learning Representations}, 2026.

\bibitem[Jiang et~al.(2025)Jiang, Wu, He, Zeng, Wei, Zhang, and Zheng]{decoupled2025}
Jian-Jian Jiang, Xiao-Ming Wu, Yi-Xiang He, Ling-An Zeng, Yi-Lin Wei, Dandan Zhang, and Wei-Shi Zheng.
\newblock Rethinking bimanual robotic manipulation: Learning with decoupled interaction framework.
\newblock In \emph{Proceedings of the IEEE/CVF International Conference on Computer Vision}, pages 12427--12437, 2025.

\bibitem[Levine and Williams(2014)]{levine2014pike}
Steven~J. Levine and Brian~C. Williams.
\newblock Concurrent plan recognition and execution for human-robot teams.
\newblock In \emph{Proceedings of the International Conference on Automated Planning and Scheduling}, pages 490--498, 2014.

\bibitem[Liu et~al.(2026)Liu, Zhang, Zhang, Wang, Zhou, and Jin]{liu2026hribench}
Chang Liu, Jiawei Zhang, Tao Zhang, Ye Wang, Hongyu Zhou, and Qin Jin.
\newblock {HRIBench: Benchmarking Interaction-Centric Human-Robot Collaboration}.
\newblock \emph{arXiv preprint arXiv:2607.13056}, 2026.

\bibitem[Loshchilov and Hutter(2019)]{loshchilov2019adamw}
Ilya Loshchilov and Frank Hutter.
\newblock Decoupled weight decay regularization.
\newblock In \emph{International Conference on Learning Representations (ICLR)}, 2019.

\bibitem[Mu et~al.(2025)Mu, Chen, Chen, Peng, Lan, Gao, Liang, Yu, Zou, Xu, Lin, Xie, Ding, and Luo]{mu2025robotwin}
Yao Mu, Tianxing Chen, Zanxin Chen, Shijia Peng, Zhiqian Lan, Zeyu Gao, Zhixuan Liang, Qiaojun Yu, Yude Zou, Mingkun Xu, Lunkai Lin, Zhiqiang Xie, Mingyu Ding, and Ping Luo.
\newblock {RoboTwin: Dual-Arm Robot Benchmark with Generative Digital Twins}.
\newblock In \emph{Proceedings of the IEEE/CVF Conference on Computer Vision and Pattern Recognition}, pages 27649--27660, 2025.

\bibitem[{NVIDIA} et~al.(2025){NVIDIA}, Bjorck, Casta{\~n}eda, Cherniadev, Da, Ding, Fan, Fang, Fox, Hu, Huang, Jang, Jiang, Kautz, Kundalia, Lao, Li, Lin, Lin, Liu, Llontop, Magne, Mandlekar, Narayan, Nasiriany, Reed, Tan, Wang, Wang, Wang, Wang, Xiang, Xie, Xu, Xu, Ye, Yu, Zhang, Zhang, Zhao, Zheng, and Zhu]{bjorck2025gr00t}
{NVIDIA}, Johan Bjorck, Fernando Casta{\~n}eda, Nikita Cherniadev, Xingye Da, Runyu Ding, Linxi~{``Jim''} Fan, Yu Fang, Dieter Fox, Fengyuan Hu, Spencer Huang, Joel Jang, Zhenyu Jiang, Jan Kautz, Kaushil Kundalia, Lawrence Lao, Zhiqi Li, Zongyu Lin, Kevin Lin, Guilin Liu, Edith Llontop, Loic Magne, Ajay Mandlekar, Avnish Narayan, Soroush Nasiriany, Scott Reed, You~Liang Tan, Guanzhi Wang, Zu Wang, Jing Wang, Qi Wang, Jiannan Xiang, Yuqi Xie, Yinzhen Xu, Zhenjia Xu, Seonghyeon Ye, Zhiding Yu, Ao Zhang, Hao Zhang, Yizhou Zhao, Ruijie Zheng, and Yuke Zhu.
\newblock {GR00T N1}: An open foundation model for generalist humanoid robots.
\newblock \emph{arXiv preprint arXiv:2503.14734}, 2025.

\bibitem[Oquab et~al.(2024)Oquab, Darcet, Moutakanni, Vo, Szafraniec, Khalidov, Fernandez, Haziza, Massa, El-Nouby, Assran, Ballas, Galuba, Howes, Huang, Li, Misra, Rabbat, Sharma, Synnaeve, Xu, Jegou, Mairal, Labatut, Joulin, and Bojanowski]{oquab2024dinov2}
Maxime Oquab, Timoth{\'e}e Darcet, Th{\'e}o Moutakanni, Huy~V. Vo, Marc Szafraniec, Vasil Khalidov, Pierre Fernandez, Daniel Haziza, Francisco Massa, Alaaeldin El-Nouby, Mahmoud Assran, Nicolas Ballas, Wojciech Galuba, Russell Howes, Po-Yao Huang, Shang-Wen Li, Ishan Misra, Michael Rabbat, Vasu Sharma, Gabriel Synnaeve, Hu Xu, Herv{\'e} Jegou, Julien Mairal, Patrick Labatut, Armand Joulin, and Piotr Bojanowski.
\newblock {DINOv2}: Learning robust visual features without supervision.
\newblock \emph{Transactions on Machine Learning Research (TMLR)}, 2024.

\bibitem[Puig et~al.(2024)Puig, Undersander, Szot, Dallaire~Cote, Yang, Partsey, Desai, Clegg, Hlavac, Min, Vondru{\v{s}}, Gervet, Berges, Turner, Maksymets, Kira, Kalakrishnan, Malik, Chaplot, Jain, Batra, Rai, and Mottaghi]{puig2024habitat3}
Xavier Puig, Eric Undersander, Andrew Szot, Mikael Dallaire~Cote, Tsung-Yen Yang, Ruslan Partsey, Ruta Desai, Alexander Clegg, Michal Hlavac, So~Yeon Min, Vladim{\'\i}r Vondru{\v{s}}, Theophile Gervet, Vincent-Pierre Berges, John Turner, Oleksandr Maksymets, Zsolt Kira, Mrinal Kalakrishnan, Jitendra Malik, Devendra Chaplot, Unnat Jain, Dhruv Batra, Akshara Rai, and Roozbeh Mottaghi.
\newblock {Habitat 3.0: A Co-Habitat for Humans, Avatars, and Robots}.
\newblock In \emph{International Conference on Learning Representations}, pages 15306--15336, 2024.

\bibitem[Pumacay et~al.(2024)Pumacay, Singh, Duan, Krishna, Thomason, and Fox]{pumacay2024colosseum}
Wilbert Pumacay, Ishika Singh, Jiafei Duan, Ranjay Krishna, Jesse Thomason, and Dieter Fox.
\newblock {THE COLOSSEUM}: A benchmark for evaluating generalization for robotic manipulation.
\newblock In \emph{Proceedings of Robotics: Science and Systems}, 2024.

\bibitem[Qin et~al.(2025)Qin, Kang, Song, Yin, Liu, Liu, Zhang, and Bai]{qin2025robofactory}
Yiran Qin, Li Kang, Xiufeng Song, Zhenfei Yin, Xiaohong Liu, Xihui Liu, Ruimao Zhang, and Lei Bai.
\newblock {RoboFactory: Exploring Embodied Agent Collaboration with Compositional Constraints}.
\newblock In \emph{Proceedings of the IEEE/CVF International Conference on Computer Vision}, pages 10075--10085, 2025.

\bibitem[Qiu et~al.(2026)Qiu, Chen, Li, Zhou, Ren, and Zhi]{chen2026sai}
Ranpeng Qiu, Yincong Chen, Zihao Li, Yanan Zhou, Guoqiang Ren, and Weiming Zhi.
\newblock {Robots that Collaborate: Sequential Asymmetric Imitation for Learning Coupled Robot Policies}.
\newblock \emph{arXiv preprint arXiv:2606.16490}, 2026.

\bibitem[{Qwen Team}(2026)]{qwen35}
{Qwen Team}.
\newblock {Qwen3.5}: Towards native multimodal agents.
\newblock Official model release, 2026.

\bibitem[Shah et~al.(2011)Shah, Wiken, Williams, and Breazeal]{shah2011chaski}
Julie Shah, James Wiken, Brian Williams, and Cynthia Breazeal.
\newblock Improved human-robot team performance using {Chaski}, a human-inspired plan execution system.
\newblock In \emph{Proceedings of the 6th International Conference on Human-Robot Interaction}, pages 29--36, 2011.

\bibitem[Shi et~al.(2025)Shi, Ichter, Equi, Ke, Pertsch, Vuong, Tanner, Walling, Wang, Fusai, Li-Bell, Driess, Groom, Levine, and Finn]{shi2025hirobot}
Lucy~Xiaoyang Shi, Brian Ichter, Michael~Robert Equi, Liyiming Ke, Karl Pertsch, Quan Vuong, James Tanner, Anna Walling, Haohuan Wang, Niccolo Fusai, Adrian Li-Bell, Danny Driess, Lachy Groom, Sergey Levine, and Chelsea Finn.
\newblock {Hi Robot: Open-Ended Instruction Following with Hierarchical Vision-Language-Action Models}.
\newblock In \emph{Proceedings of the 42nd International Conference on Machine Learning}, pages 54919--54933, 2025.

\bibitem[Song et~al.(2026)Song, Jeong, Jeon, Kim, Son, and Lee]{song2026habit}
Jaehwi Song, Suchae Jeong, Byeongguk Jeon, Sungdong Kim, Hyungmok Son, and Kimin Lee.
\newblock {HABIT: Human-Aware Behavior and Interaction Training Dataset for Robot Manipulation}.
\newblock \emph{arXiv preprint arXiv:2606.31682}, 2026.

\bibitem[Stone et~al.(2010)Stone, Kaminka, Kraus, and Rosenschein]{stone2010aht}
Peter Stone, Gal~A. Kaminka, Sarit Kraus, and Jeffrey~S. Rosenschein.
\newblock Ad hoc autonomous agent teams: Collaboration without pre-coordination.
\newblock In \emph{Proceedings of the AAAI Conference on Artificial Intelligence}, pages 1504--1509, 2010.

\bibitem[Strouse et~al.(2021)Strouse, McKee, Botvinick, Hughes, and Everett]{strouse2021fcp}
DJ Strouse, Kevin McKee, Matt Botvinick, Edward Hughes, and Richard Everett.
\newblock Collaborating with humans without human data.
\newblock In \emph{Advances in Neural Information Processing Systems}, pages 14502--14515, 2021.

\bibitem[{Team Wan} et~al.(2025){Team Wan}, Wang, Ai, Wen, Mao, Xie, Chen, Yu, Zhao, Yang, Zeng, Wang, Zhang, Zhou, Wang, Chen, Zhu, Zhao, Yan, Huang, Feng, Zhang, Li, Wu, Chu, Feng, Zhang, Sun, Fang, Wang, Gui, Weng, Shen, Lin, Wang, Wang, Zhou, Wang, Shen, Yu, Shi, Huang, Xu, Kou, Lv, Li, Liu, Wang, Zhang, Huang, Li, Wu, Liu, Pan, Zheng, Hong, Shi, Feng, Jiang, Han, Wu, and Liu]{wan2025wan}
{Team Wan}, Ang Wang, Baole Ai, Bin Wen, Chaojie Mao, Chen-Wei Xie, Di Chen, Feiwu Yu, Haiming Zhao, Jianxiao Yang, Jianyuan Zeng, Jiayu Wang, Jingfeng Zhang, Jingren Zhou, Jinkai Wang, Jixuan Chen, Kai Zhu, Kang Zhao, Keyu Yan, Lianghua Huang, Mengyang Feng, Ningyi Zhang, Pandeng Li, Pingyu Wu, Ruihang Chu, Ruili Feng, Shiwei Zhang, Siyang Sun, Tao Fang, Tianxing Wang, Tianyi Gui, Tingyu Weng, Tong Shen, Wei Lin, Wei Wang, Wei Wang, Wenmeng Zhou, Wente Wang, Wenting Shen, Wenyuan Yu, Xianzhong Shi, Xiaoming Huang, Xin Xu, Yan Kou, Yangyu Lv, Yifei Li, Yijing Liu, Yiming Wang, Yingya Zhang, Yitong Huang, Yong Li, You Wu, Yu Liu, Yulin Pan, Yun Zheng, Yuntao Hong, Yupeng Shi, Yutong Feng, Zeyinzi Jiang, Zhen Han, Zhi-Fan Wu, and Ziyu Liu.
\newblock Wan: Open and advanced large-scale video generative models.
\newblock \emph{arXiv preprint arXiv:2503.20314}, 2025.

\bibitem[Tian et~al.(2025)Tian, Jacob, Huang, Zhao, Gu, Ma, Zhang, Javid, Romero, Chitta, Sueda, Li, and Matusik]{tian2025fabrica}
Yunsheng Tian, Joshua Jacob, Yijiang Huang, Jialiang Zhao, Edward~Li Gu, Pingchuan Ma, Annan Zhang, Farhad Javid, Branden Romero, Sachin Chitta, Shinjiro Sueda, Hui Li, and Wojciech Matusik.
\newblock {Fabrica}: Dual-arm assembly of general multi-part objects via integrated planning and learning.
\newblock In \emph{Proceedings of The 9th Conference on Robot Learning}, pages 406--419, 2025.

\bibitem[von Hartz et~al.(2026)von Hartz, Valada, and Boedecker]{dynamac2026}
Jan~Ole von Hartz, Abhinav Valada, and Joschka Boedecker.
\newblock {One Hand Watches The Other: Dynamic Multi-Agent Cooperation for Sample-Efficient Bimanual Manipulation in Dynamic Environments}.
\newblock \emph{arXiv preprint arXiv:2607.22119}, 2026.

\bibitem[Wang et~al.(2024{\natexlab{a}})Wang, Zhang, Zhang, Dong, Chen, Wen, and Zhang]{wang2024zsceval}
Xihuai Wang, Shao Zhang, Wenhao Zhang, Wentao Dong, Jingxiao Chen, Ying Wen, and Weinan Zhang.
\newblock {ZSC-Eval: An Evaluation Toolkit and Benchmark for Multi-agent Zero-shot Coordination}.
\newblock In \emph{Advances in Neural Information Processing Systems, Datasets and Benchmarks Track}, pages 47344--47377, 2024{\natexlab{a}}.

\bibitem[Wang et~al.(2024{\natexlab{b}})Wang, Chen, Chen, Xie, Chen, and Yi]{wang2024genh2r}
Zifan Wang, Junyu Chen, Ziqing Chen, Pengwei Xie, Rui Chen, and Li Yi.
\newblock {GenH2R: Learning Generalizable Human-to-Robot Handover via Scalable Simulation, Demonstration, and Imitation}.
\newblock In \emph{Proceedings of the IEEE/CVF Conference on Computer Vision and Pattern Recognition}, pages 16362--16372, 2024{\natexlab{b}}.

\bibitem[Xiang et~al.(2020)Xiang, Qin, Mo, Xia, Zhu, Liu, Liu, Jiang, Yuan, Wang, Yi, Chang, Guibas, and Su]{xiang2020sapien}
Fanbo Xiang, Yuzhe Qin, Kaichun Mo, Yikuan Xia, Hao Zhu, Fangchen Liu, Minghua Liu, Hanxiao Jiang, Yifu Yuan, He Wang, Li Yi, Angel~X. Chang, Leonidas~J. Guibas, and Hao Su.
\newblock {SAPIEN}: A simulated part-based interactive environment.
\newblock In \emph{Proceedings of the IEEE/CVF Conference on Computer Vision and Pattern Recognition}, pages 11094--11104, 2020.

\bibitem[Xu et~al.(2026)Xu, Li, Cuellar, and Hagenow]{xu2026learningtoassist}
Leo Xu, Letian Li, Alex Cuellar, and Michael Hagenow.
\newblock {Learning to Assist: Collaborative VLAs for Implicit Human-Robot Collaboration}.
\newblock In \emph{Conference on Robot Learning (CoRL)}, 2026.

\bibitem[Yuan et~al.(2026)Yuan, Dong, Liu, and Zhao]{yuan2026fastwam}
Tianyuan Yuan, Zibin Dong, Yicheng Liu, and Hang Zhao.
\newblock {Fast-WAM}: Do world action models need test-time future imagination?
\newblock \emph{arXiv preprint arXiv:2603.16666}, 2026.

\bibitem[Zhang et~al.(2024)Zhang, Yang, Hu, Wang, Li, Sun, Zhang, Zhang, Liu, Zhu, Chang, Zhang, Yin, Liang, and Yang]{zhang2024proagent}
Ceyao Zhang, Kaijie Yang, Siyi Hu, Zihao Wang, Guanghe Li, Yihang Sun, Cheng Zhang, Zhaowei Zhang, Anji Liu, Song-Chun Zhu, Xiaojun Chang, Junge Zhang, Feng Yin, Yitao Liang, and Yaodong Yang.
\newblock {ProAgent}: Building proactive cooperative agents with large language models.
\newblock In \emph{Proceedings of the AAAI Conference on Artificial Intelligence}, pages 17591--17599, 2024.

\bibitem[Zhao et~al.(2023)Zhao, Kumar, Levine, and Finn]{zhao2023act}
Tony~Z. Zhao, Vikash Kumar, Sergey Levine, and Chelsea Finn.
\newblock Learning fine-grained bimanual manipulation with low-cost hardware.
\newblock In \emph{Proceedings of Robotics: Science and Systems}, 2023.

\end{thebibliography}
}

\clearpage
\onecolumn
\appendix
\setcounter{table}{0}\setcounter{figure}{0}
\renewcommand{\thetable}{S\arabic{table}}\renewcommand{\theHtable}{S\arabic{table}}
\renewcommand{\thefigure}{S\arabic{figure}}\renewcommand{\theHfigure}{S\arabic{figure}}
\raggedbottom
\renewcommand{\paragrapht}[1]{\par\addvspace{4pt}\noindent\textbf{#1}}
\newif\ifsuppAlternatives
\suppAlternativestrue
{\huge\sffamily\bfseries Appendix\par}
\vspace{1em}

\noindent This appendix provides experimental details, results, and analyses that complement the main paper.
\newcommand{\suppTOCpage}[1]{{\hypersetup{allcolors=cvprblue}\pageref{#1}}}   %
\newcommand{\suppTOCsec}[1]{\par\addvspace{4pt}\noindent\hangindent=1.6em\makebox[1.6em][l]{\textbf{\ref{#1}}}\textbf{\nameref{#1}}\hfill\suppTOCpage{#1}\par}
\newcommand{\suppTOCsub}[1]{\noindent\hangindent=4.2em\hspace*{1.6em}\makebox[2.6em][l]{\ref{#1}}\nameref{#1}\nobreak\dotfill\suppTOCpage{#1}\par}
\par\vspace{10pt}
\begingroup\hypersetup{allcolors=black}
\renewcommand{\texorpdfstring}[2]{}
\noindent\begin{minipage}[t]{0.48\linewidth}
\raggedright
\suppTOCsec{sec:benchmark_details}
\suppTOCsub{sec:task_specs}
\suppTOCsub{sec:critical_points}
\suppTOCsub{sec:eval_protocol_supp}
\suppTOCsec{sec:implementation}
\suppTOCsub{sec:implementation_labels}
\suppTOCsub{sec:implementation_execution}
\suppTOCsub{sec:implementation_training}
\suppTOCsub{sec:perturbed_generation}
\suppTOCsec{sec:additional_results}
\suppTOCsub{sec:per_task}
\suppTOCsub{sec:assembly_failures}
\suppTOCsub{sec:reactive_partners}
\suppTOCsub{sec:departure_analysis}
\suppTOCsub{sec:input_freeze}
\suppTOCsub{sec:resumption}
\suppTOCsub{sec:failure_categories}
\suppTOCsub{sec:demo_timing}
\end{minipage}\hfill
\begin{minipage}[t]{0.48\linewidth}
\raggedright
\suppTOCsec{sec:other_baselines}
\suppTOCsub{sec:partner_information_ablation}
\suppTOCsub{sec:perturbed_only}
\suppTOCsub{sec:long_pauses}
\ifsuppAlternatives\suppTOCsub{sec:chunk_removal}\fi
\suppTOCsub{sec:chunk_exec}
\ifsuppAlternatives\suppTOCsub{sec:fermata_variants}\fi
\suppTOCsec{sec:additional_ablations}
\suppTOCsub{sec:parts_fermata_hold}
\suppTOCsub{sec:execution_horizon}
\suppTOCsub{sec:replan_trigger}
\suppTOCsub{sec:baseline_matched}
\suppTOCsub{sec:hold_thresholds}
\suppTOCsec{sec:limitations}
\end{minipage}
\endgroup
\vspace{0.5em}

\section{Benchmark Details}
\label{sec:benchmark_details}
\definecolor{chipL}{HTML}{197A8A}
\definecolor{chipR}{HTML}{6B7280}
\definecolor{cardEdge}{HTML}{E2E8F0}
\newtcbox{\Lchip}{on line, colback=chipL, colframe=chipL, boxrule=0pt, arc=1.5pt, boxsep=0pt,
  left=2.6pt, right=2.6pt, top=1.3pt, bottom=1.3pt, fontupper=\sffamily\bfseries\color{white}}
\newtcbox{\Rchip}{on line, colback=chipR, colframe=chipR, boxrule=0pt, arc=1.5pt, boxsep=0pt,
  left=2.6pt, right=2.6pt, top=1.3pt, bottom=1.3pt, fontupper=\sffamily\bfseries\color{white}}
\newtcolorbox{taskcard}{colback=white, colframe=cardEdge, boxrule=0.6pt, arc=2mm,
  left=2mm, right=2.5mm, top=1.8mm, bottom=1.8mm, before skip=1.6mm, after skip=1.6mm}
\newcommand{\nx}{~$\rightarrow$ }
\newcommand{\cardline}[2]{\par\hangindent=1.75em\hangafter=1\noindent\makebox[1.75em][l]{#1}#2\par}
\newcommand{\taskentry}[7]{%
\begin{taskcard}
\begin{minipage}[c]{3.7cm}\includegraphics[width=\linewidth]{figs/suppl/task_thumbs/#3}\end{minipage}\hspace{3.5mm}%
\begin{minipage}[c]{\dimexpr\linewidth-4.05cm\relax}\small\raggedright
{\normalsize\bfseries\color{cvprblue}#1}\hspace{0.7em}{\footnotesize\color{black!55}#2}\par\vspace{2pt}
\noindent\textbf{Instruction:} #4\par\vspace{2pt}
\cardline{\Lchip{L}}{#5}\vspace{1pt}
\cardline{\Rchip{R}}{#6}\vspace{2pt}
\noindent\textbf{Success:} #7
\end{minipage}
\end{taskcard}}

\subsection{Task Specifications}
\label{sec:task_specs}

Each card lists the instruction given to the policies, what the left arm (\Lchip{L}, ego) and the right arm (\Rchip{R}, partner) do in the demonstrations, and the success criterion checked in simulation.
Bold steps are the critical points at which the ego waits for the partner.
For Fermata, task rules label each of these waits in the demonstrations.
A wait lasts while the ego is at the critical point and ends when the simulator state shows the partner's cue named in the bold step, for example the first contact of the partner's gripper with the shared object.
The two Fabrica tasks are reduced to the first step of the assembly: one column and its cap in Beam, and one tube in Plumber's Block.

\taskentry{Lift Pot}{Joint lifting}{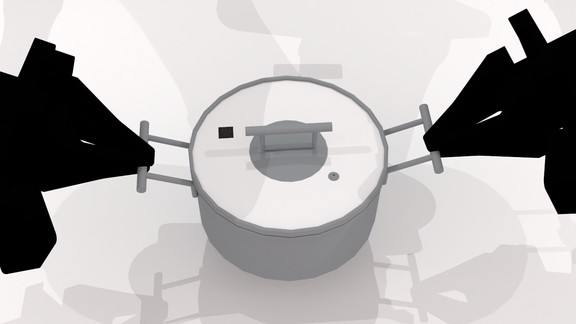}
{Lift the pot together, keeping it level throughout the lift.}
{approach the left handle\nx grasp it\nx \textbf{wait until R touches the right handle}\nx lift together}
{grasps the right handle and lifts.}
{The pot is lifted, and its tilt never reaches 45$^\circ$ during the lift.}

\taskentry{Grab Roller}{Joint lifting}{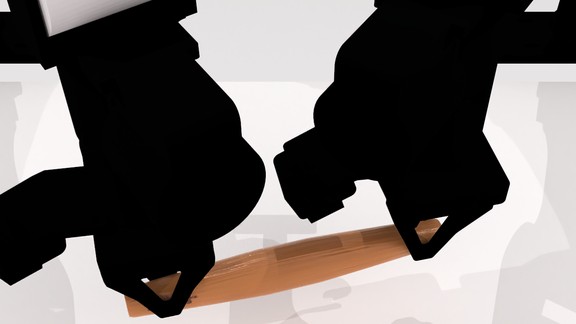}
{Lift the roller together, keeping its long axis level throughout the lift.}
{approach the left end\nx grasp it\nx \textbf{wait until R touches the right end}\nx lift together}
{grasps the right end and lifts.}
{The roller is lifted, and its tilt never reaches 45$^\circ$ during the lift.}

\taskentry{Handover Block}{Handover}{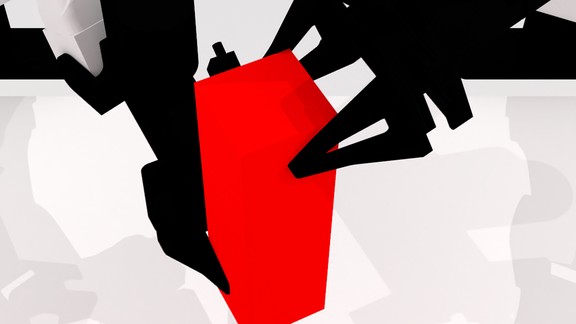}
{Transfer the block from the giving hand to the receiving hand, then place and release it on the target.}
{grasp the block\nx raise it\nx present it\nx \textbf{wait until R grasps it}\nx release\nx withdraw}
{receives the block and places it on the target.}
{The block rests on the target in contact with it, and both grippers have released it.}

\taskentry{Handover Mic}{Handover}{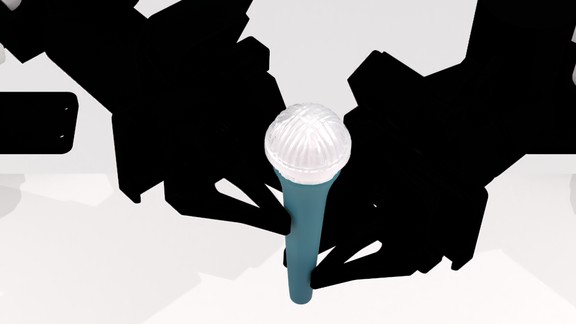}
{Transfer the microphone from the giving hand to a secure grasp in the receiving hand.}
{grasp the microphone\nx present it\nx \textbf{wait until R grasps it}\nx release\nx withdraw}
{receives the microphone.}
{The left gripper has opened and released the microphone, and the microphone is held by both fingers of the right gripper.}

\taskentry{Hanging Mug}{Handover}{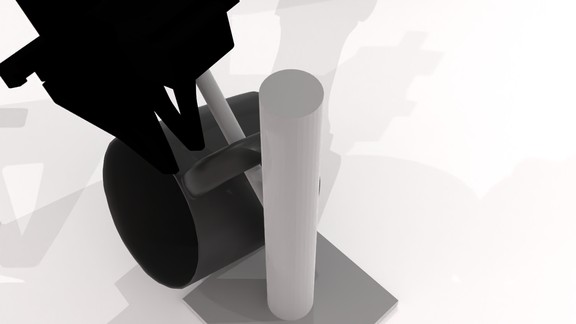}
{Transfer the mug between the hands in the air, then hang and release it so the rack supports it.}
{\textbf{wait until R presents the mug}\nx receive it in the air\nx \textbf{wait until R releases it}\nx carry\nx hang it on the rack\nx release}
{offers the mug in the air and releases it.}
{The handover occurs in the air, and the rack supports the released mug through the last 250 of 500 passive simulation steps.}

\taskentry{Put Bottles Dustbin}{Handover}{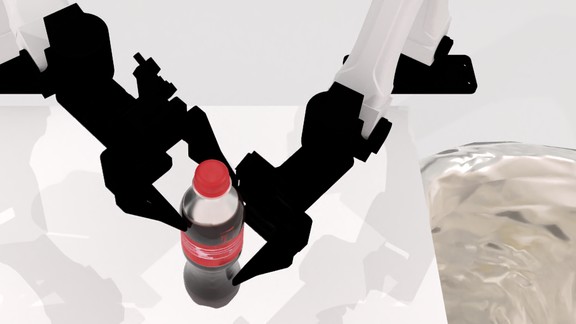}
{Put all bottles in the dustbin, handing over bottles when needed.}
{bin its own bottle\nx \textbf{wait until R presents a bottle}\nx receive it\nx \textbf{wait until R releases it}\nx carry it\nx bin it (repeated for each bottle)}
{hands over its bottles.}
{All bottles are inside the dustbin, and both grippers have released them.}

\taskentry{Stack Blocks Three}{Division of labor}{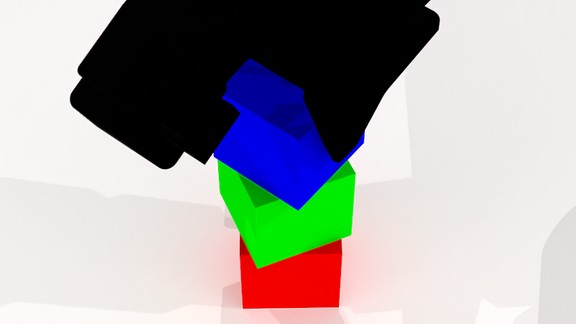}
{Stack the red, green and blue blocks in that order.}
{place the red block as the base\nx withdraw\nx \textbf{wait until R stacks the green block and withdraws}\nx stack the blue block\nx withdraw}
{stacks the green block on the red block.}
{The blocks form a red, green, and blue stack from the table up, and all blocks are released.}

\taskentry{Place Object Basket}{Division of labor}{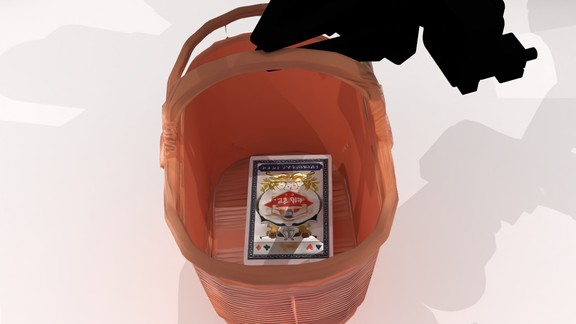}
{Place and release the object inside the basket, then lift the loaded basket.}
{\textbf{wait until R places and releases the object in the basket}\nx grasp the basket\nx lift it}
{puts the object in the basket.}
{The released object is inside the basket, and the left gripper holds the lifted basket without other support.}

\taskentry{Beam}{Support}{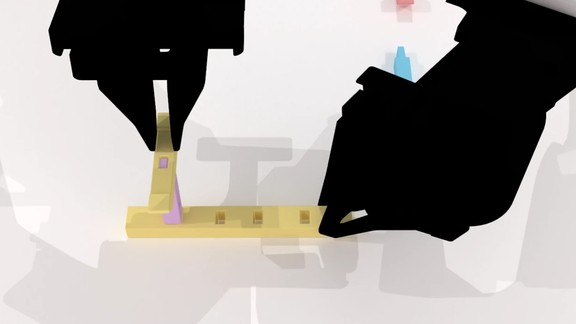}
{Assemble the designated first column and its matching cap, maintaining base support throughout insertion.}
{grasp the base\nx support it\nx \textbf{wait until R seats the column and the cap}\nx release\nx withdraw}
{inserts the column into the base and the cap onto the column.}
{Both joints are seated with contact, the inserted parts are released, and the assembly stays stable for 1\,s.}

\taskentry{Plumber's Block}{Support}{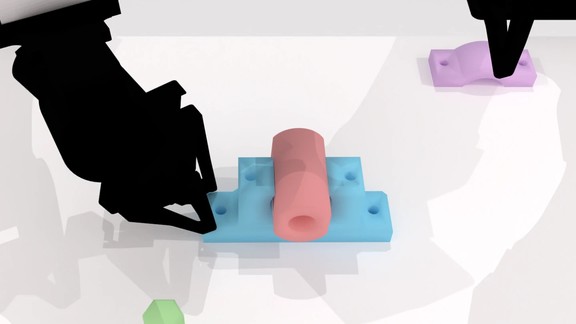}
{Assemble the designated first tube into the base, with one hand maintaining stable base support while the other inserts and releases the tube.}
{\textbf{wait until R supports the base}\nx grasp the tube\nx carry it\nx insert it\nx release\nx withdraw}
{grasps the base and supports it.}
{The tube is seated in the base with contact and released, and the assembly stays stable for 1\,s.}

\begin{table*}[!htbp]
\centering
\small
\setlength{\tabcolsep}{5pt}
\renewcommand{\arraystretch}{1.15}
\caption{\textbf{Cue and pause point of each task.}
Rules over the simulator state define each cue, and \cPause{} holds the partner at the pause point.
(1) and (2) mark the two critical points of tasks in which the ego receives an object.}
\label{tab:critical_points}
\begin{tabular}{@{}>{\raggedright\arraybackslash}p{3.0cm}>{\raggedright\arraybackslash}p{7.2cm}>{\raggedright\arraybackslash}p{5.5cm}@{}}
\toprule
Task & Cue, as checked in simulator state & Point at which \cPause{} holds the partner \\
\midrule
\textit{Joint lifting} & & \\
\quad Lift Pot & The partner's gripper first touches the pot. & At a pre-grasp pose a few centimeters from the right handle. \\
\quad Grab Roller & The partner's gripper first touches the roller. & Before its fingers close on the right end. \\
\midrule
\textit{Handover} & & \\
\quad Handover Block & Both partner fingers press on the block with at least 7.5\,N each. & Just before its gripper starts to close on the block. \\
\quad Handover Mic & Both partner fingers press on the microphone with at least 7.5\,N each. & When its gripper is half closed on the microphone. \\
\quad Hanging Mug & (1) The partner holds the mug at its presentation pose. (2) The partner has opened its gripper and moved its hand off the mug. & At the start of its withdrawal, before its hand leaves the mug. \\
\quad Put Bottles Dustbin & (1) The partner holds the bottle at its handover pose. (2) The partner has opened its gripper and moved its hand off the bottle. & While it carries the first bottle toward the handover pose. \\
\midrule
\textit{Division of labor} & & \\
\quad Stack Blocks Three & The partner has released the green block on the red block, opened its gripper, and moved clear of the stack. & Halfway through opening its gripper to release the green block. \\
\quad Place Object Basket & The partner has released the object inside the basket, opened its gripper, and moved clear of the basket. & As its gripper starts to open to release the object over the basket. \\
\midrule
\textit{Support} & & \\
\quad Beam & The assembly state reports the inserted parts as seated. & Just after it starts to insert the cap onto the first column, while the ego supports the base. \\
\quad Plumber's Block & The partner grips the base firmly enough to support it. & As it starts to grasp the base. \\
\bottomrule
\end{tabular}
\end{table*}

\begin{figure}[!htbp]
  \centering
  \includegraphics[width=\linewidth]{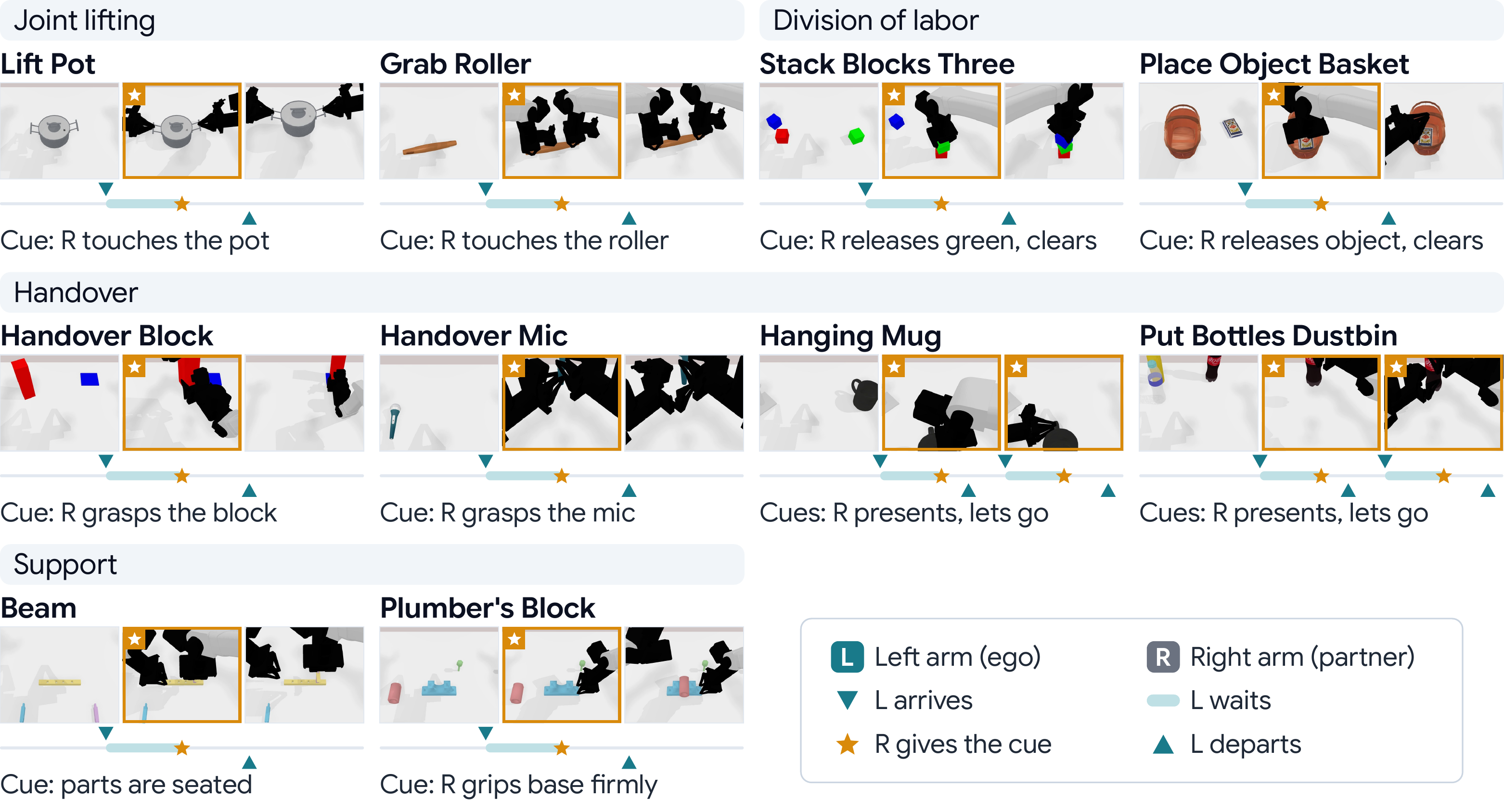}
  \caption{\textbf{Partner cue in each task.}
  Head-camera frames of an expert demonstration with the cue frame outlined, and a timeline of the ego's arrival, wait, and departure.
  Hanging Mug and Put Bottles Dustbin have two cues per object.}
  \label{fig:tasks_cue}
\end{figure}

\subsection{Critical Points, Cues, and Test Scenes}
\label{sec:critical_points}

\paragrapht{Critical points and cues.}
A critical point is the point in the ego's progress at which it must wait for the partner, and the cue is the partner action that ends this wait.
The bold steps of the task cards in \cref{sec:task_specs} mark the critical points.
The ego reaches a critical point at its own pace and waits there until the cue.
A timing shift applies to the partner alone.
Under \cSpeed{}, the partner's recorded motion is replayed at $0.5\times$ or $1.5\times$.
The ego acts at the same 60\,ms action period as in training, so it keeps its pace and only waits for a longer or shorter time, or not at all.
In Hanging Mug and Put Bottles Dustbin, the ego receives an object and waits twice for each handed-over object: first until the partner presents the object, then until the partner releases it.

We define the cue of each task with rules over the simulator state (\cref{tab:critical_points}).
The rules read the contacts and contact forces between the partner's gripper and the object, the opening of the partner's gripper, and object poses, and in the two Fabrica tasks also the seating of the assembled parts.
The policies never observe this state.
The expert waits at each critical point until the simulator state meets these rules, and the wait labels of Fermata end at the same moment.
\Cref{fig:tasks_cue} shows each task in an expert demonstration up to and past its cue, in the head-camera images that the policies receive.

\paragrapht{Pause points.}
\cPause{} holds the partner at a fixed point of its recorded motion before the cue (\cref{tab:critical_points}).
Depending on the task, the pause point lies just before the cue, as in Handover Block, or earlier in the partner's motion, as in Stack Blocks Three.
In Stack Blocks Three, the partner pauses while it is still placing its block.

\paragrapht{Test scenes.}
Only scenes in which the ego waits for the partner, and not the partner for the ego, qualify as test scenes.
\Cref{sec:eval_protocol_supp} gives their number and their split over the partner conditions.
To check that each scene admits a solution under each timing shift, we replay the expert with the same timing shift and confirm that it still completes the task.
Under \cPause{}, the expert holds its pose from the moment the partner pauses until the partner resumes.
Under \cSpeed{}, the recorded motion of the expert plays at the speed of the partner.

\subsection{Evaluation Protocol}
\label{sec:eval_protocol_supp}

\paragrapht{Control rate.}
The simulator runs at 250\,Hz, and each action of a policy is held for 15 physics steps (60\,ms), so the policies act at 16.7\,Hz.
Under \cSpeed{}, only the partner's recorded command trajectory is resampled at $0.5\times$ or $1.5\times$ its recorded rate, with its velocity targets scaled by the same factor.
The 250\,Hz physics, the 60\,ms action period of the ego, and its observations are the same in every condition.
A chunk of 32 actions spans 1.92\,s, and the 4 actions executed when the hold check passes span 0.24\,s.

\paragrapht{Time budgets.}
Every task has a base time budget for the ego (\cref{tab:time_limits}).
In an episode with a pause of $p$ physics steps, the budget grows by $\lceil p/15 \rceil$ actions.
In an episode with a slowed partner, it grows by the extra time that the partner needs for its motion.
At $1.5\times$, the budget equals that of \cDemo{}.

\paragrapht{Success and contact checks.}
An episode succeeds when the task's contact-based success criterion (\cref{sec:task_specs}) is met at the end of the episode and the contact checks confirm that both arms took part.
These checks read contacts, contact forces, and object poses from the simulator.

\paragrapht{Scene seeds.}
Training, validation, and evaluation scenes come from disjoint scene seeds.
Each task has 50 evaluation scenes under \cDemo{}, and the partner conditions reuse the same initial scenes.
The first 25 scenes of a task are evaluated under \cDemo{}, the 1\,s pause, the 8\,s pause, and $0.5\times$ speed.
The last 25 are evaluated under \cDemo{}, the 2\,s pause, the 16\,s pause, and $1.5\times$ speed.
Every policy is therefore evaluated on the same scenes, with 500 episodes under \cDemo{} and under each pause range and 250 episodes at each speed.
Paired success compares each timing shift with \cDemo{} on the same scene.
\begin{table*}[!htbp]
\centering
\begin{minipage}[t]{0.29\linewidth}
\centering
\small
\setlength{\tabcolsep}{3pt}
\caption{\textbf{Base time budget of each task.}
One action is 60\,ms, and a pause extends the budget by its length.}
\label{tab:time_limits}
\begin{adjustbox}{max width=\linewidth}\begin{tabular}{@{}lcc@{}}
\toprule
Task & Actions & Seconds \\
\midrule
Lift Pot & 400 & 24 \\
Grab Roller & 400 & 24 \\
Handover Block & 800 & 48 \\
Handover Mic & 600 & 36 \\
Hanging Mug & 900 & 54 \\
Put Bottles Dustbin & 1700 & 102 \\
Stack Blocks Three & 1200 & 72 \\
Place Object Basket & 700 & 42 \\
Beam & 522 & 31.32 \\
Plumber's Block & 451 & 27.06 \\
\bottomrule
\end{tabular}\end{adjustbox}
\end{minipage}\hfill
\begin{minipage}[t]{0.68\linewidth}
\centering
\footnotesize
\setlength{\tabcolsep}{3pt}
\caption{\textbf{Training settings.}
All models use AdamW, and the action policies train on the 52 demonstrations of each task and are evaluated at the final checkpoint.
WSD is the warmup-stable-decay schedule~\cite{hu2024minicpm}.
The S1 is a $\pi_{0.5}$ trained on subtask-labeled demonstrations, and the S2 trains for 2 epochs with a 5\% warmup.}
\label{tab:training_settings}
\begin{adjustbox}{max width=\linewidth}\begin{tabular}{@{}l>{\raggedright\arraybackslash}p{3.3cm}cccc@{}}
\toprule
Model & Initialization & Steps & \shortstack{Global\\batch} & \shortstack{Learning\\rate} & Schedule \\
\midrule
DP & random, ResNet-18~\cite{he2016deep} encoder & 20k & 128 & $1\times10^{-4}$ & WSD \\
$\pi_{0.5}$ & pretrained $\pi_{0.5}$ base & 20k & 128 & $2.5\times10^{-5}$ & WSD \\
FastWAM & pretrained Wan2.2-TI2V-5B~\cite{wan2025wan} & 20k & 128 & $1\times10^{-4}$ & WSD \\
VPP2 & pretrained VPP2 Stage-2 & 20k & 128 & $1\times10^{-4}$ & WSD \\
Qwen3.5-9B (S2) & pretrained Qwen3.5-9B, LoRA~\cite{hu2022lora} & 506 updates & 64 & $1\times10^{-4}$ & cosine \\
$\pi_{0.5}$ (S1) & pretrained $\pi_{0.5}$ base & 20k & 128 & $2.5\times10^{-5}$ & WSD \\
Binary gate & frozen DINOv2-small~\cite{oquab2024dinov2} features & 5 epochs & 256 & $3\times10^{-4}$ & WSD \\
\bottomrule
\end{tabular}\end{adjustbox}
\end{minipage}
\end{table*}

\FloatBarrier
\section{Implementation Details}
\label{sec:implementation}
\subsection{Wait Labels and Held-Pose Targets}
\label{sec:implementation_labels}
\paragrapht{Clock and chunks.}
The simulator steps its physics at 250\,Hz, and the policy observes and acts every 15 steps, at 16.7\,Hz (\cref{sec:eval_protocol_supp}).
Observation frame $f$ is therefore physics step $15f$, 60\,ms after frame $f-1$.
A chunk predicted at frame $t$ contains the 32 actions for frames $t+1$ to $t+32$.

\paragrapht{Waits.}
A wait is the interval $[s,e)$ of frames.
It starts at frame $s$, at which the ego reaches the critical point of its task, and ends before frame $e$, the first frame at which the simulator state shows the partner's cue (\cref{tab:critical_points}).
The departure frame $d \ge e$ is the first frame from the cue on at which any recorded joint target of the left arm, or its gripper command, changes by more than $10^{-6}$.

\paragrapht{Held-pose targets.}
The target chunk of frame $t$ is converted with respect to the first wait with $e > t$, the first wait that has not ended at $t$.
This wait may begin after $t$.
A chunk without such a wait keeps its demonstrated targets.
Otherwise every action of the chunk for frame $d$ or later is replaced by the left-arm target recorded at frame $d-1$, the last frame before the departure.
This target consists of the joint targets of the 6 arm joints in rad and the gripper command on its 0--1 scale.
Actions past the end of a demonstration stay padded.
The conversion precedes the normalization of states and actions and changes only the training targets.
\ifsuppAlternatives
The masked targets of Fermata-mask select the same actions but set their loss to zero instead of replacing them.
\fi

\ifsuppAlternatives
\subsection{Re-planning, Gates, and Steering}
\else
\subsection{Re-planning, Oracle Gate, and Steering}
\fi
\label{sec:implementation_execution}
\paragrapht{Hold check.}
The hold check compares the first 4 actions of a predicted chunk with the current joint target.
Its bounds are 0.01\,rad for each of the 6 arm joints and 0.01 for the gripper command on its 0--1 scale, and \cref{sec:hold_thresholds} varies them.
When all 4 actions stay within these bounds, the policy executes these 4 actions and re-plans, and otherwise it executes all 32.

\paragrapht{Oracle gate.}
The gate engages when the tool center point of the ego is within 3\,cm of the expert's waiting position in the same scene and the stillness check passes.
The stillness check requires that, over the last 3 observations, each arm joint stays within 0.01\,rad in both its measured value and its joint target, and the gripper within 0.01.
The gate checks the simulator once per action (60\,ms).
While it holds, the ego keeps its last command, and each critical point is gated once.

\ifsuppAlternatives
\paragrapht{Binary gate.}
The binary gate of Fermata-gate takes frozen DINOv2-small features of the head-camera image, the task, and the left-arm joint state over the last 4 frames, and it is trained on the wait labels.
When the gate holds the ego, the policy discards the remaining actions of its chunk, and the ego keeps its last command.
At a release, the policy predicts a new chunk from the latest observation and executes its 32 actions, one per step, unless the gate holds the ego again or the episode ends.
\fi

\paragrapht{Steering.}
We use the steering of \emph{Learning to Assist}~\cite{xu2026learningtoassist} with its hyperparameters, including the basins from MeanShift clustering with the 90th-percentile radius.
Since our actions are joint targets, the steering reward uses the end-effector position from forward kinematics, and the basin pull moves this position through inverse kinematics.

\subsection{Training Settings}
\label{sec:implementation_training}
\Cref{tab:training_settings} lists the training settings of every model.
We fine-tune $\pi_{0.5}$ from the pretrained weights for 20k steps with AdamW (betas 0.9 and 0.95, weight decay 0.01), gradient clipping at 1.0, and seed 42.
It predicts chunks of 32 actions from the head and left-wrist images, the left-arm joint state, and the task instruction.
It trains on the 52 demonstrations of each task together.

\subsection{Timing-Perturbed Demonstration Generation}
\label{sec:perturbed_generation}
We generate 52 timing-perturbed demonstrations per task on the scenes of the original demonstrations.
The partner replays its demonstrated motion but changes its timing at a random point within a task-specific interval in which its timing matters.
It pauses for 0.5 to 4\,s in 26 demonstrations and moves at $0.75\times$ or $1.25\times$ speed in 13 each.
In Lift Pot, for example, a pause while the partner reaches for its handle makes the ego wait longer, whereas a pause after the pot is lifted leaves the ego's motion unchanged.
Drawing the point at random within this interval prevents the policy from associating its wait with one fixed moment of the partner's motion.
Task rules then generate the ego's response.
The ego follows its demonstrated path at its own timing, but it holds its pose at the task's critical point until the partner's cue, for example until the partner's gripper first touches the shared object.
The rules depend only on the partner's current state.
We train only on demonstrations in which the task succeeds and the contact checks confirm that both arms took part.

\FloatBarrier
\section{Additional Results}
\label{sec:additional_results}
\subsection{Per-Task Results}
\label{sec:per_task}
We examine in which tasks each policy gains or loses success with each remedy.
\paragrapht{$\pi_{0.5}$ with and without Fermata-hold.} \Cref{tab:per_task} lists the success of $\pi_{0.5}$ with and without Fermata-hold for each task under each partner condition.
Neither policy succeeds in Beam or Plumber's Block under any condition (\cref{sec:assembly_failures}).
Over the other eight tasks, Fermata-hold succeeds slightly less often than $\pi_{0.5}$ under \cDemo{} and much more often under 8--16\,s pauses, and it raises the perturbed mean from 27.4\% to 40.8\%.

\paragrapht{Other policies.} \Cref{tab:per_task_dp} lists DP, \cref{tab:per_task_wam,tab:per_task_wam_fermata} list the world-action models FastWAM and VPP2, and \cref{tab:per_task_dual} lists the dual system, each with and without Fermata-hold.
Fermata-hold lowers the success under \cDemo{} for every policy without oracle information, slightly for $\pi_{0.5}$ and FastWAM and more for the dual system with Qwen, VPP2, and DP.
The drop is largest for DP.
With the oracle S2, Fermata-hold instead raises the success under \cDemo{}.
The perturbed mean of DP also falls slightly.
The largest drops are in Handover Mic, where held-pose targets delay the departure after the cue (\ifsuppAlternatives\cref{tab:demo_timing,sec:chunk_removal}\else\cref{tab:demo_timing}\fi).
There, the success of every policy falls sharply, the most for VPP2, from 94\% to 24\%.

\paragrapht{Three remedies per task.}
\Cref{tab:per_task_variants} lists, for each monolithic policy and task, the success under \cDemo{} and the perturbed mean without a remedy and with each of the three remedies.
In Handover Mic, Fermata-hold lowers the success under \cDemo{} for every policy, whereas Fermata-mask and Fermata-gate keep most of it.
In Lift Pot, only Fermata-gate raises the perturbed mean of every policy.

\paragrapht{Scene transitions.}
In \cref{tab:transitions}, each scene under a timing shift is paired with the same scene under \cDemo{}.
Paired success counts only the scenes solved under \cDemo{}, so it can rise when a policy solves fewer of them.
The shares below count all pairs instead.
For every policy, Fermata-hold lowers the share of pairs that succeed under \cDemo{} and fail under the timing shift, for $\pi_{0.5}$ from 27.6\% to 16.5\%.
The share of pairs that fail under \cDemo{} and succeed under the timing shift stays at 8.2\% or below for every policy.

\begin{figure*}[!htbp]
  \centering
  \includegraphics[width=\linewidth]{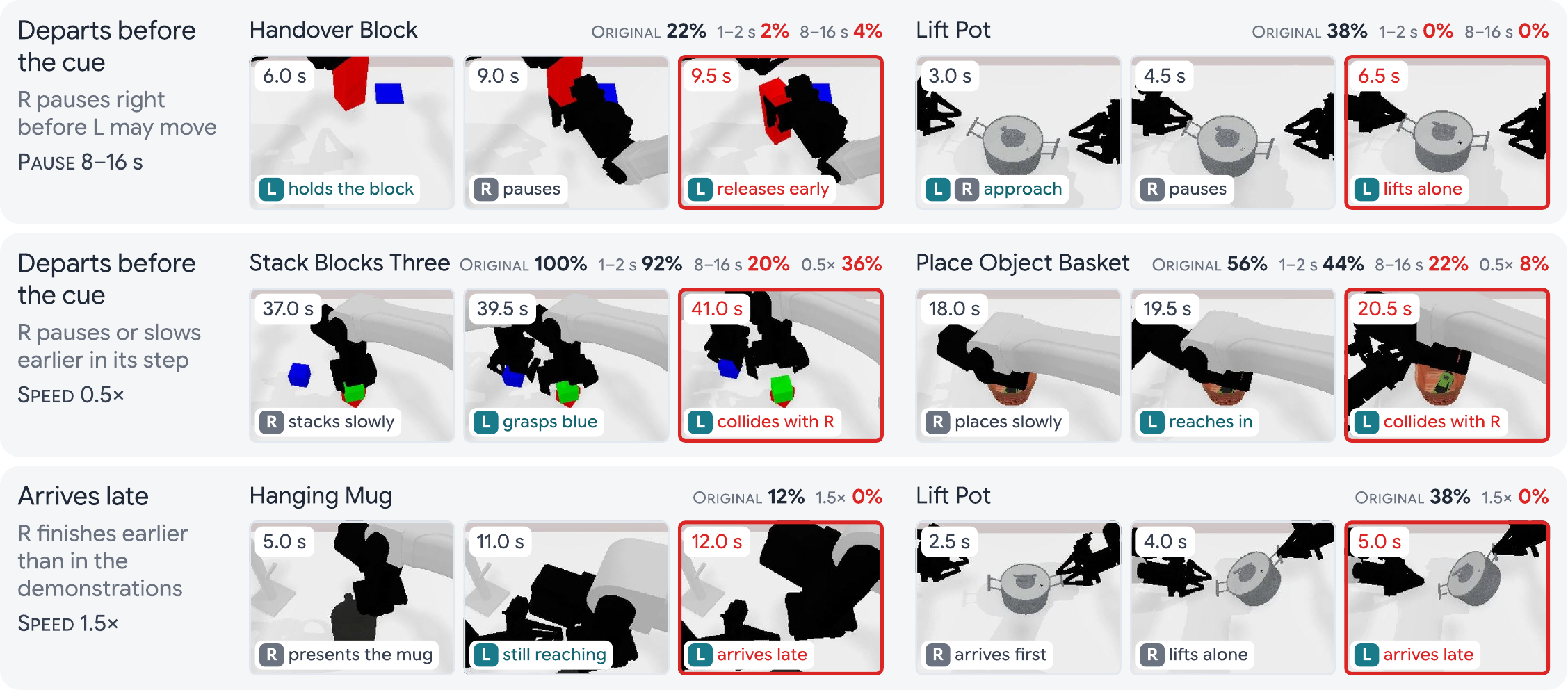}
  \caption{\textbf{Failure cases of $\pi_{0.5}$} by failure type.
  Red outlines mark the failure, and the numbers give each task's success rates.}
  \label{fig:failure_cases_all}
\end{figure*}

\paragrapht{Failure cases.} \Cref{fig:failure_cases_all} shows rollouts of $\pi_{0.5}$ for each failure type.

Fermata-hold raises the success of $\pi_{0.5}$ under 8--16\,s pauses in the eight tasks other than Beam and Plumber's Block, and its largest drops under \cDemo{} are in Handover Mic.

\begin{table*}[!htbp]
\centering
\footnotesize
\setlength{\tabcolsep}{4pt}
\renewcommand{\arraystretch}{0.86}
\captionsetup{skip=3pt}
\definecolor{oracleGray}{gray}{0.42}
\newcommand*{\og}[1]{{\color{oracleGray}#1}}
\caption{\textbf{Success rate (\%) of $\pi_{0.5}$ per task}, with and without Fermata-hold.
Each task has 50 episodes under \cDemo{} and each pause range and 25 at each speed.
The last row is the mean over tasks.}
\label{tab:per_task}
\begin{tabular}{@{}lccccc@{\hspace{14pt}}ccccc@{}}
\toprule
& \multicolumn{5}{c}{$\pi_{0.5}$} & \multicolumn{5}{c}{$\pi_{0.5}$ + Fermata-hold} \\
\cmidrule(lr){2-6}\cmidrule(l){7-11}
& & \multicolumn{2}{c}{\cPause} & \multicolumn{2}{c}{\cSpeed} & & \multicolumn{2}{c}{\cPause} & \multicolumn{2}{c}{\cSpeed} \\
\cmidrule(lr){3-4}\cmidrule(lr){5-6}\cmidrule(lr){8-9}\cmidrule(l){10-11}
Task & \cDemo & 1--2\,s & 8--16\,s & $0.5\times$ & $1.5\times$ & \cDemo & 1--2\,s & 8--16\,s & $0.5\times$ & $1.5\times$ \\
\midrule
Lift Pot            & 38 & 0 & 0 & 0 & 0 & 44 & 2 & 6 & 12 & 0 \\
Grab Roller         & 84 & 46 & 22 & 32 & 52 & 80 & 62 & 24 & 40 & 56 \\
\addlinespace[1pt]
Handover Block      & 22 & 2 & 4 & 0 & 8 & 20 & 18 & 18 & 28 & 12 \\
Handover Mic        & 98 & 0 & 0 & 0 & 96 & 66 & 50 & 54 & 48 & 32 \\
Hanging Mug         & 12 & 14 & 6 & 4 & 0 & 10 & 12 & 12 & 8 & 0 \\
Put Bottles Dustbin & 54 & 64 & 24 & 44 & 64 & 54 & 48 & 52 & 56 & 36 \\
\addlinespace[1pt]
Stack Blocks Three  & 100 & 92 & 20 & 36 & 100 & 100 & 100 & 50 & 84 & 100 \\
Place Object Basket & 56 & 44 & 22 & 8 & 72 & 74 & 78 & 70 & 52 & 84 \\
\addlinespace[1pt]
Beam                & 0 & 0 & 0 & 0 & 0 & 0 & 0 & 0 & 0 & 0 \\
Plumber's Block     & 0 & 0 & 0 & 0 & 0 & 0 & 0 & 0 & 0 & 0 \\
\midrule
Mean                      & 46.4 & 26.2 & 9.8 & 12.4 & 39.2 & 44.8 & 37.0 & 28.6 & 32.8 & 32.0 \\
\bottomrule
\end{tabular}
\end{table*}
\begin{table*}[p]
\centering
\footnotesize
\setlength{\tabcolsep}{4pt}
\renewcommand{\arraystretch}{0.86}
\captionsetup{skip=3pt}
\caption{\textbf{Success rate (\%) of DP per task}, with and without Fermata-hold, as in \cref{tab:per_task}.}
\label{tab:per_task_dp}
\begin{tabular}{@{}lccccc@{\hspace{14pt}}ccccc@{}}
\toprule
& \multicolumn{5}{c}{DP~\cite{chi2023diffusionpolicy}} & \multicolumn{5}{c}{DP + Fermata-hold} \\
\cmidrule(lr){2-6}\cmidrule(l){7-11}
& & \multicolumn{2}{c}{\cPause} & \multicolumn{2}{c}{\cSpeed} & & \multicolumn{2}{c}{\cPause} & \multicolumn{2}{c}{\cSpeed} \\
\cmidrule(lr){3-4}\cmidrule(lr){5-6}\cmidrule(lr){8-9}\cmidrule(l){10-11}
Task & \cDemo & 1--2\,s & 8--16\,s & $0.5\times$ & $1.5\times$ & \cDemo & 1--2\,s & 8--16\,s & $0.5\times$ & $1.5\times$ \\
\midrule
Lift Pot & 42 & 0 & 0 & 0 & 24 & 30 & 2 & 2 & 0 & 4 \\
Grab Roller & 50 & 30 & 6 & 12 & 44 & 30 & 22 & 10 & 12 & 24 \\
\addlinespace[1pt]
Handover Block & 24 & 12 & 10 & 4 & 16 & 20 & 14 & 12 & 28 & 28 \\
Handover Mic & 84 & 4 & 0 & 20 & 84 & 28 & 28 & 18 & 32 & 16 \\
Hanging Mug & 0 & 2 & 0 & 0 & 0 & 0 & 0 & 0 & 0 & 0 \\
Put Bottles Dustbin & 10 & 18 & 14 & 4 & 20 & 16 & 30 & 12 & 16 & 16 \\
\addlinespace[1pt]
Stack Blocks Three & 0 & 4 & 0 & 0 & 0 & 2 & 0 & 0 & 0 & 0 \\
Place Object Basket & 94 & 84 & 30 & 80 & 92 & 68 & 60 & 26 & 60 & 68 \\
\addlinespace[1pt]
Beam & 4 & 16 & 16 & 12 & 0 & 18 & 18 & 16 & 12 & 0 \\
Plumber's Block & 0 & 0 & 0 & 0 & 0 & 0 & 0 & 0 & 0 & 0 \\
\midrule
Mean & 30.8 & 17.0 & 7.6 & 13.2 & 28.0 & 21.2 & 17.4 & 9.6 & 16.0 & 15.6 \\
\bottomrule
\end{tabular}
\vspace{2pt}
\caption{\textbf{Success rate (\%) of FastWAM per task}, with and without Fermata-hold, as in \cref{tab:per_task}.}
\label{tab:per_task_wam}
\begin{tabular}{@{}lccccc@{\hspace{14pt}}ccccc@{}}
\toprule
& \multicolumn{5}{c}{FastWAM~\cite{yuan2026fastwam}} & \multicolumn{5}{c}{FastWAM + Fermata-hold} \\
\cmidrule(lr){2-6}\cmidrule(l){7-11}
& & \multicolumn{2}{c}{\cPause} & \multicolumn{2}{c}{\cSpeed} & & \multicolumn{2}{c}{\cPause} & \multicolumn{2}{c}{\cSpeed} \\
\cmidrule(lr){3-4}\cmidrule(lr){5-6}\cmidrule(lr){8-9}\cmidrule(l){10-11}
Task & \cDemo & 1--2\,s & 8--16\,s & $0.5\times$ & $1.5\times$ & \cDemo & 1--2\,s & 8--16\,s & $0.5\times$ & $1.5\times$ \\
\midrule
Lift Pot & 48 & 4 & 2 & 0 & 0 & 58 & 20 & 8 & 16 & 0 \\
Grab Roller & 64 & 54 & 12 & 24 & 32 & 58 & 54 & 34 & 40 & 32 \\
\addlinespace[1pt]
Handover Block & 16 & 2 & 2 & 8 & 4 & 20 & 20 & 18 & 28 & 4 \\
Handover Mic & 96 & 0 & 0 & 0 & 100 & 64 & 60 & 72 & 68 & 44 \\
Hanging Mug & 4 & 4 & 2 & 0 & 0 & 10 & 4 & 2 & 0 & 0 \\
Put Bottles Dustbin & 40 & 34 & 18 & 28 & 36 & 46 & 48 & 42 & 36 & 8 \\
\addlinespace[1pt]
Stack Blocks Three & 58 & 58 & 0 & 8 & 52 & 68 & 64 & 2 & 56 & 68 \\
Place Object Basket & 46 & 46 & 6 & 20 & 40 & 32 & 34 & 38 & 36 & 44 \\
\addlinespace[1pt]
Beam & 0 & 0 & 0 & 0 & 0 & 0 & 0 & 0 & 0 & 0 \\
Plumber's Block & 0 & 0 & 0 & 0 & 0 & 0 & 0 & 0 & 0 & 0 \\
\midrule
Mean & 37.2 & 20.2 & 4.2 & 8.8 & 26.4 & 35.6 & 30.4 & 21.6 & 28.0 & 20.0 \\
\bottomrule
\end{tabular}
\vspace{2pt}
\caption{\textbf{Success rate (\%) of VPP2 per task}, with and without Fermata-hold, as in \cref{tab:per_task}.}
\label{tab:per_task_wam_fermata}
\begin{tabular}{@{}lccccc@{\hspace{14pt}}ccccc@{}}
\toprule
& \multicolumn{5}{c}{VPP2~\cite{guo2026vpp2}} & \multicolumn{5}{c}{VPP2 + Fermata-hold} \\
\cmidrule(lr){2-6}\cmidrule(l){7-11}
& & \multicolumn{2}{c}{\cPause} & \multicolumn{2}{c}{\cSpeed} & & \multicolumn{2}{c}{\cPause} & \multicolumn{2}{c}{\cSpeed} \\
\cmidrule(lr){3-4}\cmidrule(lr){5-6}\cmidrule(lr){8-9}\cmidrule(l){10-11}
Task & \cDemo & 1--2\,s & 8--16\,s & $0.5\times$ & $1.5\times$ & \cDemo & 1--2\,s & 8--16\,s & $0.5\times$ & $1.5\times$ \\
\midrule
Lift Pot & 58 & 2 & 0 & 4 & 0 & 56 & 16 & 4 & 20 & 0 \\
Grab Roller & 80 & 68 & 36 & 36 & 60 & 72 & 64 & 40 & 48 & 56 \\
\addlinespace[1pt]
Handover Block & 28 & 8 & 8 & 8 & 24 & 20 & 20 & 22 & 32 & 8 \\
Handover Mic & 94 & 0 & 0 & 0 & 96 & 24 & 26 & 46 & 44 & 28 \\
Hanging Mug & 4 & 4 & 6 & 0 & 0 & 10 & 8 & 8 & 0 & 0 \\
Put Bottles Dustbin & 32 & 32 & 18 & 28 & 44 & 26 & 48 & 40 & 24 & 20 \\
\addlinespace[1pt]
Stack Blocks Three & 70 & 62 & 2 & 20 & 80 & 78 & 82 & 6 & 28 & 76 \\
Place Object Basket & 70 & 54 & 10 & 24 & 64 & 64 & 54 & 50 & 52 & 44 \\
\addlinespace[1pt]
Beam & 0 & 0 & 0 & 0 & 0 & 0 & 0 & 0 & 0 & 0 \\
Plumber's Block & 0 & 0 & 0 & 0 & 0 & 0 & 0 & 0 & 0 & 0 \\
\midrule
Mean & 43.6 & 23.0 & 8.0 & 12.0 & 36.8 & 35.0 & 31.8 & 21.6 & 24.8 & 23.2 \\
\bottomrule
\end{tabular}
\vspace{2pt}
\caption{\textbf{Success rate (\%) of Qwen + $\pi_{0.5}$ per task}, with and without Fermata-hold, as in \cref{tab:per_task}.}
\label{tab:per_task_dual}
\begin{tabular}{@{}lccccc@{\hspace{14pt}}ccccc@{}}
\toprule
& \multicolumn{5}{c}{Qwen + $\pi_{0.5}$} & \multicolumn{5}{c}{Qwen + $\pi_{0.5}$ + Fermata-hold} \\
\cmidrule(lr){2-6}\cmidrule(l){7-11}
& & \multicolumn{2}{c}{\cPause} & \multicolumn{2}{c}{\cSpeed} & & \multicolumn{2}{c}{\cPause} & \multicolumn{2}{c}{\cSpeed} \\
\cmidrule(lr){3-4}\cmidrule(lr){5-6}\cmidrule(lr){8-9}\cmidrule(l){10-11}
Task & \cDemo & 1--2\,s & 8--16\,s & $0.5\times$ & $1.5\times$ & \cDemo & 1--2\,s & 8--16\,s & $0.5\times$ & $1.5\times$ \\
\midrule
Lift Pot & 34 & 0 & 0 & 0 & 0 & 40 & 8 & 4 & 4 & 0 \\
Grab Roller & 76 & 30 & 10 & 16 & 68 & 82 & 58 & 22 & 24 & 60 \\
\addlinespace[1pt]
Handover Block & 24 & 4 & 6 & 0 & 16 & 8 & 2 & 2 & 12 & 4 \\
Handover Mic & 98 & 0 & 0 & 24 & 100 & 44 & 20 & 0 & 12 & 76 \\
Hanging Mug & 12 & 14 & 10 & 0 & 0 & 4 & 6 & 4 & 4 & 0 \\
Put Bottles Dustbin & 28 & 28 & 12 & 32 & 16 & 40 & 32 & 32 & 48 & 16 \\
\addlinespace[1pt]
Stack Blocks Three & 94 & 98 & 12 & 36 & 96 & 100 & 98 & 14 & 52 & 84 \\
Place Object Basket & 70 & 36 & 10 & 40 & 84 & 62 & 52 & 28 & 12 & 60 \\
\addlinespace[1pt]
Beam & 0 & 0 & 0 & 0 & 0 & 0 & 0 & 0 & 0 & 0 \\
Plumber's Block & 0 & 0 & 0 & 0 & 0 & 0 & 0 & 0 & 0 & 0 \\
\midrule
Mean & 43.6 & 21.0 & 6.0 & 14.8 & 38.0 & 38.0 & 27.6 & 10.6 & 16.8 & 30.0 \\
\bottomrule
\end{tabular}\end{table*}

\begin{table*}[!htbp]
\centering
\footnotesize
\setlength{\tabcolsep}{3.2pt}
\renewcommand{\arraystretch}{0.86}
\captionsetup{skip=3pt}
\caption{\textbf{Success rate (\%) per task with the three remedies.}
For each policy, the columns give the policy without a remedy (--) and with Fermata-hold (H), Fermata-mask (M), and Fermata-gate (G).
The upper half gives success under \cDemo{} and the lower half the perturbed mean.
The last row of each half is the mean over tasks, as in \cref{tab:main_results}.}
\label{tab:per_task_variants}
\begin{tabular}{@{}l cccc@{\hspace{10pt}}cccc@{\hspace{10pt}}cccc@{\hspace{10pt}}cccc@{}}
\toprule
& \multicolumn{4}{c}{$\pi_{0.5}$} & \multicolumn{4}{c}{DP} & \multicolumn{4}{c}{FastWAM} & \multicolumn{4}{c}{VPP2} \\
\cmidrule(lr){2-5}\cmidrule(lr){6-9}\cmidrule(lr){10-13}\cmidrule(l){14-17}
Task & -- & H & M & G & -- & H & M & G & -- & H & M & G & -- & H & M & G \\
\midrule
\multicolumn{17}{@{}l}{\textit{Success under \cDemo{}}} \\
\addlinespace[1pt]
Lift Pot & 38 & 44 & 38 & 60 & 42 & 30 & 40 & 32 & 48 & 58 & 54 & 56 & 58 & 56 & 54 & 50 \\
Grab Roller & 84 & 80 & 76 & 78 & 50 & 30 & 42 & 46 & 64 & 58 & 68 & 58 & 80 & 72 & 82 & 66 \\
\addlinespace[1pt]
Handover Block & 22 & 20 & 24 & 20 & 24 & 20 & 12 & 22 & 16 & 20 & 20 & 18 & 28 & 20 & 22 & 28 \\
Handover Mic & 98 & 66 & 100 & 100 & 84 & 28 & 64 & 82 & 96 & 64 & 92 & 92 & 94 & 24 & 94 & 92 \\
Hanging Mug & 12 & 10 & 14 & 14 & 0 & 0 & 2 & 2 & 4 & 10 & 4 & 6 & 4 & 10 & 10 & 16 \\
Put Bottles Dustbin & 54 & 54 & 50 & 52 & 10 & 16 & 26 & 22 & 40 & 46 & 48 & 34 & 32 & 26 & 42 & 30 \\
\addlinespace[1pt]
Stack Blocks Three & 100 & 100 & 98 & 98 & 0 & 2 & 0 & 4 & 58 & 68 & 64 & 54 & 70 & 78 & 80 & 76 \\
Place Object Basket & 56 & 74 & 80 & 62 & 94 & 68 & 56 & 76 & 46 & 32 & 52 & 42 & 70 & 64 & 68 & 68 \\
\addlinespace[1pt]
Beam & 0 & 0 & 0 & 4 & 4 & 18 & 16 & 6 & 0 & 0 & 0 & 0 & 0 & 0 & 0 & 0 \\
Plumber's Block & 0 & 0 & 0 & 0 & 0 & 0 & 0 & 2 & 0 & 0 & 0 & 0 & 0 & 0 & 0 & 0 \\
\addlinespace[1pt]
Mean & 46.4 & 44.8 & 48.0 & 48.8 & 30.8 & 21.2 & 25.8 & 29.4 & 37.2 & 35.6 & 40.2 & 36.0 & 43.6 & 35.0 & 45.2 & 42.6 \\
\midrule
\multicolumn{17}{@{}l}{\textit{Perturbed mean}} \\
\addlinespace[1pt]
Lift Pot & 0 & 5 & 1 & 14 & 6 & 2 & 2 & 16 & 2 & 11 & 0 & 16 & 2 & 10 & 0 & 17 \\
Grab Roller & 38 & 46 & 30 & 48 & 23 & 17 & 22 & 28 & 30 & 40 & 38 & 36 & 50 & 52 & 44 & 53 \\
\addlinespace[1pt]
Handover Block & 4 & 19 & 22 & 18 & 10 & 20 & 22 & 23 & 4 & 18 & 14 & 17 & 12 & 20 & 16 & 30 \\
Handover Mic & 24 & 46 & 86 & 79 & 27 & 24 & 40 & 73 & 25 & 61 & 75 & 80 & 24 & 36 & 86 & 90 \\
Hanging Mug & 6 & 8 & 4 & 12 & 0 & 0 & 0 & 0 & 2 & 2 & 1 & 4 & 2 & 4 & 4 & 12 \\
Put Bottles Dustbin & 49 & 48 & 54 & 48 & 14 & 18 & 13 & 18 & 29 & 34 & 46 & 31 & 30 & 33 & 36 & 36 \\
\addlinespace[1pt]
Stack Blocks Three & 62 & 84 & 82 & 78 & 1 & 0 & 0 & 1 & 30 & 48 & 38 & 43 & 41 & 48 & 46 & 60 \\
Place Object Basket & 36 & 71 & 74 & 62 & 72 & 54 & 60 & 64 & 28 & 38 & 52 & 45 & 38 & 50 & 62 & 58 \\
\addlinespace[1pt]
Beam & 0 & 0 & 0 & 5 & 11 & 12 & 8 & 2 & 0 & 0 & 0 & 0 & 0 & 0 & 0 & 0 \\
Plumber's Block & 0 & 0 & 0 & 0 & 0 & 0 & 1 & 1 & 0 & 0 & 0 & 0 & 0 & 0 & 0 & 0 \\
\addlinespace[1pt]
Mean & 21.9 & 32.6 & 35.3 & 36.4 & 16.5 & 14.7 & 17.0 & 22.6 & 14.9 & 25.0 & 26.4 & 27.1 & 20.0 & 25.4 & 29.3 & 35.5 \\
\bottomrule
\end{tabular}
\end{table*}

\begin{table}[!htbp]
\centering
\small
\definecolor{oracleGray}{gray}{0.42}
\newcommand*{\og}[1]{{\color{oracleGray}#1}}
\setlength{\tabcolsep}{6pt}
\caption{\textbf{Scene transitions under timing shifts} (\%).
Success $\to$ failure counts the pairs of the same scene that succeed under \cDemo{} and fail under the timing shift, and failure $\to$ success the reverse.
Both are shares of all pairs, averaged over tasks and conditions, and shading and gray follow \cref{tab:main_results}.}
\label{tab:transitions}
\begin{tabular}{@{}lc>{\columncolor{cmpOurs}}cc@{\hspace{18pt}}c>{\columncolor{cmpOurs}}cc@{}}
\toprule
& \multicolumn{3}{c}{Success $\to$ failure ($\downarrow$)} & \multicolumn{3}{c}{Failure $\to$ success ($\uparrow$)} \\
\cmidrule(lr){2-4}\cmidrule(l){5-7}
Policy & Base & + Fermata-hold & \og{+ oracle gate} & Base & + Fermata-hold & \og{+ oracle gate} \\
\midrule
DP~\cite{chi2023diffusionpolicy} & 19.0 & 14.7 & \og{11.0} & 4.7 & 8.2 & \og{6.6} \\
$\pi_{0.5}$~\cite{intelligence2025pi05} & 27.6 & 16.5 & \og{12.8} & 3.1 & 4.3 & \og{2.5} \\
FastWAM~\cite{yuan2026fastwam} & 25.1 & 15.8 & \og{10.8} & 2.8 & 5.2 & \og{3.8} \\
VPP2~\cite{guo2026vpp2} & 27.3 & 16.9 & \og{10.8} & 3.6 & 7.2 & \og{4.2} \\
Qwen~\cite{qwen35} + $\pi_{0.5}$ & 26.9 & 21.8 & -- & 3.3 & 5.1 & -- \\
\og{Oracle S2 + $\pi_{0.5}$} & \og{22.9} & \og{14.1} & -- & \og{5.7} & \og{2.5} & -- \\
\bottomrule
\end{tabular}
\end{table}

\subsection{Insertion Failures in Beam and Plumber's Block}
\label{sec:assembly_failures}
We examine why no policy succeeds in the two assembly tasks, even under \cDemo{}.
In Beam, the ego holds the base while the partner inserts the parts.
Under \cDemo{}, $\pi_{0.5}$ with and without Fermata-hold holds the base with both fingers before the first insertion in all 50 episodes, and every episode ends after the partner's insertion without the parts seated, whereas the replayed expert completes all 50 scenes.
At the partner's insertion, the tool center point of the ego lies 0.36\,cm from the expert for $\pi_{0.5}$ and 0.28\,cm with Fermata-hold, against 0.07\,cm for DP, which completes the assembly in 2 of 50 episodes.
The insertion tolerates little error in the pose of the base.
With the base about 3\,mm from its demonstrated pose, the parts do not seat, and even at 0.7\,mm DP completes only 2 of 50 assemblies.

In Plumber's Block, the ego inserts the tube itself.
Under \cDemo{}, $\pi_{0.5}$ with and without Fermata-hold and DP bring the grasped tube into contact with the base in almost all episodes, but no episode seats it, whereas the replayed expert completes all 50 scenes.

Both assembly tasks therefore fail at the insertion, a fine-manipulation step.

\subsection{Evaluation with Reactive Partners}
\label{sec:reactive_partners}

\paragrapht{Setup.} We test whether the gain of Fermata-hold remains with a partner that responds to the ego.
The partner of \cref{tab:main_results} replays its recording and does not respond to the ego.
We add two responses to the replay, a partner gate that pauses the partner until the ego finishes the stage that the partner waits for, and a retarget that shifts the partner's hand path with the object.
We evaluate each policy on the same 2,000 episodes (\cref{tab:reactive_partners}).
Pauses and speed changes apply to the timeline of the recording.
The partner gate extends the time budget by the time it pauses the partner, but by at most the base time budget.

\paragrapht{Results.} With both responses, Fermata-hold keeps its gain over $\pi_{0.5}$.
The perturbed mean rises by 10.7 points with both the replayed partner and the reactive partner.
The oracle gate raises it by nearly twice as much with both partners.
The reactive partner raises the perturbed mean of every policy slightly, and the order of the policies stays the same.
DP with Fermata-hold stays below DP with both partners.
For $\pi_{0.5}$ with and without Fermata-hold, most of this change comes at $1.5\times$ speed, where their success rises with the reactive partner.
Under pauses, the success of every policy stays about the same as with the replayed partner.
The partner gate alone accounts for the change at $1.5\times$ speed, and with the retarget alone, success at $1.5\times$ speed stays close to that with the replayed partner.
In Lift Pot, for example, $\pi_{0.5}$ succeeds in 36\% of the $1.5\times$ episodes with the partner gate and in none with the retarget alone, because without the partner gate the partner lifts the pot before the ego grasps it.
The retarget changes the partner's path in 47 of the 50 Handover Mic episodes of DP under \cDemo{}, and the success of DP there drops from 84\% to 76\%.

With a partner that responds to the ego, Fermata-hold keeps its gain of 10.7 points in perturbed mean over $\pi_{0.5}$.

\begin{table*}[!htbp]
\centering
\small
\setlength{\tabcolsep}{5pt}
\definecolor{oracleGray}{gray}{0.42}
\newcommand*{\og}[1]{{\color{oracleGray}#1}}
\caption{\textbf{Success rate (\%) with reactive partners.}
Replayed is the partner of \cref{tab:main_results}.
Gate, the partner gate, pauses the recording until the ego finishes the stage that the partner waits for.
Retarget shifts the partner's hand path with the object by at most 8\,cm and 30\textdegree.
Handover Mic, Place Object Basket, and Plumber's Block have no partner gate.}
\label{tab:reactive_partners}
\begin{tabular}{@{}llcccccc@{}}
\toprule
Policy & Partner & \cDemo & \shortstack{\cPause\\1--2\,s} & \shortstack{\cPause\\8--16\,s} & \shortstack{\cSpeed\\$0.5\times$} & \shortstack{\cSpeed\\$1.5\times$} & \shortstack{Perturbed\\mean} \\
\midrule
$\pi_{0.5}$ & Replayed & 46.4 & 26.2 & 9.8 & 12.4 & 39.2 & 21.9 \\
& Gate & 47.2 & 24.6 & 9.8 & 11.2 & 47.6 & 23.3 \\
& Retarget & 47.4 & 25.8 & 10.0 & 12.0 & 37.6 & 21.4 \\
& Retarget + gate & 48.4 & 24.8 & 10.8 & 10.8 & 46.8 & 23.3 \\
\addlinespace[2pt]
\quad + Fermata-hold & Replayed & 44.8 & 37.0 & 28.6 & 32.8 & 32.0 & 32.6 \\
& Gate & 45.8 & 36.0 & 26.2 & 28.8 & 36.4 & 31.9 \\
& Retarget & 43.8 & 38.4 & 29.6 & 31.2 & 32.8 & 33.0 \\
& Retarget + gate & 45.4 & 38.8 & 29.0 & 32.0 & 36.0 & 34.0 \\
\addlinespace[2pt]
\og{\quad + oracle gate} & \og{Replayed} & \og{51.6} & \og{47.8} & \og{46.4} & \og{34.8} & \og{36.4} & \og{41.4} \\
& \og{Retarget + gate} & \og{51.2} & \og{48.8} & \og{48.4} & \og{32.8} & \og{42.4} & \og{43.1} \\
\midrule
DP & Replayed & 30.8 & 17.0 & 7.6 & 13.2 & 28.0 & 16.5 \\
& Retarget + gate & 32.6 & 18.8 & 6.6 & 17.2 & 24.4 & 16.8 \\
\addlinespace[2pt]
\quad + Fermata-hold & Replayed & 21.2 & 17.4 & 9.6 & 16.0 & 15.6 & 14.7 \\
& Retarget + gate & 22.0 & 17.0 & 11.2 & 12.0 & 21.6 & 15.5 \\
\bottomrule
\end{tabular}
\end{table*}

\FloatBarrier
\subsection{Departure Timing}
\label{sec:departure_analysis}
\begin{figure*}[!htbp]
  \centering
  \includegraphics[width=\linewidth]{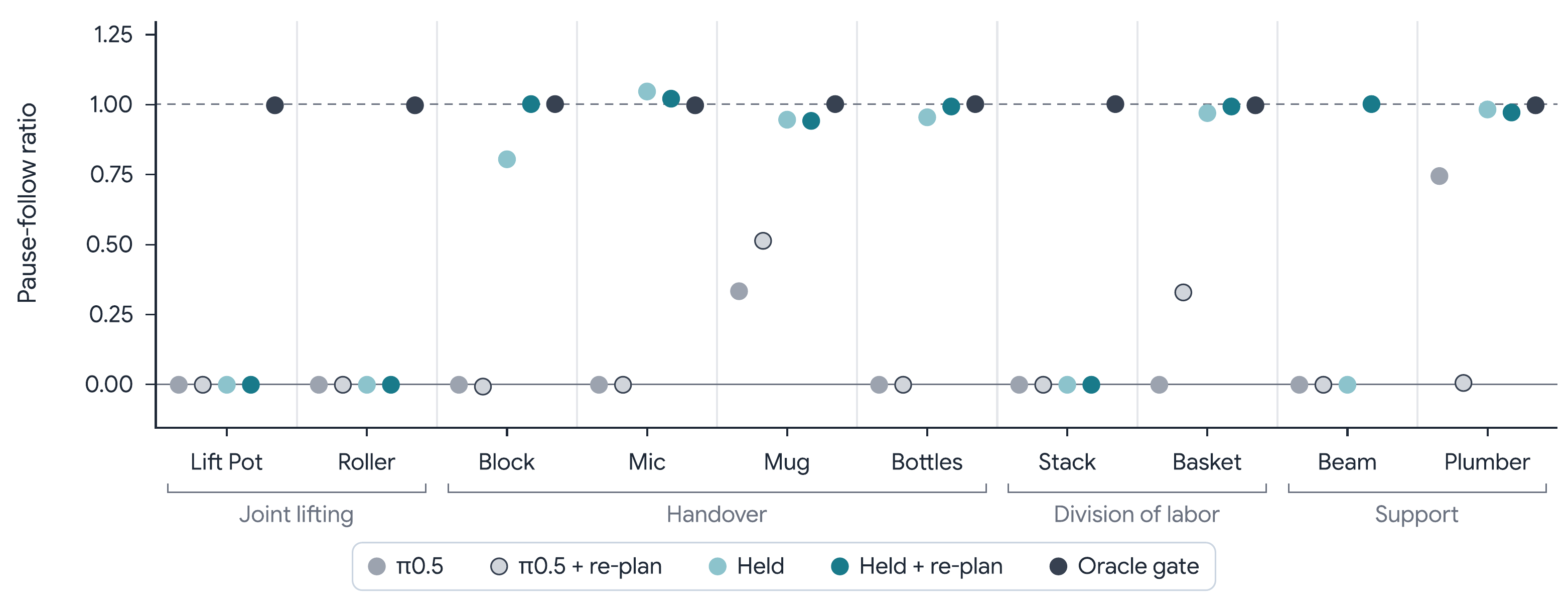}
  \caption{\textbf{Pause-follow ratio per task} (\cref{tab:departure_ratio}).}
  \label{fig:departure_tasks}
\end{figure*}

We measure how far the departure of the ego follows the length of the partner's pause.
The ego arrives at its waiting position when its tool center point is within 3\,cm of the position where the expert waits in the same scene and when, for 3 consecutive observations, the measured joints and the joint targets stay within 0.01\,rad, and the gripper within 0.01.
A departure is the first of 3 consecutive observations after the arrival in which the tool center point has moved more than 2\,cm from its value on arrival or the gripper command has changed by more than 0.1.
For each scene, departure times are counted from the start of the pause.
The pause-follow ratio is the difference between the departure times under the long and the short pause, divided by the difference of the two pause lengths.
The ratio of a policy is the mean over tasks of the median over scenes, and the intervals come from resampling the scenes within each task 10,000 times.
\Cref{tab:departure_ratio} and \cref{fig:departure_tasks} give the ratio of every task.
We vary the motion threshold of the departure from 1 to 4\,cm in \cref{tab:departure_sweep}.
\Cref{tab:mic_success} lists the success, the ratio, and the ratio of the opening command of the gripper alone in Handover Mic.

\begin{table*}[!htbp]
\centering
\small
\definecolor{oracleGray}{gray}{0.42}
\newcommand*{\og}[1]{{\color{oracleGray}#1}}
\setlength{\tabcolsep}{4pt}
\ifsuppAlternatives\def\drCols{6}\def\drMask#1{& #1}\else\def\drCols{5}\def\drMask#1{}\fi
\caption{\textbf{Pause-follow ratio per task.}
Each cell is the median over scenes of the departure delay divided by the added pause.
Cells use the 32 to 50 scenes in which the ratio is defined, except Handover Block (9 to 12), Fermata-hold in Beam (15), and the oracle gate in Lift Pot (16) and Beam (none).
Intervals come from resampling the scenes within each task.}
\label{tab:departure_ratio}
\begin{tabular}{@{}l*{\drCols}{c}@{}}
\toprule
Task & $\pi_{0.5}$ & \shortstack{$\pi_{0.5}$\\+ re-plan} & Held & \shortstack{Held + re-plan\\(Fermata-hold)} \drMask{\shortstack{Masked + re-plan\\(Fermata-mask)}} & \og{Oracle gate} \\
\midrule
\textit{Joint lifting} & & & & \drMask{} & \\
\quad Lift Pot & 0.00 & 0.00 & 0.00 & 0.00 \drMask{0.00} & \og{1.00} \\
\quad Grab Roller & 0.00 & 0.00 & 0.00 & 0.00 \drMask{0.00} & \og{1.00} \\
\textit{Handover} & & & & \drMask{} & \\
\quad Handover Block & 0.00 & $-$0.01 & 0.81 & 1.00 \drMask{0.76} & \og{1.00} \\
\quad Handover Mic & 0.00 & 0.00 & 1.05 & 1.02 \drMask{0.99} & \og{1.00} \\
\quad Hanging Mug & 0.33 & 0.51 & 0.95 & 0.94 \drMask{0.86} & \og{1.00} \\
\quad Put Bottles Dustbin & 0.00 & 0.00 & 0.96 & 0.99 \drMask{0.00} & \og{1.00} \\
\textit{Division of labor} & & & & \drMask{} & \\
\quad Stack Blocks Three & 0.00 & 0.00 & 0.00 & 0.00 \drMask{0.00} & \og{1.00} \\
\quad Place Object Basket & 0.00 & 0.33 & 0.97 & 0.99 \drMask{1.00} & \og{1.00} \\
\textit{Support} & & & & \drMask{} & \\
\quad Beam & 0.00 & 0.00 & 0.00 & 1.00 \drMask{0.00} & \og{--} \\
\quad Plumber's Block & 0.75 & 0.01 & 0.98 & 0.97 \drMask{1.01} & \og{1.00} \\
\midrule
Mean over tasks & 0.11 & 0.08 & 0.57 & 0.69 \drMask{0.46} & \og{1.00} \\
95\% interval & [0.06, 0.16] & [0.05, 0.14] & [0.49, 0.66] & [0.60, 1.05] \drMask{[0.38, 0.49]} & \og{[1.00, 1.00]} \\
\bottomrule
\end{tabular}
\end{table*}
\begin{table*}[!htbp]
\centering
\definecolor{oracleGray}{gray}{0.42}
\newcommand*{\og}[1]{{\color{oracleGray}#1}}
\begin{minipage}[t]{0.36\linewidth}
\centering
\small
\setlength{\tabcolsep}{5pt}
\caption{\textbf{Pause-follow ratio by departure threshold.}
Means over tasks, with the gripper threshold kept at 0.1.}
\label{tab:departure_sweep}
\begin{adjustbox}{max width=\linewidth}\begin{tabular}{@{}lccc@{}}
\toprule
& \multicolumn{3}{c}{TCP threshold} \\
\cmidrule(l){2-4}
Policy & 1\,cm & 2\,cm & 4\,cm \\
\midrule
$\pi_{0.5}$ & 0.06 & 0.11 & 0.18 \\
$\pi_{0.5}$ + re-plan & 0.03 & 0.08 & 0.13 \\
Held & 0.31 & 0.57 & 0.60 \\
Held + re-plan & 0.38 & 0.69 & 0.70 \\
\og{Oracle gate} & \og{0.89} & \og{1.00} & \og{1.00} \\
\bottomrule
\end{tabular}\end{adjustbox}
\end{minipage}\hfill
\begin{minipage}[t]{0.60\linewidth}
\centering
\small
\setlength{\tabcolsep}{4pt}
\caption{\textbf{Handover Mic over 100 paused episodes of $\pi_{0.5}$} (1 to 16\,s pauses).
Ratio uses any motion of the tool center point or gripper, and command ratio the opening command alone.
The last column counts episodes without an opening command.}
\label{tab:mic_success}
\begin{adjustbox}{max width=\linewidth}\begin{tabular}{@{}llcccc@{}}
\toprule
Targets & Execution & Success & Ratio & \shortstack{Command\\ratio} & \shortstack{No opening\\command} \\
\midrule
Demonstrated & Full chunk & 0 & 0.00 & 0.00 & 0 \\
Demonstrated & Re-planning & 0 & 0.00 & 0.00 & 0 \\
Held & Full chunk & 8 & 1.05 & -- & 92 \\
Held & Re-planning & 52 & 1.02 & 1.03 & 46 \\
\og{Demonstrated} & \og{Oracle gate} & \og{100} & \og{1.00} & \og{1.00} & \og{0} \\
\bottomrule
\end{tabular}\end{adjustbox}
\end{minipage}
\end{table*}

\FloatBarrier
\subsection{Input-Freeze Analysis}
\label{sec:input_freeze}
We test whether Fermata-hold detects the cue in the camera images or in its own joint state.
In the 8\,s pause condition, we replace the camera images, the left-arm joint state, or both by their first values after the pause starts and keep them until the ego departs.
The hold check of Fermata-hold still uses the live state.
For every task and treatment, \cref{tab:input_freeze} lists the success, the departures within 2\,s after the cue, the episodes without a departure, and the episodes in which a model query before the departure received the frozen input, over the same scenes as \cref{tab:resumption}.

\paragrapht{Results.} With frozen images, Fermata-hold departs on time in almost no episode and loses almost all of its successes in Handover Mic and Place Object Basket.
Freezing the joint state lowers its success much less and leaves timely departures in Hanging Mug, Place Object Basket, and Put Bottles Dustbin.

Fermata-hold therefore detects the cue in the camera images.

\begin{table*}[!htbp]
\centering
\footnotesize
\setlength{\tabcolsep}{2.6pt}
\caption{\textbf{Input freeze under 8\,s pauses.}
Episodes out of the scenes of \cref{tab:resumption}, with the images (Img.), the joint state (State), or both frozen from the start of the pause until the departure.
None is the main evaluation without a freeze, the same as the successes before the slowdown in \cref{tab:resumption}.
A timely departure comes within 2\,s after the cue, and No departure counts the episodes in which the ego never leaves its waiting position.}
\label{tab:input_freeze}
\begin{tabular}{@{}llcccccccccccccc@{}}
\toprule
& & & \multicolumn{4}{c}{Success} & \multicolumn{3}{c}{Timely departure} & \multicolumn{3}{c}{No departure} & \multicolumn{3}{c}{Frozen input used} \\
\cmidrule(lr){4-7}\cmidrule(lr){8-10}\cmidrule(lr){11-13}\cmidrule(l){14-16}
Task & Policy & Scenes & None & Img. & State & Both & Img. & State & Both & Img. & State & Both & Img. & State & Both \\
\midrule
Lift Pot & $\pi_{0.5}$ & 17 & 0 & 1 & 1 & 0 & 0 & 1 & 0 & 3 & 2 & 3 & 17 & 17 & 17 \\
 & Fermata-hold & & 3 & 5 & 0 & 1 & 0 & 0 & 0 & 6 & 2 & 5 & 17 & 17 & 17 \\
\addlinespace[1pt]
Grab Roller & $\pi_{0.5}$ & 25 & 8 & 7 & 6 & 5 & 1 & 0 & 1 & 4 & 6 & 3 & 24 & 24 & 25 \\
 & Fermata-hold & & 7 & 7 & 6 & 5 & 0 & 0 & 0 & 4 & 4 & 6 & 24 & 24 & 24 \\
\addlinespace[1pt]
Handover Block & $\pi_{0.5}$ & 24 & 1 & 0 & 0 & 0 & 0 & 0 & 0 & 16 & 16 & 16 & 16 & 16 & 16 \\
 & Fermata-hold & & 8 & 8 & 6 & 7 & 0 & 3 & 0 & 16 & 16 & 16 & 24 & 24 & 24 \\
\addlinespace[1pt]
Handover Mic & $\pi_{0.5}$ & 25 & 0 & 0 & 0 & 0 & 0 & 0 & 0 & 0 & 0 & 0 & 0 & 0 & 0 \\
 & Fermata-hold & & 11 & 0 & 6 & 0 & 0 & 6 & 0 & 25 & 2 & 25 & 25 & 25 & 25 \\
\addlinespace[1pt]
Hanging Mug & $\pi_{0.5}$ & 24 & 1 & 1 & 1 & 0 & 1 & 16 & 0 & 14 & 0 & 19 & 17 & 16 & 19 \\
 & Fermata-hold & & 4 & 1 & 2 & 2 & 0 & 15 & 0 & 18 & 2 & 16 & 19 & 20 & 17 \\
\addlinespace[1pt]
Put Bottles Dustbin & $\pi_{0.5}$ & 25 & 4 & 5 & 4 & 6 & 0 & 0 & 0 & 3 & 4 & 4 & 7 & 7 & 6 \\
 & Fermata-hold & & 15 & 7 & 15 & 6 & 0 & 9 & 0 & 13 & 4 & 17 & 17 & 16 & 19 \\
\addlinespace[1pt]
Stack Blocks Three & $\pi_{0.5}$ & 25 & 1 & 2 & 2 & 2 & 0 & 0 & 0 & 0 & 0 & 1 & 6 & 7 & 7 \\
 & Fermata-hold & & 15 & 14 & 16 & 15 & 0 & 4 & 0 & 5 & 0 & 4 & 14 & 14 & 14 \\
\addlinespace[1pt]
Place Object Basket & $\pi_{0.5}$ & 24 & 5 & 6 & 3 & 2 & 1 & 1 & 1 & 0 & 0 & 0 & 10 & 10 & 10 \\
 & Fermata-hold & & 16 & 2 & 15 & 2 & 1 & 14 & 1 & 20 & 0 & 20 & 24 & 24 & 24 \\
\addlinespace[1pt]
Beam & $\pi_{0.5}$ & 25 & 0 & 0 & 0 & 0 & 0 & 0 & 0 & 0 & 0 & 0 & 0 & 0 & 0 \\
 & Fermata-hold & & 0 & 0 & 0 & 0 & 0 & 0 & 0 & 21 & 5 & 15 & 22 & 13 & 15 \\
\addlinespace[1pt]
Plumber's Block & $\pi_{0.5}$ & 25 & 0 & 0 & 0 & 0 & 0 & 25 & 0 & 25 & 0 & 25 & 25 & 25 & 25 \\
 & Fermata-hold & & 0 & 0 & 0 & 0 & 0 & 25 & 0 & 25 & 0 & 25 & 25 & 25 & 25 \\
\bottomrule
\end{tabular}
\end{table*}

\FloatBarrier
\subsection{Partner Slowdown after Resumption}
\label{sec:resumption}
We test whether the ego departs after the actual cue when the partner moves slowly after its pause.
Under an 8\,s pause, we run the segment between the resumption of the partner and the cue of the expert at one third of the speed and leave the rest of the recording unchanged.
The time budget grows by the added length, and the cue is recomputed from the simulator state of each run.
The ratio is the delay of the departure after the resumption divided by the actual delay of the cue.
\Cref{tab:resumption} lists the success before and after the slowdown and the ratio of every task.
We leave out 22 episodes in 11 scenes in which the segment cannot be defined.

\paragrapht{Results.} After the slowed resumption, the departures of Fermata-hold follow the delayed cue in Place Object Basket, Put Bottles Dustbin, and Plumber's Block, and are delayed by more than the cue in Handover Block and Handover Mic.
The departures of $\pi_{0.5}$ do not follow the delay of the cue in any task in which the ratio is defined.
Under the slowdown, the success of Fermata-hold changes by at most three episodes per task, except in Hanging Mug, where it falls from four episodes to none.

After a slowed resumption, the departures of Fermata-hold follow the delayed cue in five tasks, whereas those of $\pi_{0.5}$ follow it in none.

\begin{table*}[!htbp]
\centering
\small
\setlength{\tabcolsep}{5pt}
\caption{\textbf{Partner slowdown after resumption.}
Under an 8\,s pause, the partner moves at one third of its speed from its resumption to the cue.
Success counts episodes before $\to$ after the slowdown, and the counts after come from a new run.
Ratio is the median departure delay after the resumption divided by the cue delay, over $n$ scenes.}
\label{tab:resumption}
\begin{tabular}{@{}lccccccc@{}}
\toprule
& & \multicolumn{3}{c}{$\pi_{0.5}$} & \multicolumn{3}{c}{Fermata-hold} \\
\cmidrule(lr){3-5}\cmidrule(l){6-8}
Task & Scenes & Success & Ratio & $n$ & Success & Ratio & $n$ \\
\midrule
Lift Pot & 17 & 0$\to$0 & -- & 0 & 3$\to$1 & 0.02 & 1 \\
Grab Roller & 25 & 8$\to$2 & 0.01 & 10 & 7$\to$5 & $-$0.01 & 8 \\
Handover Block & 24 & 1$\to$0 & 0.00 & 8 & 8$\to$8 & 2.52 & 8 \\
Handover Mic & 25 & 0$\to$0 & -- & 0 & 11$\to$10 & 1.45 & 24 \\
Hanging Mug & 24 & 1$\to$0 & 0.00 & 24 & 4$\to$0 & 0.41 & 23 \\
Put Bottles Dustbin & 25 & 4$\to$7 & 0.00 & 19 & 15$\to$14 & 0.89 & 21 \\
Stack Blocks Three & 25 & 1$\to$2 & $-$0.05 & 1 & 15$\to$12 & 0.00 & 15 \\
Place Object Basket & 24 & 5$\to$2 & 0.00 & 3 & 16$\to$13 & 0.99 & 18 \\
Beam & 25 & 0$\to$0 & -- & 0 & 0$\to$0 & -- & 0 \\
Plumber's Block & 25 & 0$\to$0 & 0.19 & 25 & 0$\to$0 & 1.06 & 25 \\
\bottomrule
\end{tabular}
\end{table*}

\FloatBarrier
\subsection{Arrival and Departure Categories under Long Pauses}
\label{sec:failure_categories}
\begin{figure*}[!htbp]
  \centering
  \includegraphics[width=\linewidth]{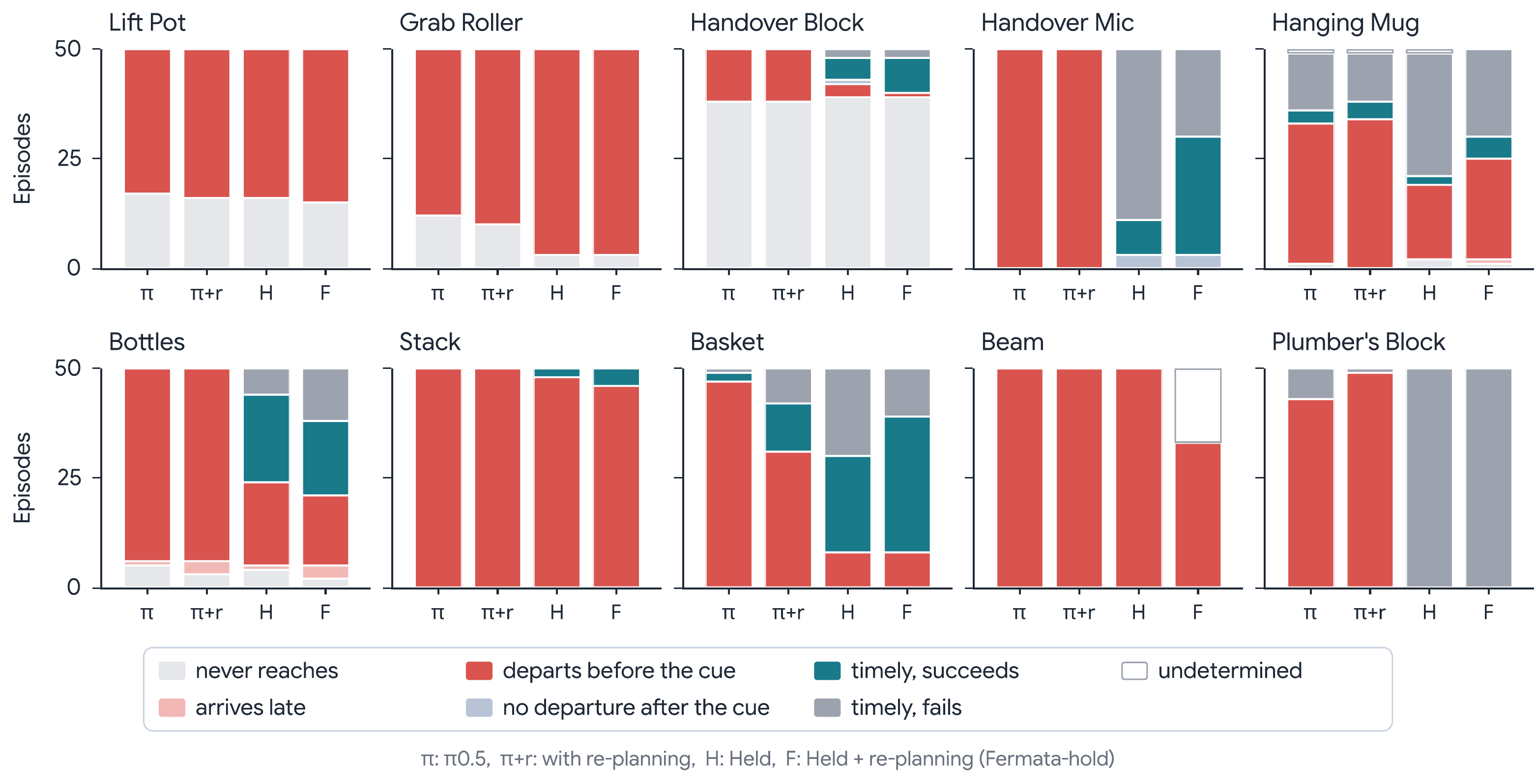}
  \caption{\textbf{Episodes under 8--16\,s pauses by arrival and departure}, 50 per task and policy.}
  \label{fig:failure_categories}
\end{figure*}

We examine whether the ego arrives late or departs early under 8--16\,s pauses.
In \cref{fig:failure_categories}, we sort the episodes under 8--16\,s pauses by when the ego arrives and departs relative to the cue.
Each episode is placed in the first category of the legend that applies.
In \emph{never reaches}, the ego does not reach its waiting position.
In \emph{arrives late}, it reaches the waiting position only after the cue.
In \emph{departs before the cue}, it leaves the waiting position before the cue or without an observed cue.
In \emph{no departure after the cue}, it stays at the waiting position after the cue until the episode ends.
In \emph{timely, succeeds} and \emph{timely, fails}, it departs after the cue, and the episode succeeds or fails.
\emph{Undetermined} contains the episodes whose records do not show the cue or the departure.
In Handover Mic, $\pi_{0.5}$ departs before the cue in all 50 episodes.
Fermata-hold departs after the cue in 47 episodes, succeeds in 27, and fails after a timely departure in 20.
Fermata-hold does not follow the pause in Lift Pot, Grab Roller, and Stack Blocks Three (\cref{tab:departure_ratio}).
In no episode of these tasks does the ego arrive after the cue.
Under 8--16\,s pauses, Fermata-hold departs before the cue in 35 of the 50 Lift Pot episodes and 47 of the 50 Grab Roller episodes.
In Lift Pot, it departs about 1\,s after it reaches its waiting position, and therefore about 2.5\,s after the pause starts under both 8\,s and 16\,s pauses.
In Stack Blocks Three, Fermata-hold reaches its waiting position before the partner pauses.
It departs before the cue in 46 of 50 episodes, 29 of them before the pause starts, and 21 of these 46 episodes still succeed.

Under 8--16\,s pauses, Fermata-hold never arrives late in Lift Pot, Grab Roller, and Stack Blocks Three, and it departs before the cue in most of their episodes.

\FloatBarrier
\subsection{Timing Statistics under \cDemo{}}
\label{sec:demo_timing}
We measure how Fermata-hold changes the episode length and the departure timing of $\pi_{0.5}$ under \cDemo{}.
\Cref{tab:demo_timing} compares the episode length of Fermata-hold and $\pi_{0.5}$ under \cDemo{} on the scenes that both solve, lists the share of hold checks that pass outside the waits, and gives the time from the cue to the departure.
Beam and Plumber's Block have no scene that both policies solve.

Over the 190 scenes that both policies solve under \cDemo{}, Fermata-hold episodes have a 0.17\,s longer median duration than $\pi_{0.5}$ episodes.

\begin{table}[!htbp]
\centering
\small
\setlength{\tabcolsep}{4pt}
\caption{\textbf{Timing under \cDemo{}.}
Episode length is the median of Fermata-hold minus $\pi_{0.5}$ over the scenes that both solve.
Hold outside waits is the share of queries outside the arrival-to-cue interval whose hold check passes.
Cue to departure is the median over the episodes that depart after the cue.}
\label{tab:demo_timing}
\begin{tabular}{@{}lccccc@{}}
\toprule
& & & & \multicolumn{2}{c}{Cue to departure (s)} \\
\cmidrule(l){5-6}
Task & Scenes & \shortstack{Episode\\length (s)} & \shortstack{Hold outside\\waits (\%)} & $\pi_{0.5}$ & Fermata-hold \\
\midrule
Lift Pot & 16 & $-$0.04 & 0 & 0.36 & 0.39 \\
Grab Roller & 39 & 0.11 & 2 & 0.33 & 0.84 \\
Handover Block & 7 & 0.00 & -- & -- & -- \\
Handover Mic & 33 & 0.28 & 36 & 0.18 & 0.60 \\
Hanging Mug & 2 & $-$1.55 & -- & 1.20 & 1.38 \\
Put Bottles Dustbin & 19 & 1.98 & 1 & 0.12 & 0.30 \\
Stack Blocks Three & 50 & 0.16 & 9 & 0.12 & 0.51 \\
Place Object Basket & 24 & 0.50 & 24 & 0.18 & 0.72 \\
Beam & 0 & -- & 0 & -- & -- \\
Plumber's Block & 0 & -- & 23 & 1.50 & 0.72 \\
\bottomrule
\end{tabular}
\end{table}

\FloatBarrier
\ifsuppAlternatives
\section{Baselines and Alternative Remedies}
\else
\section{Other Baselines}
\fi
\label{sec:other_baselines}
\subsection{Partner Information in Monolithic Policies}
\label{sec:partner_information_ablation}
We test whether information about the partner, as an input or as a training target, raises the success of $\pi_{0.5}$ under timing shifts.
\Cref{tab:partner_information_ablation} compares $\pi_{0.5}$ with three variants.
Two variants receive the partner's joint state as an extra input, alone or with its velocity, and one variant also predicts the partner's actions as an additional training target.
All variants execute only the left-arm actions.
The partner's state as an input barely changes success under timing shifts.
Under 8--16\,s pauses, the two input variants succeed slightly more often than $\pi_{0.5}$, and their perturbed means stay about the same as that of $\pi_{0.5}$.
Predicting the partner's actions changes the training target rather than the input and raises success under 8--16\,s pauses from 9.8\% to 14.8\%, about the same as with the timing-perturbed demonstrations.
It also lowers success at $1.5\times$ speed, so its perturbed mean rises only slightly.
All three variants reach higher success under \cDemo{} and have a slightly lower paired success.

Information about the partner therefore raises the perturbed mean of $\pi_{0.5}$ at most slightly, and all three variants stay about 10 points below Fermata-hold (\cref{tab:main_results}).

\begin{table*}[!htbp]
\centering
\small
\setlength{\tabcolsep}{5pt}
\caption{\textbf{Partner information in monolithic $\pi_{0.5}$.}
Success rate (\%).
Baseline is $\pi_{0.5}$ of \cref{tab:main_results}.
The variants train on the same demonstrations for the same 20k steps and are evaluated under the same protocol as the baseline.}
\label{tab:partner_information_ablation}
\begin{tabular}{@{}lccccccc@{}}
\toprule
$\pi_{0.5}$ variant & \cDemo & \shortstack{\cPause\\1--2\,s} & \shortstack{\cPause\\8--16\,s} & \shortstack{\cSpeed\\$0.5\times$} & \shortstack{\cSpeed\\$1.5\times$} & \shortstack{Perturbed\\mean} & \shortstack{Paired\\success} \\
\midrule
Baseline                   & 46.4 & 26.2 & 9.8 & 12.4 & 39.2 & 21.9 & 38.1 \\
Both-arm state input                       & 48.4 & 24.2 & 11.2 & 15.6 & 38.8 & 22.5 & 36.5 \\
Both-arm state and partner velocity input & 49.6 & 24.8 & 12.2 & 12.0 & 41.2 & 22.6 & 36.2 \\
Both-arm action prediction                 & 48.6 & 24.2 & 14.8 & 16.0 & 36.4 & 22.9 & 37.6 \\
\bottomrule
\end{tabular}
\end{table*}

\FloatBarrier
\subsection{Policies Trained Only on Timing-Perturbed Demonstrations}
\label{sec:perturbed_only}
\begin{table*}[!htbp]
\centering
\small
\setlength{\tabcolsep}{4pt}
\caption{\textbf{Training only on timing-perturbed demonstrations.}
Success (\%).
Perturbed only omits the original demonstrations.}
\label{tab:perturbed_only}
\begin{tabular}{@{}llccccccc@{}}
\toprule
& & & \multicolumn{2}{c}{\cPause} & \multicolumn{2}{c}{\cSpeed} & \multicolumn{2}{c}{Summary} \\
\cmidrule(lr){4-5}\cmidrule(lr){6-7}\cmidrule(l){8-9}
Training data & Policy & \cDemo & 1--2\,s & 8--16\,s & $0.5\times$ & $1.5\times$ & \shortstack{Perturbed\\mean} & \shortstack{Paired\\success} \\
\midrule
Perturbed only & $\pi_{0.5}$ & 48.6 & 31.4 & 13.0 & 18.8 & 36.0 & 24.8 & 44.2 \\
Perturbed only & FastWAM & 51.8 & 32.4 & 16.2 & 15.2 & 32.8 & 24.2 & 41.2 \\
Perturbed only & VPP2 & 46.2 & 33.0 & 15.0 & 18.8 & 31.6 & 24.6 & 46.6 \\
\bottomrule
\end{tabular}
\end{table*}

\paragrapht{Setup.} We test whether policies trained only on timing-perturbed demonstrations succeed under long pauses as often as Fermata-hold.
We train $\pi_{0.5}$, FastWAM, and VPP2 on the timing-perturbed demonstrations alone (\cref{tab:perturbed_only}), so that every training demonstration shows a pause or a speed change of the partner.

\paragrapht{Results.} Under 8--16\,s pauses, training on these demonstrations alone raises the success of $\pi_{0.5}$, FastWAM, and VPP2 over training on the original demonstrations (\cref{tab:main_results}).
Under the same pauses, Fermata-hold trained on the original demonstrations succeeds more often for all three policies.
Its paired success is also higher than that of the policies trained on perturbed demonstrations only, for $\pi_{0.5}$ 63.5\% against 44.2\%.

Timing-perturbed demonstrations alone therefore give lower success under long pauses than Fermata-hold trained on the original demonstrations.

\FloatBarrier
\subsection{Extended Pause Durations in Training Demonstrations}
\label{sec:long_pauses}
\begin{table}[!htbp]
\centering
\small
\setlength{\tabcolsep}{2.6pt}
\ifsuppAlternatives
\def\lpMaskedRow{\addlinespace[2pt]
\rowcolor{cmpOurs}
A & Masked & Re-plan & 48.0 & 40.6 & 26.6 & 34.4 & 39.6 & 35.3 & 63.6 & 47 & 0.35 \\}
\else
\def\lpMaskedRow{}
\fi
\caption{\textbf{Extended pauses in the training demonstrations.}
Success (\%) of $\pi_{0.5}$ trained on the original demonstrations (A), with the timing-perturbed ones (A+C), or with pauses up to 24\,s (A+C-long).
Departures are the share of departing queries during the pause (\%) and the departures per second of pause.
Shading marks Fermata-hold\ifsuppAlternatives{} and Fermata-mask\fi.}
\label{tab:long_pauses}
\begin{tabular}{@{}lllccccccccc@{}}
\toprule
& & & & \multicolumn{2}{c}{\cPause} & \multicolumn{2}{c}{\cSpeed} & & & \multicolumn{2}{c}{Departures} \\
\cmidrule(lr){5-6}\cmidrule(lr){7-8}\cmidrule(l){11-12}
Data & Target & Exec. & \cDemo & 1--2\,s & 8--16\,s & $0.5\times$ & $1.5\times$ & \shortstack{Perturbed\\mean} & \shortstack{Paired\\success} & \shortstack{per\\query} & \shortstack{per\\second} \\
\midrule
A & Demo. & Full & 46.4 & 26.2 & 9.8 & 12.4 & 39.2 & 21.9 & 38.1 & 95 & 0.50 \\
A+C & Demo. & Full & 49.4 & 33.8 & 15.8 & 16.4 & 38.0 & 26.0 & 44.5 & 85 & 0.45 \\
A+C-long & Demo. & Full & 48.6 & 35.2 & 14.8 & 18.4 & 38.8 & 26.8 & 46.0 & 88 & 0.46 \\
\addlinespace[2pt]
A & Held & Full & 40.6 & 32.2 & 22.0 & 30.4 & 25.2 & 27.5 & 55.8 & 64 & 0.33 \\
A+C & Held & Full & 39.0 & 32.4 & 26.8 & 31.6 & 24.4 & 28.8 & 61.2 & 57 & 0.32 \\
A+C-long & Held & Full & 38.0 & 36.6 & 31.2 & 34.8 & 26.4 & 32.3 & 69.5 & 53 & 0.28 \\
\midrule
A & Demo. & Re-plan & 48.2 & 28.2 & 10.6 & 13.6 & 39.2 & 22.9 & 38.9 & 81 & 0.47 \\
A+C & Demo. & Re-plan & 48.4 & 35.6 & 17.6 & 28.4 & 40.8 & 30.6 & 51.2 & 69 & 0.39 \\
A+C-long & Demo. & Re-plan & 47.4 & 37.0 & 16.8 & 26.4 & 38.8 & 29.8 & 50.5 & 71 & 0.40 \\
\addlinespace[2pt]
\rowcolor{cmpOurs}
A & Held & Re-plan & 44.8 & 37.0 & 28.6 & 32.8 & 32.0 & 32.6 & 63.5 & 32 & 0.27 \\
A+C & Held & Re-plan & 42.4 & 39.0 & 28.8 & 37.2 & 35.2 & 35.1 & 68.4 & 41 & 0.31 \\
A+C-long & Held & Re-plan & 44.2 & 41.2 & 32.2 & 35.2 & 29.2 & 34.5 & 69.1 & 34 & 0.26 \\
\lpMaskedRow
\bottomrule
\end{tabular}
\end{table}

\paragrapht{Setup.} We test whether $\pi_{0.5}$ departs early only because its training demonstrations contain no pauses as long as those of the evaluation.
The timing-perturbed demonstrations (C), which are added to the original demonstrations (A), pause the partner for at most 4\,s, so the 8--16\,s pauses of the evaluation lie outside their range.
We replace the timing-perturbed demonstrations with C-long, in which 13 of the 26 paused demonstrations of each task keep pauses of 0.5 to 4\,s and the other 13 pause for 4 to 24\,s, drawn log-uniformly.
The scenes, the pause points, and the speed changes stay the same, so the 8--16\,s test pauses now lie within the training range.

\paragrapht{Success.} With demonstrated targets and full-chunk execution, success under 8--16\,s pauses is about the same with C-long as with C (\cref{tab:long_pauses}).
With held-pose targets, success under 8--16\,s pauses rises from 26.8\% to 31.2\%.
Longer pauses in the demonstrations therefore do not stop the early departures of the policy trained with demonstrated targets.
Re-planning gives the same result.
C-long leaves success under 8--16\,s pauses about the same as C with demonstrated targets and raises it with held-pose targets.
The perturbed mean of Fermata-hold trained on A+C-long stays about the same as on A+C, because its success at both speeds drops.

\paragrapht{Departures during the pause.} We also count the departures directly.
A query of the policy during the partner's pause is a departing query when the actions executed after it move an arm joint target by more than 0.01\,rad or the gripper command by more than 0.1.
\Cref{tab:long_pauses} gives the departures per second of pause and the share of departing queries, as the median over the episodes of each task averaged over the tasks.
Held-pose targets lower the share for every training set.
With full-chunk execution, the share falls from 95\% to 64\% on the original demonstrations, and it falls by more with C-long and with re-planning.
Adding pauses to the demonstrations lowers it much less.
With demonstrated targets and full-chunk execution, the share is lower with C and with C-long than without timing-perturbed demonstrations but stays above 80\%.

Longer pauses in the demonstrations do not stop the early departures of the policy trained with demonstrated targets, in agreement with action leakage as their cause.

\FloatBarrier
\ifsuppAlternatives
\subsection{Comparison of Masked and Held-Pose Targets}
\label{sec:chunk_removal}
\paragrapht{Setup.} We examine how masked targets and held-pose targets differ in waiting through a pause and in departing after the cue.
Held-pose targets are one way to train a policy without the motion after a wait.
\Cref{tab:chunk_removal} compares two methods applied to the same actions of the target chunks that the held-pose rule converts (\cref{sec:implementation_labels}).
Masked targets set the loss on the actions from the departure onward to zero, so the policy learns the wait without a target for the departure.
In contrast, held-pose targets replace these actions with the held pose.
We train each variant on the original demonstrations under the settings in \cref{tab:training_settings} and evaluate them using both full-chunk execution and Fermata-hold's re-planning.
Masked targets with re-planning are Fermata-mask.

\paragrapht{Success rates.} Masked targets achieve higher success under \cDemo{} and at $1.5\times$ speed, while both target types perform similarly under 8--16\,s pauses.
With re-planning, Fermata-mask outperforms Fermata-hold under \cDemo{} and at $1.5\times$ speed, whereas Fermata-hold edges ahead under 8--16\,s pauses.
Under full-chunk execution, masked targets preserve their advantage under \cDemo{} and at $1.5\times$ speed and match held-pose targets under 8--16\,s pauses.
In the perturbed mean, which weights all four timing shifts equally, Fermata-mask reaches 35.3\% against 32.6\% for Fermata-hold.

\paragrapht{Waiting during pauses and departing after the cue.} The choice between the two targets is a trade-off between waiting through a pause and departing promptly after the cue.
Because held-pose targets train the policy to keep the held pose until the cue, the ego waits through a larger fraction of the partner's pause.
The pause-follow ratio (\cref{tab:departure_ratio}) reaches 0.69 for Fermata-hold versus 0.46 for Fermata-mask, and a smaller share of Fermata-hold's queries during a partner pause depart early (\cref{tab:long_pauses}).
Held-pose targets also delay departure after the cue, since only the target chunks of the frames between the cue and the departure contain the start of the motion from the held pose.
Under \cDemo{}, Fermata-hold departs later after the cue than $\pi_{0.5}$ in seven of the eight tasks with departures (\cref{tab:demo_timing}).
Masked targets, by contrast, assign no targets to the actions after the departure, so nothing in the targets holds the ego during a pause or delays it after the cue.

Under 8--16\,s pauses, Fermata-hold leads in Put Bottles Dustbin, and Fermata-mask leads in Handover Mic.
In Put Bottles Dustbin, Fermata-hold follows the pause with a pause-follow ratio of 0.99 against 0.00 for Fermata-mask and reaches higher success under 8--16\,s pauses.
In Handover Mic, Fermata-hold frequently fails to open the gripper at all (\cref{tab:mic_success}), trailing Fermata-mask sharply under 8--16\,s pauses and at $1.5\times$ speed.

\paragrapht{Held-pose and masked targets.}
Under 8--16\,s pauses, Fermata-hold follows the pause more closely than Fermata-mask, with a higher pause-follow ratio and non-overlapping 95\% intervals, and with fewer departures during the pause.
Fermata-hold and Fermata-mask succeed about equally often.

Held-pose targets suit 8--16\,s pauses, where a departure before the cue leads to failure, and masked targets suit \cDemo{} and $1.5\times$ speed, where a late departure leads to failure.

\begin{table}[!htbp]
\centering
\small
\setlength{\tabcolsep}{4pt}
\caption{\textbf{Training targets after the departure.}
Success (\%) of $\pi_{0.5}$ with demonstrated targets, with the loss masked from the departure on (Masked), or with held-pose targets (Held).
Masked with re-planning is Fermata-mask, and shading marks Fermata-hold.}
\label{tab:chunk_removal}
\begin{tabular}{@{}llccccccc@{}}
\toprule
& & & \multicolumn{2}{c}{\cPause} & \multicolumn{2}{c}{\cSpeed} & & \\
\cmidrule(lr){4-5}\cmidrule(lr){6-7}
Targets & Execution & \cDemo & 1--2\,s & 8--16\,s & $0.5\times$ & $1.5\times$ & \shortstack{Perturbed\\mean} & \shortstack{Paired\\success} \\
\midrule
Demonstrated & Full chunk & 46.4 & 26.2 & 9.8 & 12.4 & 39.2 & 21.9 & 38.1 \\
Masked & Full chunk & 48.4 & 39.4 & 21.8 & 31.2 & 36.0 & 32.1 & 55.6 \\
Held & Full chunk & 40.6 & 32.2 & 22.0 & 30.4 & 25.2 & 27.5 & 55.8 \\
\midrule
Demonstrated & Re-planning & 48.2 & 28.2 & 10.6 & 13.6 & 39.2 & 22.9 & 38.9 \\
\rowcolor{cmpOurs}
\multicolumn{1}{@{}>{\columncolor{cmpOurs}[0pt][\tabcolsep]}l}{Masked} & Re-planning & 48.0 & 40.6 & 26.6 & 34.4 & 39.6 & 35.3 & \multicolumn{1}{>{\columncolor{cmpOurs}[\tabcolsep][0pt]}c@{}}{63.6} \\
\rowcolor{cmpOurs}
\multicolumn{1}{@{}>{\columncolor{cmpOurs}[0pt][\tabcolsep]}l}{Held} & Re-planning & 44.8 & 37.0 & 28.6 & 32.8 & 32.0 & 32.6 & \multicolumn{1}{>{\columncolor{cmpOurs}[\tabcolsep][0pt]}c@{}}{63.5} \\
\bottomrule
\end{tabular}
\end{table}

\FloatBarrier
\fi
\subsection{Chunk Execution Methods}
\label{sec:chunk_exec}
\begin{table*}[!htbp]
\centering
\small
\setlength{\tabcolsep}{4pt}
\caption{\textbf{Chunk execution methods.}
Success (\%) of $\pi_{0.5}$ trained on the original demonstrations, with held-pose targets and with the demonstrated targets, on a 500-episode subset (10 scenes per task and condition).
Full chunk executes all 32 actions, and Re-planning executes 4 and re-plans when the checked actions hold the pose.
Temporal ensembling and real-time chunking replace the hold check (\cref{sec:chunk_exec}).
Shading marks the hold check of Fermata-hold, and bold the best success in a column of a block.}
\label{tab:replan_trigger}
\begin{tabular}{@{}llccccccc@{}}
\toprule
& & & \multicolumn{2}{c}{\cPause} & \multicolumn{2}{c}{\cSpeed} & & \\
\cmidrule(lr){4-5}\cmidrule(lr){6-7}
Execution & Hold check & \cDemo & 1--2\,s & 8--16\,s & $0.5\times$ & $1.5\times$ & \shortstack{Perturbed\\mean} & \shortstack{Queries per\\episode} \\
\midrule
\multicolumn{9}{@{}l}{\textit{Held-pose targets}} \\
Full chunk & -- & 47.0 & 39.0 & 21.0 & 33.0 & 20.0 & 28.3 & 20.8 \\
\rowcolor{cmpOurs}
\multicolumn{1}{@{}>{\columncolor{cmpOurs}[0pt][\tabcolsep]}l}{Re-planning} & First 4 actions & 46.0 & 37.0 & \textbf{32.0} & 31.0 & 32.0 & 33.0 & \multicolumn{1}{>{\columncolor{cmpOurs}[\tabcolsep][0pt]}c@{}}{55.1} \\
Temporal ensembling~\cite{zhao2023act} & -- & \textbf{61.0} & \textbf{44.0} & 31.0 & \textbf{36.0} & \textbf{43.0} & \textbf{38.5} & 610.9 \\
Real-time chunking~\cite{black2025rtc} & -- & 35.0 & 31.0 & 21.0 & 28.0 & 30.0 & 27.5 & 165.8 \\
\midrule
\multicolumn{9}{@{}l}{\textit{Demonstrated targets}} \\
Full chunk & -- & 49.0 & 32.0 & 8.0 & 15.0 & 38.0 & 23.3 & 20.9 \\
Re-planning & First 4 actions & 48.0 & 29.0 & 6.0 & 17.0 & 40.0 & 23.0 & 44.4 \\
Temporal ensembling~\cite{zhao2023act} & -- & \textbf{54.0} & 35.0 & 14.0 & 13.0 & \textbf{42.0} & 26.0 & 633.7 \\
Real-time chunking~\cite{black2025rtc} & -- & 46.0 & \textbf{37.0} & \textbf{15.0} & \textbf{31.0} & 30.0 & \textbf{28.3} & 165.2 \\
\bottomrule
\end{tabular}
\end{table*}

\paragrapht{Setup.} We test whether chunk execution methods from prior work can replace the hold check or the held-pose targets of Fermata-hold.
On the $\pi_{0.5}$ of the main results, which trains on the original demonstrations only, \cref{tab:replan_trigger} compares the hold check of Fermata-hold with two chunk execution methods from prior work.
It reports two models, one trained with held-pose targets and one with the demonstrated targets, and four execution rules for each.
Under full chunk, the policy executes all 32 predicted actions.
Under re-planning, which is the hold check of Fermata-hold, the policy executes the first 4 actions and re-plans while they hold the pose.
Temporal ensembling~\cite{zhao2023act} predicts a chunk at every step and executes a weighted average of the actions that the overlapping chunks predict for the current step, with an exponential weight of $m=0.01$.
While the current chunk executes, real-time chunking~\cite{black2025rtc} predicts the next chunk and fixes, by inpainting, the actions that execute during inference, with a delay of 0 actions and an execution horizon of 4 actions.
Neither method uses the hold check.
\Cref{sec:parts_fermata_hold} ablates held-pose targets and the hold check on all 2,000 episodes (\cref{tab:baseline_results}), and we compare other re-planning triggers on a model also trained with the timing-perturbed demonstrations in \cref{sec:replan_trigger}.

\paragrapht{Alternative execution methods.} With held-pose targets, real-time chunking succeeds less often than the hold check under every condition and needs about three times as many queries per episode.
Temporal ensembling reaches a higher perturbed mean and succeeds more often than the hold check under every condition except 8--16\,s pauses, where it succeeds slightly less often.
With held-pose targets, temporal ensembling is thus another execution rule that shortens the delay after the cue.
Temporal ensembling queries the policy 11.1 times as often as the hold check.
With the demonstrated targets, temporal ensembling and real-time chunking succeed more often under 8--16\,s pauses than full-chunk execution but much less often than Fermata-hold.
Their perturbed means also lie between those of full-chunk execution and Fermata-hold.

Under 8--16\,s pauses, the held-pose targets more than double the success of temporal ensembling and raise that of real-time chunking, so no execution rule replaces them.

\ifsuppAlternatives
\FloatBarrier
\subsection{Remedies for Action Leakage}
\label{sec:fermata_variants}
\paragrapht{Setup.} We examine two other remedies for action leakage and test whether the observations of the ego suffice to detect a wait.
Fermata-hold uses held-pose targets and the hold check.
\Cref{tab:fermata_variants} compares Fermata-hold with two other remedies for action leakage that use the same wait labels.
Fermata-mask is the masked-target variant analyzed in \cref{sec:chunk_removal}.
Fermata-gate leaves $\pi_{0.5}$ unchanged and adds a binary gate that holds or releases the ego.
The oracle gate holds and releases the ego based on the simulator state instead.

\paragrapht{Binary gate.} The gate takes the head-camera features, the task, and the joint state of the ego over the last 4 frames, and it is trained as a binary classifier of the frames inside a wait.
It predicts once every 4 actions.
It holds the ego when it predicts a wait in 2 consecutive decisions and releases the ego when it predicts no wait in 2 consecutive decisions.
\Cref{sec:implementation_execution} describes how the policy acts at a hold and a release.

\paragrapht{Stillness check.} This gate fails when it holds the ego as soon as it predicts a wait.
On the full evaluation, it then succeeds in less than half as many episodes under \cDemo{} as $\pi_{0.5}$ without a gate.
Its perturbed mean is also below that of $\pi_{0.5}$ (\cref{tab:fermata_variants}).
The wait labels start once the ego comes within 3\,cm of its waiting position, before it has stopped there.
In Stack Blocks Three, they also cover the start pose.
Trained on these labels, the gate predicts a wait while the arm is still moving.
An immediate hold therefore stops the arm before it reaches its waiting position, or at its start pose in Stack Blocks Three.
The offline evaluation in \cref{tab:gate_detection} misses this failure because the recorded demonstration continues after a predicted hold.
The gate therefore holds only after the stillness check of the oracle gate passes.
The stillness check requires that the measured values of every joint and of the gripper of the ego, its joint targets, and its gripper command vary by at most 0.01 over the last 3 observations (120\,ms).
The check does not stop the arm, and the policy keeps acting until it passes.
On the full evaluation, the gate with the stillness check succeeds more than twice as often under \cDemo{} as without the check and reaches a perturbed mean of 36.4\%.

\paragrapht{Results.} \Cref{sec:baseline_results} discusses these results.

\paragrapht{Wait detection.} We evaluate the binary gate as a classifier of the frames inside a wait on held-out test scenes (\cref{tab:gate_detection}).
Over the frames of the ten tasks, the gate separates the frames inside a wait from the others with a balanced accuracy of 98.2\%, misses 2 of the 378 waits, and predicts 6 spurious holds.
Its median error at the start and at the end of a wait is 2 frames (0.12\,s).
The balanced accuracy is above 97\% in eight of the ten tasks and lower in Grab Roller and Lift Pot, the lowest in Grab Roller.
In most tasks, the head-camera features and the joint state of the ego therefore suffice to distinguish the frames inside a wait from the others.

The observations of $\pi_{0.5}$ thus contain the information to detect a wait.
\begin{table}[!htbp]
\centering
\small
\setlength{\tabcolsep}{4pt}
\caption{\textbf{Wait detection of the binary gate per task.}
Frame-level metrics (\%) on held-out test scenes. Precision, recall, and F1 refer to the wait class.
Overall pools the frames of the ten tasks.}
\label{tab:gate_detection}
\begin{tabular}{@{}lrcccc@{}}
\toprule
Task & Frames & \shortstack{Balanced\\acc.} & Precision & Recall & F1 \\
\midrule
Lift Pot & 3,406 & 95.4 & 96.9 & 91.5 & 94.2 \\
Grab Roller & 2,454 & 85.2 & 73.0 & 82.0 & 77.3 \\
Handover Block & 5,944 & 98.6 & 97.6 & 98.0 & 97.8 \\
Handover Mic & 4,616 & 97.4 & 100.0 & 94.8 & 97.3 \\
Hanging Mug & 13,114 & 98.9 & 99.3 & 98.7 & 99.0 \\
Put Bottles Dustbin & 12,219 & 97.4 & 93.5 & 97.6 & 95.5 \\
Stack Blocks Three & 10,424 & 98.1 & 95.8 & 98.3 & 97.0 \\
Place Object Basket & 6,500 & 98.4 & 98.5 & 99.0 & 98.7 \\
Beam & 11,870 & 99.0 & 99.6 & 99.6 & 99.6 \\
Plumber's Block & 9,837 & 99.8 & 98.5 & 99.9 & 99.2 \\
\midrule
Overall & 80,384 & 98.2 & 97.5 & 98.2 & 97.8 \\
\bottomrule
\end{tabular}
\end{table}

\fi

\FloatBarrier
\section{Additional Ablations}
\label{sec:additional_ablations}
\subsection{Parts of Fermata-hold}
\label{sec:parts_fermata_hold}
We measure how much each part of Fermata-hold contributes to its success under timing shifts.
\Cref{tab:baseline_results} adds held-pose targets and the hold check of Fermata-hold one at a time to $\pi_{0.5}$, first on the original demonstrations and then with the timing-perturbed demonstrations added, as discussed in \cref{sec:baseline_results}.
\begin{table}[!htbp]
\centering
\small
\setlength{\tabcolsep}{1.7pt}
\definecolor{oracleGray}{gray}{0.42}
\newcommand*{\og}[1]{{\color{oracleGray}#1}}
\caption{\textbf{Success rate (\%) of $\pi_{0.5}$ with the parts of Fermata-hold.}
Rows are grouped by training data: the original demonstrations, or these together with the timing-perturbed ones (\cref{sec:timing_perturbed}).
Target: demonstrated (Demo.) or held-pose (\cref{sec:hold_through_waits}) chunks. Exec.: full chunks, re-planning (\cref{sec:replan}), steering~\cite{xu2026learningtoassist}, or the oracle gate (\cref{sec:oracle}). The shaded row is Fermata-hold.
Bold and underline mark the best two values among the non-gray rows.}
\label{tab:baseline_results}
\begin{tabular}{@{}llccccccc@{}}
\toprule
& & \multicolumn{2}{c}{\cPause} & \multicolumn{2}{c}{\cSpeed} & & \\
\cmidrule(lr){3-4}\cmidrule(lr){5-6}
Target & Exec. & \cDemo & 1--2\,s & 8--16\,s & $0.5\times$ & $1.5\times$ & \shortstack{Pert.\\mean} & \shortstack{Paired\\succ.} \\
\midrule
\multicolumn{2}{@{}l}{\textit{Original}} & & & & & & & \\
\ Demo. & Full & 46.4 & 26.2 & 9.8 & 12.4 & \underline{39.2} & 21.9 & 38.1 \\
\ Demo. & Re-plan & 48.2 & 28.2 & 10.6 & 13.6 & \underline{39.2} & 22.9 & 38.9 \\
\ Held & Full & 40.6 & 32.2 & 22.0 & 30.4 & 25.2 & 27.5 & 55.8 \\
\rowcolor{cmpOurs}
\multicolumn{1}{@{}>{\columncolor{cmpOurs}[0pt][\tabcolsep]}l}{\ Held} & Re-plan & 44.8 & \underline{37.0} & \underline{28.6} & \underline{32.8} & 32.0 & \underline{32.6} & \multicolumn{1}{>{\columncolor{cmpOurs}[\tabcolsep][0pt]}c@{}}{\underline{63.5}} \\
\og{\ Demo.} & \og{Gate} & \og{51.6} & \og{47.8} & \og{46.4} & \og{34.8} & \og{36.4} & \og{41.4} & \og{79.3} \\
\midrule
\multicolumn{2}{@{}l}{\textit{Original + perturbed}} & & & & & & & \\
\ Demo. & Full & \textbf{49.4} & 33.8 & 15.8 & 16.4 & 38.0 & 26.0 & 44.5 \\
\ Demo. & Re-plan & \underline{48.4} & 35.6 & 17.6 & 28.4 & \textbf{40.8} & 30.6 & 51.2 \\
\ Demo. & Steer & 46.6 & 32.8 & 11.6 & 14.0 & 37.2 & 23.9 & 42.9 \\
\ Held & Full & 39.0 & 32.4 & 26.8 & 31.6 & 24.4 & 28.8 & 61.2 \\
\ Held & Re-plan & 42.4 & \textbf{39.0} & \textbf{28.8} & \textbf{37.2} & 35.2 & \textbf{35.1} & \textbf{68.4} \\
\og{\ Demo.} & \og{Gate} & \og{46.2} & \og{46.8} & \og{44.2} & \og{30.8} & \og{35.2} & \og{39.3} & \og{80.2} \\
\bottomrule
\end{tabular}
\end{table}

\FloatBarrier
\subsection{Prediction and Execution Horizons}
\label{sec:execution_horizon}
\begin{table}[!htbp]
\centering
\small
\setlength{\tabcolsep}{2.6pt}
\caption{\textbf{Prediction and execution horizons of $\pi_{0.5}$}, which predicts a chunk of $H$ actions and executes the first $K$ without a hold check.
Leaking frames is the share of training frames inside a wait whose target chunk contains the departure.
A dash (--) marks settings not measured.}
\label{tab:k_sweep}
\begin{tabular}{@{}cccccccccccc@{}}
\toprule
& & & & \multicolumn{2}{c}{\cPause} & \multicolumn{2}{c}{\cSpeed} & & \multicolumn{2}{c}{Departures} & \\
\cmidrule(lr){5-6}\cmidrule(lr){7-8}\cmidrule(lr){10-11}
$H$ & $K$ & \shortstack{Leaking\\frames} & \cDemo & 1--2\,s & 8--16\,s & $0.5\times$ & $1.5\times$ & \shortstack{Perturbed\\mean} & \shortstack{per\\query} & \shortstack{per\\second} & \shortstack{Pause-follow\\ratio} \\
\midrule
32 & 1  & 38.5 & 6.6 & 6.6 & 4.2 & 3.2 & 9.6 & 5.9 & -- & -- & -- \\
32 & 4  & 38.5 & 36.0 & 27.6 & 12.8 & 24.4 & 26.8 & 22.9 & -- & -- & -- \\
32 & 32 & 38.5 & 46.4 & 26.2 & 9.8 & 12.4 & 39.2 & 21.9 & 95 & 0.50 & 0.11 \\
\midrule
16 & 4  & 19.8 & 36.2 & 27.4 & 12.8 & 19.2 & 27.6 & 21.8 & 58 & 2.43 & 0.41 \\
16 & 16 & 19.8 & 44.2 & 25.6 & 3.8 & 25.6 & 36.0 & 22.8 & 80 & 0.85 & 0.11 \\
\midrule
8 & 4 & 9.4 & 28.0 & 18.4 & 8.2 & 10.8 & 21.6 & 14.8 & 64 & 2.63 & 0.20 \\
8 & 8 & 9.4 & 24.2 & 12.8 & 3.2 & 11.2 & 20.0 & 11.8 & 82 & 1.68 & 0.20 \\
\bottomrule
\end{tabular}
\end{table}

We test whether a shorter chunk can replace the held-pose targets of Fermata-hold.
\paragrapht{Position of the leaking frames in a chunk.} In \cref{tab:k_sweep}, we vary the number $H$ of predicted actions and the number $K$ of executed actions of $\pi_{0.5}$, trained on the original demonstrations with demonstrated targets.
The frames whose target chunk contains the departure are not spread over a wait.
They are its last $H$ frames, in which the partner is about to give its cue.
They make up 38.5\% of the frames inside a wait for $H=32$, and this share about halves with each halving of $H$.
In most tasks, a pause stops the partner just before its cue.
For the whole pause, the ego therefore sees the scene of these last frames, whose target chunks contain the departure.
A shorter chunk lowers the share of leaking frames without removing them, and the policy is queried more often.

\paragrapht{Shorter chunks.} With 4 executed actions, $H=16$ halves the leaking frames of $H=32$ but leaves success under \cDemo{} and under 8--16\,s pauses nearly unchanged.
With $H=8$, success under 8--16\,s pauses falls.
With the whole chunk executed, it is lower for $H=16$ and $H=8$ than for $H=32$.
For every $H$, most queries during the partner's pause are still departing queries.
With the whole chunk executed, the share of departing queries is lower for $H=16$ and $H=8$ than for $H=32$ but stays at 80\% or more (counted as in \cref{sec:long_pauses}).
Because the policies with shorter chunks are queried two and four times as often, they depart more often per second of pause than with $H=32$, and much more often when they execute 4 actions every 0.24\,s.
The pause-follow ratio stays at 0.20 or below, as for $H=32$.
The exception is $H=16$ with 4 executed actions, at 0.41, which still departs more than twice per second of pause.

\paragrapht{Comparison with held-pose targets.} Held-pose targets act on the same last frames, replacing the departure in their targets with the held pose.
With $H=32$ and full-chunk execution, the share of the 500 episodes under 8--16\,s pauses in which the ego departs within 0.5\,s after its joint targets come to rest at its waiting position falls from 55.0\% to 18.8\%.
Success under these pauses more than doubles (\cref{tab:baseline_results}).

\paragrapht{Single-action execution.} With $K=1$, every 60\,ms action comes from a separate prediction, so consecutive actions need not continue one motion.
Under \cDemo{}, a left-arm joint target reverses direction in 54\% of the steps against 30\% with $K=32$, and the net displacement over 1.92\,s is 27\% of the path length against 51\%.
The ego jitters without making progress, and every failure ends when the time budget runs out.

Every setting in \cref{tab:k_sweep} succeeds much less often under 8--16\,s pauses than $\pi_{0.5}$ with Fermata-hold (\cref{tab:main_results}), so a shorter chunk does not replace the held-pose targets.

\FloatBarrier
\subsection{Re-planning Triggers}
\label{sec:replan_trigger}
\paragrapht{Setup.} We test whether the policy succeeds as often with other re-planning triggers as with the hold check of Fermata-hold.
\Cref{tab:replan_trigger_ac} compares the hold check of Fermata-hold with other re-planning triggers.
All triggers run on one model trained with held-pose targets on the original and timing-perturbed demonstrations.
The hold check covers the first 4 actions of the predicted chunk, the first 8, or all 32, and the policy executes the full chunk when these actions do not hold the pose.
Full chunk never re-plans before the end of the chunk, and Fixed $K=4$ re-plans after every 4 actions.
We compare temporal ensembling and real-time chunking on the model of the main results in \cref{sec:chunk_exec}.

\paragrapht{Results.} The hold check of Fermata-hold raises success over full-chunk execution under every condition, by 4 to 14 of 100 episodes.
Among the hold checks, checking only the first 4 actions of the predicted chunk gives the highest success under every condition except 8--16\,s pauses, where checking the first 8 actions succeeds slightly more often.
At $0.5\times$ speed, checking all 32 actions ties full-chunk execution and checking the first 8 falls below it.
Checking all 32 actions or the first 8 actions queries the policy less often per episode, and Fixed $K=4$ lowers success under \cDemo{} and uses 3.5 times as many queries as the hold check.

Checking the first 4 actions, as Fermata-hold does, gives the highest success among the hold checks under every condition except 8--16\,s pauses.

\begin{table*}[!htbp]
\centering
\small
\setlength{\tabcolsep}{4pt}
\caption{\textbf{Re-planning triggers.}
Success (\%) of a $\pi_{0.5}$ with held-pose targets, trained on the original and timing-perturbed demonstrations, on a 500-episode subset (10 scenes per task and condition).
Full chunk executes all 32 actions, Re-planning executes 4 and re-plans when the checked actions hold the pose, and Fixed $K=4$ always re-plans after 4.
Shading marks the hold check of Fermata-hold, and bold the best success in each column.}
\label{tab:replan_trigger_ac}
\begin{tabular}{@{}llccccccc@{}}
\toprule
& & & \multicolumn{2}{c}{\cPause} & \multicolumn{2}{c}{\cSpeed} & & \\
\cmidrule(lr){4-5}\cmidrule(lr){6-7}
Execution & Hold check & \cDemo & 1--2\,s & 8--16\,s & $0.5\times$ & $1.5\times$ & \shortstack{Perturbed\\mean} & \shortstack{Queries per\\episode} \\
\midrule
Full chunk & -- & 35.0 & 31.0 & 24.0 & 30.0 & 22.0 & 26.8 & 21.0 \\
Re-planning & All 32 actions & 40.0 & 40.0 & 30.0 & 30.0 & 25.0 & 31.3 & 36.2 \\
\rowcolor{cmpOurs}
\multicolumn{1}{@{}>{\columncolor{cmpOurs}[0pt][\tabcolsep]}l}{Re-planning} & First 4 actions & \textbf{44.0} & \textbf{42.0} & 31.0 & \textbf{34.0} & \textbf{36.0} & \textbf{35.8} & \multicolumn{1}{>{\columncolor{cmpOurs}[\tabcolsep][0pt]}c@{}}{47.8} \\
Re-planning & First 8 actions & 38.0 & 39.0 & \textbf{32.0} & 28.0 & 31.0 & 32.5 & 43.0 \\
Fixed $K=4$ & -- & 30.0 & 33.0 & 21.0 & 27.0 & 35.0 & 29.0 & 166.2 \\
\bottomrule
\end{tabular}
\end{table*}

\FloatBarrier
\subsection{Matched Demonstration Count}
\label{sec:baseline_matched}
We test whether the results of \cref{tab:baseline_results} hold for a demonstration set of the same size as the original set.
We repeat the variants of \cref{tab:baseline_results} with Matched, an earlier demonstration set with as many demonstrations as the original set, on a 500-episode subset (\cref{tab:baseline_matched}).
Each of its 26 scenes per task has one original and one paused demonstration, and it contains no speed changes.
The paused demonstrations alone barely change success under 8--16\,s pauses, and the perturbed mean falls slightly.
Held-pose targets with re-planning raise success under 8--16\,s pauses from 10.0\% to 28.0\%, with lower success under \cDemo{}.

The results with Matched therefore match those of \cref{tab:baseline_results}.

\begin{table*}[!htbp]
\centering
\small
\definecolor{oracleGray}{gray}{0.42}
\newcommand*{\og}[1]{{\color{oracleGray}#1}}
\setlength{\tabcolsep}{4pt}
\caption{\textbf{Matched demonstration count.}
Success (\%) on a 500-episode subset.
Matched has 26 scenes per task with one original and one paused demonstration each, so it has as many demonstrations as Original.
In the Re-planning rows, the hold check covers all 32 actions (\cref{tab:replan_trigger_ac}).
Models trained on Matched run 10k steps, and those on Original 20k.
Bold and underline mark the best and second-best success among the non-oracle rows in each column, except paired success.}
\label{tab:baseline_matched}
\begin{tabular}{@{}lllccccccc@{}}
\toprule
& & & & \multicolumn{2}{c}{\cPause} & \multicolumn{2}{c}{\cSpeed} & \multicolumn{2}{c}{Summary} \\
\cmidrule(lr){5-6}\cmidrule(lr){7-8}\cmidrule(l){9-10}
Training data & Target chunk & Execution & \cDemo & 1--2\,s & 8--16\,s & $0.5\times$ & $1.5\times$ & \shortstack{Perturbed\\mean} & \shortstack{Paired\\success} \\
\midrule
Original & Demonstrated & Full chunk & \textbf{49.0} & \textbf{32.0} & 8.0 & 15.0 & \textbf{38.0} & 23.3 & 34.3 \\
Matched & Demonstrated & Full chunk & 40.0 & 25.0 & 10.0 & 12.0 & 34.0 & 20.3 & 39.5 \\
Matched & Held & Full chunk & 32.0 & 30.0 & \underline{19.0} & \underline{28.0} & 20.0 & \underline{24.3} & 67.6 \\
Matched & Demonstrated & Re-planning & 40.0 & \underline{31.0} & 13.0 & 13.0 & \underline{35.0} & 23.0 & 44.2 \\
Matched & Held & Re-planning & 30.0 & 28.0 & \textbf{28.0} & \textbf{31.0} & 26.0 & \textbf{28.3} & 77.9 \\
Matched & Demonstrated & Steering~\cite{xu2026learningtoassist} & \underline{41.0} & 24.0 & 8.0 & 9.0 & 33.0 & 18.5 & 31.5 \\
\midrule
\textit{Oracle reference} & & & & & & & & & \\
\og{Original} & \og{Demonstrated} & \og{Oracle gate} & \og{51.0} & \og{50.0} & \og{51.0} & \og{36.0} & \og{37.0} & \og{43.5} & \og{81.2} \\
\og{Matched} & \og{Demonstrated} & \og{Oracle gate} & \og{44.0} & \og{45.0} & \og{43.0} & \og{28.0} & \og{30.0} & \og{36.5} & \og{79.0} \\
\bottomrule
\end{tabular}
\end{table*}

\FloatBarrier
\subsection{Hold-Check Threshold}
\label{sec:hold_thresholds}
\paragrapht{Setup.} We measure how the threshold of the hold check changes the success of Fermata-hold.
The hold check of Fermata-hold passes when the first 4 actions of a predicted chunk stay within a threshold of the current target.
We use 0.01 for the arm joints in rad and for the gripper command.
We vary this threshold from 0.005 to 0.05 in \cref{tab:hold_thresholds}.
\begin{table*}[!htbp]
\centering
\begin{minipage}[t]{0.52\linewidth}
\centering
\footnotesize
\setlength{\tabcolsep}{2.6pt}
\caption{\textbf{Hold-check threshold.}
Success (\%) of Fermata-hold, with thresholds in rad for the arm joints and on the 0--1 scale for the gripper.}
\label{tab:hold_thresholds}
\begin{adjustbox}{max width=\linewidth}\begin{tabular}{@{}lccccccc@{}}
\toprule
& & \multicolumn{2}{c}{\cPause} & \multicolumn{2}{c}{\cSpeed} & & \\
\cmidrule(lr){3-4}\cmidrule(lr){5-6}
Threshold & \cDemo & 1--2\,s & 8--16\,s & $0.5\times$ & $1.5\times$ & \shortstack{Pert.\\mean} & \shortstack{Paired\\succ.} \\
\midrule
0.005 & 42.0 & 34.0 & 27.2 & 34.0 & 26.8 & 30.5 & 57.3 \\
0.01 (default) & 44.8 & 37.0 & 28.6 & 32.8 & 32.0 & 32.6 & 63.5 \\
0.02 & 46.0 & 37.0 & 27.4 & 31.6 & 36.0 & 33.0 & 62.5 \\
0.05 & 45.0 & 37.0 & 28.4 & 31.2 & 36.8 & 33.4 & 60.4 \\
\bottomrule
\end{tabular}\end{adjustbox}
\end{minipage}\hfill
\begin{minipage}[t]{0.45\linewidth}
\centering
\footnotesize
\setlength{\tabcolsep}{2.6pt}
\caption{\textbf{Re-planning and success by threshold.}
Share of queries that pass the hold check (\%) and successes at $1.5\times$ speed out of 25. Mic, Bottles, and Block are Handover Mic, Put Bottles Dustbin, and Handover Block.}
\label{tab:hold_threshold_mechanism}
\begin{adjustbox}{max width=\linewidth}\begin{tabular}{@{}lccccccc@{}}
\toprule
& \multicolumn{4}{c}{Hold check passes (\%)} & \multicolumn{3}{c}{Successes at $1.5\times$} \\
\cmidrule(lr){2-5}\cmidrule(l){6-8}
& \multicolumn{2}{c}{Mic} & Bottles & Block & & & \\
\cmidrule(lr){2-3}
Threshold & \cDemo & $1.5\times$ & $1.5\times$ & $1.5\times$ & Mic & Bottles & Block \\
\midrule
0.005 & 5 & 3 & 0 & 1 & 1 & 7 & 2 \\
0.01 & 54 & 33 & 12 & 22 & 8 & 9 & 3 \\
0.02 & 79 & 58 & 36 & 40 & 15 & 12 & 4 \\
0.05 & 87 & 60 & 48 & 81 & 17 & 13 & 5 \\
\bottomrule
\end{tabular}\end{adjustbox}
\end{minipage}
\end{table*}

\paragrapht{Thresholds from 0.01 to 0.05.} For thresholds from 0.01 to 0.05, the perturbed mean of Fermata-hold and its success under pauses stay about the same.
Thresholds of 0.02 and 0.05 reach slightly higher perturbed means, and we keep 0.01 for all other results.

\paragrapht{Threshold of 0.005.} When a predicted chunk passes the hold check, the policy executes 4 actions (0.24\,s) and re-plans, and otherwise it executes all 32 actions (1.92\,s).
At 0.005, the hold check passes in at most 5\% of the queries of Handover Mic (\cref{tab:hold_threshold_mechanism}), so Fermata-hold behaves almost like full-chunk execution and departs up to 1.92\,s after the cue.
Its perturbed mean and its success at $1.5\times$ speed then fall.
Fermata-hold therefore needs the hold check, and not only the held-pose targets, to depart soon after the cue.
In Handover Mic, moving from 0.005 to 0.01 raises success under \cDemo{} from 21 to 33 of 50 episodes and under 8--16\,s pauses from 12 to 27 of 50.

\paragrapht{Threshold of 0.05 at $1.5\times$ speed.} Most of the success that Fermata-hold loses at $1.5\times$ speed comes from re-planning too rarely after the cue.
Increasing the threshold to 0.05 raises success at $1.5\times$ speed to 36.8\%, within 2.4 points of $\pi_{0.5}$.
Success under 8--16\,s pauses stays about the same and much higher than that of $\pi_{0.5}$.
The gain comes mostly from the handover tasks.
In Handover Mic, where the demonstrated departure follows the cue after a median of 1 frame, success at $1.5\times$ speed rises from 8 to 17 of 25 episodes.
With a larger threshold, the hold check also passes during slow motions, so Fermata-hold re-plans more often, for example 89 instead of 25 times per episode in Handover Block at $1.5\times$ speed.

The perturbed mean of Fermata-hold stays about the same for thresholds from 0.01 to 0.05 and falls at 0.005.

\FloatBarrier
\section{Limitations}
\label{sec:limitations}
The main test partners alter only the timing of a demonstrated partner, and we evaluate reactive partners with task-specific responses in \cref{sec:reactive_partners}.
Partners that change their roles or goals, or communicate, remain outside the current evaluation.
None of the evaluated methods addresses a faster partner, which requires the ego to speed up rather than wait.
Fermata-hold trains the ego only to wait, so at $1.5\times$ speed, where the ego already arrives late, Fermata-hold lowers success from 39.2\% to 32.0\%.
All three Fermata remedies need wait labels in the training demonstrations.
In simulation, task rules derive the wait labels from the simulator state, and on the real robot a person labels the waits by hand.
Labeling the waits in large mixed datasets without such rules remains open.
The simulation is suspended during inference, so the benchmark does not measure the effect of latency.
This effect would be larger with a fast-moving partner and for execution rules that query the policy more often, such as temporal ensembling (\cref{sec:chunk_exec}).
The simulation success checks rely on task-specific contact rules, and the real-world evaluation covers three tasks.

\end{document}